\documentclass{article}
\PassOptionsToPackage{numbers,sort&compress}{natbib}
\usepackage[preprint]{neurips_2025}

\AtBeginDocument{%
  \newgeometry{left=13.5mm,right=13.5mm,top=15mm,bottom=35mm,
    headheight=12pt,headsep=5mm,footskip=12mm}%
  \typeout{PAPER-LAYOUT: textwidth=\the\textwidth; textheight=\the\textheight;
    paperwidth=\the\paperwidth; paperheight=\the\paperheight}%
}

\usepackage[T1]{fontenc}
\usepackage[utf8]{inputenc}

\usepackage{amsmath, amssymb}
\usepackage{graphicx}
\usepackage{pdfpages}
\usepackage{float}
\usepackage{caption}

\usepackage{listings}
\usepackage[most]{tcolorbox}
\usepackage{booktabs}
\usepackage{mathtools}
\usepackage{url}
\usepackage{tikz}
\usetikzlibrary{arrows.meta,calc}

\definecolor{ReportStickerTeal}{HTML}{00857D}
\newcommand{\ReportCaseSticker}[3]{%
  \begin{tikzpicture}[remember picture,overlay]
    \fill[white] ([xshift=-65mm,yshift=-9mm]current page.north east)
      rectangle ([xshift=-9mm,yshift=-17mm]current page.north east);
    \node[anchor=east,inner sep=0pt,text=ReportStickerTeal,
      font=\sffamily\bfseries\fontsize{8}{10}\selectfont]
      at ([xshift=-12mm,yshift=-13.5mm]current page.north east)
      {APPENDIX #1\hspace{2.5mm}\textcolor{gray!55}{\textbar}\hspace{2.5mm}\textcolor{gray}{#2\,/\,#3}};
  \end{tikzpicture}%
}

\usepackage{listings}

\usepackage{natbib}
\usepackage{nature-preview}

\setcitestyle{open={},close={}}%
\usepackage[hidelinks,hypertexnames=false]{hyperref}

\hypersetup{bookmarksopen=true,bookmarksdepth=2}

\title{Open-ended and auditable chemical discovery with AI agents}

\author{%
  Nicholas T. Runcie \\
  Department of Statistics \\
  University of Oxford \\
  Oxford, UK \\
  \texttt{runcie@stats.ox.ac.uk} \\
  \And
  Andrew S. Hackett \\
  Department of Chemistry \\
  University of Oxford \\
  Oxford, UK \\
  \texttt{andy.hackett@chem.ox.ac.uk} \\
  \And
  Jeremy Robertson \\
  Department of Chemistry \\
  University of Oxford \\
  Oxford, UK \\
  \texttt{jeremy.robertson@chem.ox.ac.uk} \\
  \And
  Angela J. Russell \\
  Department of Chemistry and Department of Pharmacology \\
  University of Oxford \\
  Oxford, UK \\
  \texttt{angela.russell@chem.ox.ac.uk} \\
  \And
  Charlotte M. Deane \\
  Department of Statistics \\
  University of Oxford \\
  Oxford, UK \\
  \texttt{deane@stats.ox.ac.uk}
  \And
  Fergus Imrie \\
  Department of Statistics \\
  University of Oxford \\
  Oxford, UK \\
  \texttt{imrie@stats.ox.ac.uk} \\
  \\
}

\begin{document}

\NatureMainStyle
\twocolumn[{\begin{minipage}{\textwidth}
\NatureTitle
\begingroup\fontsize{10}{13.5}\selectfont\setlength{\parindent}{0pt}\setlength{\parskip}{3pt}
\looseness=-1 %
Chemistry is investigated using analytical techniques, which measure signals that reveal the structure and properties of molecules.
Interpreting these measurements takes significant effort, and their automated analysis has been a long-standing goal.
Here we introduce SpecDeck, an agentic framework for the open-ended and auditable analysis of experimental data.
In SpecDeck, agents interpret measurements and record their findings in linked reports where each claim can be traced to the signals that \mbox{support it}.
We evaluated SpecDeck using 593 unpublished raw experimental measurements from a range of analytical techniques.
We first show that agents can elucidate structures from nuclear magnetic resonance (NMR) data with high accuracy.
We then carry out prospective investigations guided by their findings.
In one, an agent found a molecule interconverting between two tautomers and analysed 34 spectra to characterise its dynamics.
In another, an agent resolved a mixture of five compounds, recognised it was reacting between measurements, and proposed a reaction network of 50 compounds, 9 of which we confirmed.
Finally, an agent revised the structure of a sparsely oxygenated taxane reported in a 2017 thesis, and in doing so found that an enzyme had installed the \mbox{C-7} hydroxyl group present in Taxol.
To the best of our knowledge, the \mbox{C-7} hydroxylation of a sparsely oxygenated taxane core has not previously been reported.
With SpecDeck, analysis that once required significant time and expertise can now be carried out by agents, enabling chemists to learn more from their experiments and opening new opportunities for discovery across chemistry.

\par\endgroup
\vspace{5mm}
\begingroup
    \centering
    \includegraphics[width=\linewidth]{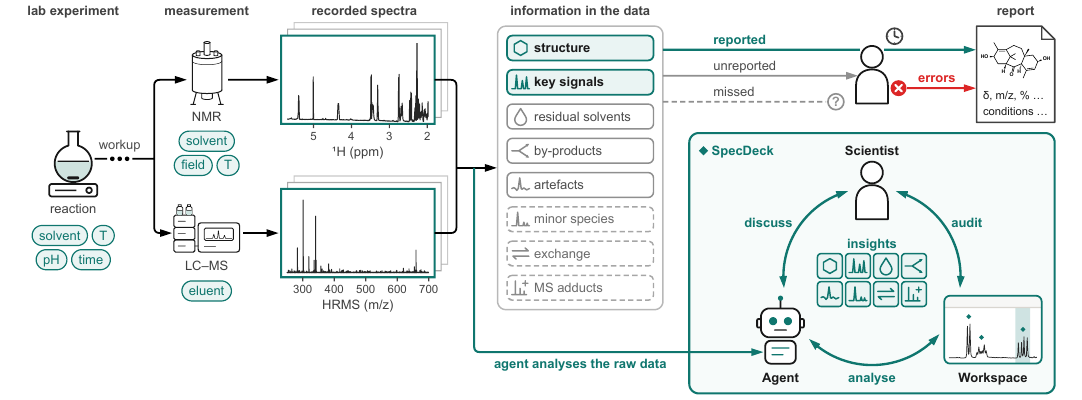}
    \captionof{figure}{SpecDeck provides agents with a framework for conducting auditable analysis of raw experimental data. SpecDeck is technique-agnostic, allowing data from multiple different experiments to be analysed together. The agent records its findings in a structured report where each claim is linked to the measurements that support it. SpecDeck includes an interactive workspace where scientists can audit the work done by the agent, discuss its findings, and prompt further analysis.
    }
    \label{fig:inference-chain}
\par\endgroup
\vspace{5mm}
\end{minipage}}]

\setcounter{dbltopnumber}{1}

Chemistry is an empirical science that investigates matter and its transformations.
This investigation relies on analytical techniques such as nuclear magnetic resonance (NMR) spectroscopy and mass spectrometry (MS) to provide evidence about the structure and behaviour of molecules in a sample.
Each experiment records signals that a chemist interprets using chemical theory, and evidence from multiple experiments is combined to understand the chemistry taking place (Fig.~\ref{fig:inference-chain}).
Interpreting this information takes significant time and expertise, so chemists typically focus on what is most \mbox{relevant} to the question at hand, such as whether a reaction gave the desired product.
The remaining signals reveal far more about the chemistry of a sample, including the byproducts of a reaction, the conformations of molecules, and the dynamic processes they undergo \cite{mcalpine_value_2019}.
Since this information is often not examined, much of this chemistry goes unnoticed, including unexpected results that may lead to discoveries\cite{nicolaou_chasing_2005,mcalpine_value_2019}.

Software has been developed to assist with parts of this analysis, such as processing and fitting spectra\cite{delaglio_nmrpipe_1995,helmus_nmrglue_2013,hulse_nmrespy_2022}, searching databases of reference compounds\cite{steinbeck_nmrshiftdb_2004,horai_massbank_2010,wang_gnps_2016}, predicting chemical shifts\cite{lodewyk_computational_2012,smith_dp4_2010}, generating candidate structures\cite{duffield_applications_1969,elyashberg_case_2021}, and assigning molecular formulae\cite{kind_seven_2007}.
More recently, machine learning models have been developed for specific tasks, such as predicting molecular structures from NMR\cite{hu_structure_elucidation_2024,alberts_unraveling_2024,jin_inverse_impression_2026} and MS data\cite{duhrkop_sirius_2019,stravs_msnovelist_2022}, and identifying functional groups in infrared (IR) spectra\cite{jung_infrared_2023}.
These models depend on large training datasets, which are either simulated\cite{alberts_unraveling_2024,hu_structure_elucidation_2024} or taken from published spectra of purified compounds\cite{jung_infrared_2023,steinbeck_nmrshiftdb_2004,horai_massbank_2010}.
Neither source reflects the spectra recorded during research, which often contain noise, impurities, residual solvents, and overlapping signals from other components\cite{fulmer_nmr_2010}.
These methods have had limited success on experimental data, and autonomous structure elucidation remains an open problem\cite{hu_pushing_2026,aurich_case_2026}.

Large language models (LLMs) offer a different approach to solving chemistry tasks, by reasoning through problems using chemical theory in a way analogous to how a chemist may solve them \cite{ChemIQ}.
It has been demonstrated that these models have a broad knowledge of chemistry\cite{mirza_chembench_2025}, and they have shown promising progress on structure elucidation benchmarks\cite{ChemIQ,sharlin_nmr-challenge_2026,han_molquest_2026,guo_molpuzzle_2024}.
In these benchmarks, the models are tasked to solve structures from \mbox{written} characterisation data or images of spectra rather than the raw experimental measurements themselves.

Agents extend the capabilities of LLMs by equipping them with external tools\cite{yao_react_2023,schick_toolformer_2023}.
These agents have been used to orchestrate specialised chemistry software and laboratory equipment\cite{m_bran_augmenting_2024,boiko_coscientist_2023,ruan_llm_rdf_2024}, and in wider science to read the literature, generate hypotheses, and \mbox{analyse} data\cite{skarlinski_paperqa2_2024,gottweis_coscientist_2026,ghareeb_robin_2026,mitchener_kosmos_2025}.
Coding agents extend these capabilities further by providing LLMs with a computing environment where they can write and run their own code, examine the output, and revise their approach until a task is complete\cite{yang_swe-agent_2024,anthropic_claude_code_2025,openai_introducing_codex_2025}.
These systems are now widely used in software development and are increasingly being used for work in other fields\cite{hitzig_agentic_coding_2026,runcie_nispo_2026}.

\begin{figure*}[t]
    \centering
    \includegraphics[width=\linewidth]{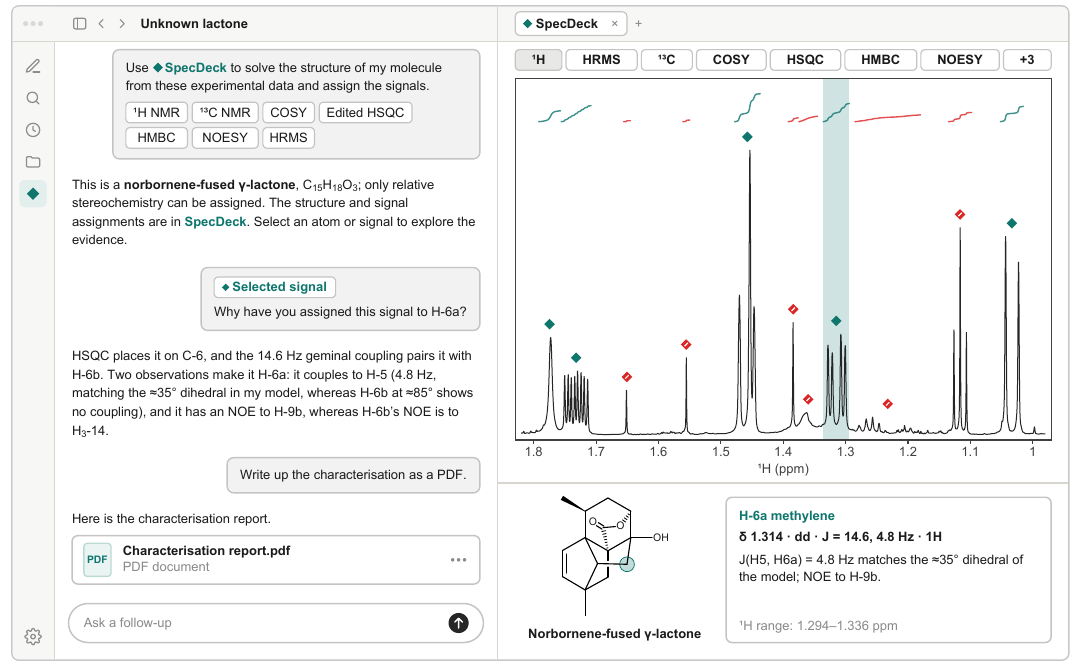}
    \caption{SpecDeck workspace showing an example analysis of a pentacyclic lactone. SpecDeck is technique-agnostic and can support a range of experimental data. (Left) Chat interface for discussing the analysis with the agent. (Right) Interactive viewer for auditing the agent's findings. Each marker is an observation recorded by the agent, including its interpretation and assignment. Selecting an observation highlights its assignment on the molecular structure, and selecting an atom highlights its assigned signals. Selections are added to the chat as context, allowing the chemist to ask the agent to explain or re-examine its findings. The conversation shown is illustrative, and the structure has been redrawn for clarity. The PDF report for this compound is provided in Appendix~\ref{app:example-characterisation-report}.}
    \label{fig:specdeck-chat-followup}
\end{figure*}

We introduce SpecDeck, a framework that enables coding agents to analyse raw experimental data and record their findings in auditable reports.
SpecDeck comprises skills\cite{zhang_agent_skills_2025} that describe what an \mbox{analysis} should deliver, a Python environment for scientific calculations, Model Context Protocol tools\cite{mcp_spec_2026} for recording findings, and an interactive viewer where chemists can audit the work of agents and direct further \mbox{analysis} (Fig.~\ref{fig:specdeck-chat-followup}).
The framework is designed to be technique-agnostic, so data from different experiments can be analysed in the same report.
SpecDeck is open source, free for academic and commercial use, and can be installed in the Claude Code\cite{anthropic_claude_code_2025} and ChatGPT\cite{openai_introducing_codex_2025} desktop apps.

We evaluated SpecDeck using 593 raw experimental measurements that have not previously been published.
Of these, 335 were acquired for this work, and the remaining 258 were recovered from earlier research projects.
These include 467 NMR spectra and 62 MS measurements, along with a smaller number of IR and UV--visible spectra, cyclic voltammograms, magnetic susceptibility measurements, and X-ray diffraction data.
The measurements range from routine characterisation to specialised experiments, and were made on more than 100 sample preparations that include purified compounds, crude reaction products, reacting mixtures, and failed reactions.
The full dataset is publicly available\cite{specdeck_dataset_2026}.

\begin{figure*}[p]
    \vspace*{-5mm}
    \centering
    \includegraphics[width=\linewidth]{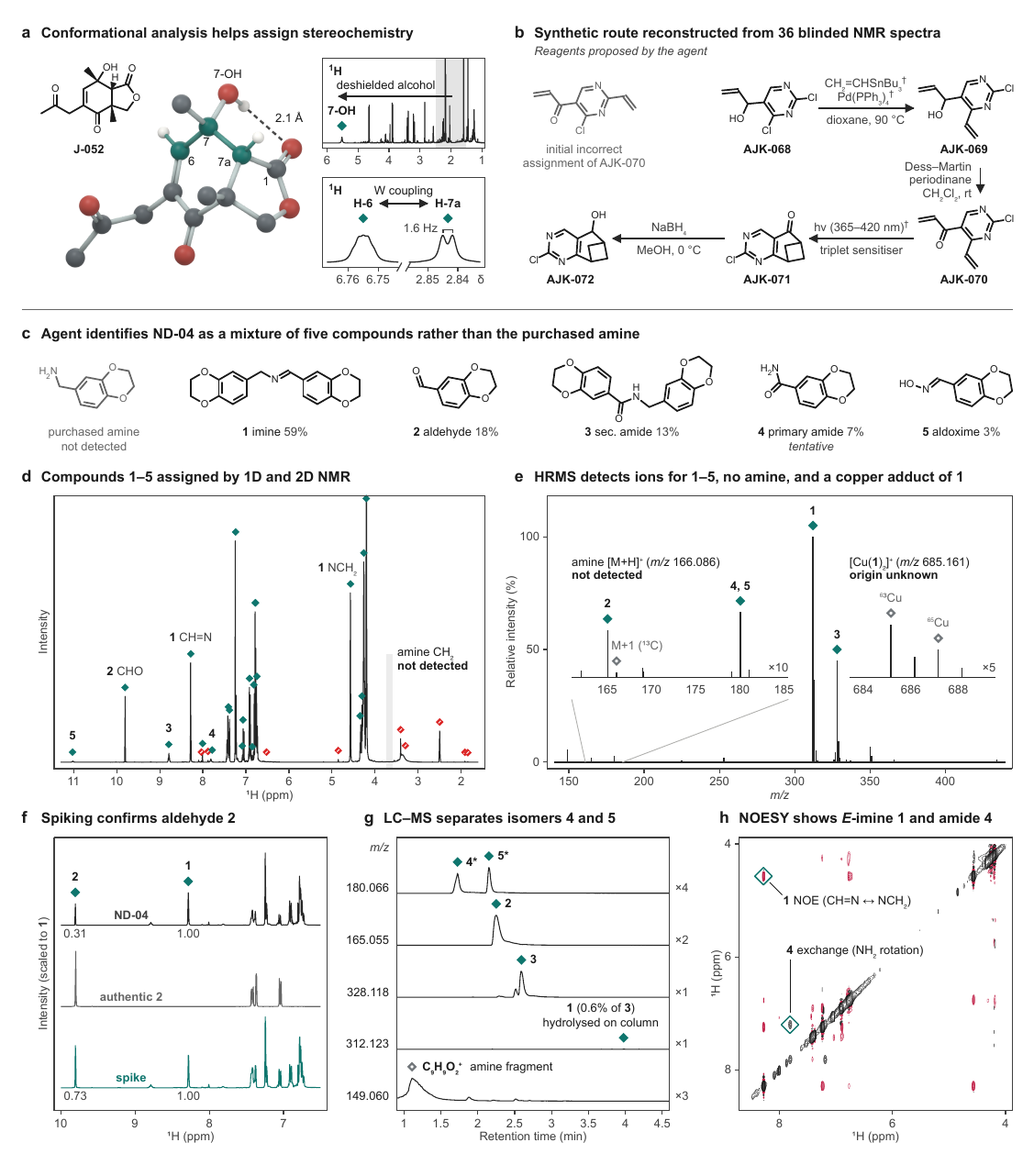}
    \caption{Structure elucidation and mixture analysis by Opus 5.5 in SpecDeck. (a) Relative configuration of J-052 solved from $^1$H, $^{13}$C, COSY, HSQC, and HMBC spectra using conformational analysis (181 observations). The agent identified a deshielded hydroxyl, implying an intramolecular hydrogen bond, and a W-type coupling, providing constraints which were compared against Boltzmann-weighted conformer ensembles of candidate stereoisomers. The selected candidate (shown) satisfied both constraints. (b) Synthetic route reconstructed from 36 $^1$H, $^{13}$C, COSY, HSQC, and HMBC spectra supplied in random order with identifying metadata removed (672 observations). Spectra were recorded on crude material, column fractions, and characterisation samples of the five compounds. $\dagger$ Proposed reagent differs from published route\cite{kerckhoffs_bcheps_2026}. Grey structure is the initial incorrect assignment of AJK-070 from its spectra alone. (c) Five compounds assigned from $^1$H, $^{13}$C, DEPTQ, $^{19}$F, COSY, HSQC, and HMBC spectra, with approximate mol\% from $^1$H integrals. Purchased amine (grey) was inferred from the molecular formula but was not detected. (d) $^1$H spectrum with assigned signals. (e--h) Follow-up HRMS, spiking, LC--MS, and NOESY data analysed by the same agent (401 observations across c--h). * Tentative assignment.}
    \label{fig:nd-isomers}
    \vspace*{-6mm}
\end{figure*}

We show that coding agents can analyse raw experimental data in depth, reason across multiple specialised experiments, and pursue open-ended inquiry, together demonstrating a set of capabilities required for chemical discovery.
We begin by showing how SpecDeck makes the work of agents auditable, allowing chemists to trace each claim to the measurements that support it (Fig.~\ref{fig:specdeck-chat-followup}).
We then evaluate the ability of agents to elucidate structures from raw NMR data using 66 samples (Fig.~\ref{fig:nd-isomers}a,b).
We agreed with 63 of the structures proposed by Opus 5.5\cite{anthropic_opus55_system_card_2026} and 58 of those proposed by Astra 6.2\cite{openai_astra_system_card_2026}, and in most of the remaining cases the agent had determined that the data were insufficient for a firm assignment and proposed experiments to resolve the uncertainty.

We then present three examples of prospective investigations using SpecDeck.
In each case, we ran additional experiments to verify hypotheses that were proposed by the agents during our evaluation.
In the first, the agents found that a sample we expected to be a single compound was a mixture of five compounds, which we then confirmed by NMR and mass spectrometry (Fig.~\ref{fig:nd-isomers}c--h).
In the second, the agents found that a fused pyrazole was interconverting between two tautomers, which we then explored further by varying the concentration, temperature, and solvent (Fig.~\ref{fig:nc04-tautomer-main}).
In the third, the agents found that a mixture of five compounds was reacting and identified more than 50 species in the data, 9 of which we confirmed in control experiments (Fig.~\ref{fig:nx5x-mixture-insights}).
In each case, the analysis was completed by agents in SpecDeck, and their findings guided the experiments that we ran.

Finally, we present a case study in which an agent revised the structure of a taxane reported in a 2017 thesis\cite{fernandez_rodriguez_thesis_2017} (Fig.~\ref{fig:abc-aligned}).
In doing so, it uncovered evidence of a previously unrecognised enzymatic oxidation of a taxane core, installing a hydroxyl group at the \mbox{C-7} position to match that found in the \mbox{anticancer} drug Taxol.
The \mbox{thesis} had set out to find a transformation of this kind, but the outcome went unrecognised for nine years until our agent re-examined the original data using SpecDeck.
To the best of our knowledge, the \mbox{C-7} hydroxylation of a sparsely oxygenated taxane core has not previously been reported\cite{kaspera_cytochrome_2006,lai_oxidase_2026,kanda_two-phase_2020,chau_taxol_2004}.

A further 79 case studies across a range of analytical techniques are provided as PDF reports in the Supplementary Information.
These were designed by a separate agent that selected the raw data and wrote the prompt for each, and the resulting reports are reproduced without editing.
The Appendix includes 27 figures selected from these case studies and structure elucidation reports, built directly from views captured within the interactive SpecDeck workspace (Appendices~\ref{app:structural-reassignment}--\ref{app:integrated-analysis}).

\section{Auditable analysis with SpecDeck}

SpecDeck is a framework in which coding agents analyse experimental data and record their analyses in interactive reports that chemists can audit (Appendix~\ref{app:specdeck-architecture}).
Agents work directly on the data files produced by analytical instruments, which we refer to as raw data, rather than on peak lists or text descriptions derived from them.
Given a user-specified objective, the agent writes and executes code to analyse these files.
The agent chooses which findings to document in the report and records each as an \textit{observation} at its location, such as a peak in a spectrum.
The agent also records molecular structures for the analyte and for any other compounds it identifies.
Observations that share an underlying physical source, such as the same proton seen in multiple spectra, are linked via an \textit{entity}.
An entity is then \textit{assigned} to atoms within a molecule, or to the molecule as a whole, and any ambiguity in the assignment is preserved.
These links allow a chemist to trace each assignment back to the experimental observations that support it. 

Figure~\ref{fig:specdeck-chat-followup} shows an example analysis of a pentacyclic lactone\cite{zong_daphnenoid_2024}. %
The agent was provided with one- and two-dimensional NMR spectra and high-resolution mass spectrometry (HRMS) data, and was prompted to determine the structure and assign the signals.
The agent solved the structure and recorded 221 observations, of which 134 were assigned to the analyte and the remainder to residual \mbox{solvents}, impurities, and spectral artefacts.

The chemist can inspect any observation by selecting it in the viewer (Fig.~\ref{fig:specdeck-chat-followup}).
For example, in Fig.~\ref{fig:specdeck-chat-followup}, the chemist has selected an observation in the \(^1\)H spectrum. This opens the description recorded by the agent and highlights the assigned proton on the molecular structure.
Similarly, the chemist can select an atom on the molecular structure to highlight its assigned signals in the spectrum.
The selection is automatically included as context when the chemist next prompts the agent, for example to justify a claim, explain the chemistry related to an observation, or re-examine an assignment that appears incorrect.
Further examples of navigation are shown in Appendix~\ref{app:evidence-navigation}.
The chemist can also request a PDF report summarising the agent's findings.
The report for this example is provided in full with its prompt in Appendix~\ref{app:example-characterisation-report}.

\section{Agents elucidate structures from raw data}

To assess the ability of agents to analyse NMR data, we assembled a dataset of 66 samples comprising 379 spectra and asked the agents to elucidate the structures and assign the signals (Appendix~\ref{app:benchmark-samples}).
We tested SpecDeck using Opus 5.5 and Astra 6.2 agents running in sandboxes without access to web search.
Each agent was prompted to characterise a sample and produce both a SpecDeck report and a PDF report.
During our assessment, the agents corrected our understanding of the samples in seven cases; these included compounds that had been mislabelled in our inventory, mixtures we had expected to be a single compound, and a structure that had been incorrectly assigned in a previous thesis (Appendix~\ref{app:seven-corrections}).
In each case, we used SpecDeck to inspect the evidence behind the analysis and verify the agents’ conclusions.

After correcting our expected structures in these seven cases, we agreed with 63 of the 66 characterisations proposed by Opus 5.5 and 58 of those proposed by Astra 6.2.
The Opus 5.5 agent proposed an incorrect structure for three samples: for \mbox{J-052} and \mbox{AJK-070} the agent stated that the available data could not confirm its assignment (both discussed below), and the third missed the oxygen on a pyridine N-oxide (Appendix~\ref{app:two-model-cases}).
The Astra 6.2 agent stated its uncertainty in all eight of its remaining cases, leaving part of the structure unresolved for five samples and describing its proposal as provisional for three (Appendix~\ref{app:two-model-cases}).
Each of the PDF reports generated by the agents can be found in the Supplementary Information.
We used Opus 5.5 for the remainder of this work \mbox{unless} otherwise stated.

The agents wrote their own scripts to examine the spectra, with Opus 5.5 producing 44,857 lines of code across the 66 \mbox{analyses}.
These included scripts for routine tasks such as picking peaks and measuring integrals, as well as more specialised scripts for reprocessing raw time-domain data and running quantum-mechanical spin-system simulations for fitting complex multiplets (Appendix~\ref{app:gallery-multiplets} and~\ref{app:agent-images-nmr}).
Using these scripts alongside their own chemical reasoning, the agents assigned signals to the analyte and impurities, and accounted for artefacts such as aliased peaks (Appendix~\ref{app:gallery-impurities} and~\ref{app:gallery-artefacts}).
A total of 6,747 observations were recorded across these analyses, each with a description that can be inspected in SpecDeck. 
The agents took 22.8~$\pm$~10.9~minutes per task, with an estimated cost of \$8.53~$\pm$~2.18 in tokens (mean~$\pm$~s.d.), including approximately 7~minutes and \$3.30 spent generating the final PDF report.
This cost is modest compared with the cost of synthesising a compound, and in almost every case the analysis took less time than the \mbox{spectrometer} needed to acquire the spectra.

The agents often went beyond routine characterisation, for example by analysing the three-dimensional structures of molecules.
In the case of J-052, the agent initially assigned one stereocentre incorrectly, but explicitly stated that the assignment was tentative in the absence of nuclear Overhauser effect (NOE) data (Fig.~\ref{fig:nd-isomers}a).
We prompted the agent to re-analyse the stereocentre using the data it already had access to, and it found two signals in the routine spectra that may easily be overlooked.
The agent noticed that the hydroxyl proton was deshielded compared with a typical alcohol and inferred that the hydroxyl group was forming an intramolecular hydrogen bond.
It also found a W-type coupling that required the coupled protons and atoms between them to be coplanar (Fig.~\ref{fig:nd-isomers}a).
The agent then generated Boltzmann-weighted conformer ensembles for each candidate stereoisomer and compared them against these constraints.
This comparison favoured the alternative configuration at the stereocentre, and the agent revised its assignment (Fig.~\ref{fig:nd-isomers}a).
The SpecDeck report included three-dimensional visualisations of the molecule with the relevant features highlighted to make the reasoning behind the assignment easier to follow (Appendix~\ref{app:reasoning-jeremy052}).
The agent also predicted NOE contacts, and we found the corresponding cross peaks in a withheld NOESY spectrum, further supporting the assignment.
Similar conformational analysis was performed in 17 of the 66 \mbox{characterisation} tasks. %
This shows that agents can examine subtle features of spectra and run specialised computational analyses in order to derive insights about a molecule.

Each of these analyses considered a single sample, but in some cases the structure of a compound cannot be solved directly and must instead be inferred from a downstream product.
This was the case for AJK-070, for which Opus 5.5 assigned the incorrect regioisomer but explicitly stated that the HMBC evidence for this assignment was weak, and that the alternative regioisomer could not be excluded using the available data (Fig.~\ref{fig:nd-isomers}b).
To test whether the agent could use downstream products to help infer a structure, we provided a fresh Opus 5.5 agent with all 36 spectra from the five-step synthesis in which AJK-070 was an intermediate and asked it to reconstruct the synthetic route from the NMR data alone (Appendix~\ref{app:gallery-ajk-blind}) \cite{kerckhoffs_bcheps_2026}.
The data were blinded such that the agent had to determine which spectra belonged to each compound.
The agent correctly solved all five compounds, produced a SpecDeck report containing the 36 annotated spectra, drew the reaction scheme, and gave plausible reagents for each step.
Our own assignment of \mbox{AJK-070} had relied on the connectivity of the downstream cycloaddition product, and the agent reached this assignment using the same argument.
The agent here used conditional evidence from related compounds to interpret spectra that were ambiguous on their own.

\begin{figure*}[t]
    \centering
    \includegraphics[width=\linewidth]{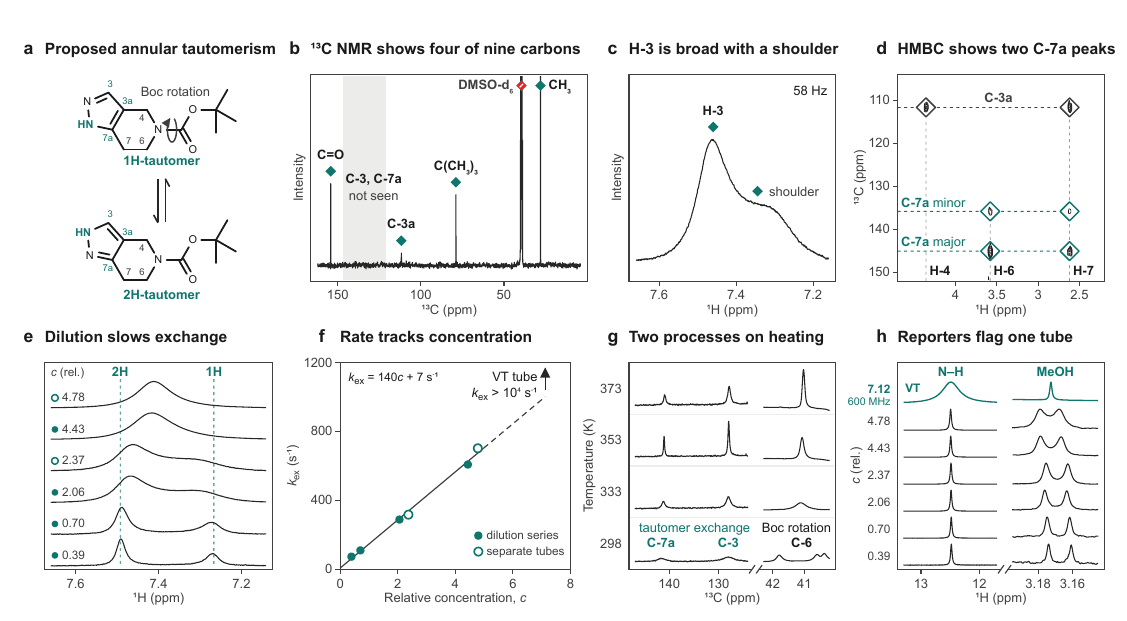}
    \caption{Analysis of tautomer exchange in NC-04 by Opus 5.5 in SpecDeck. The agent was provided with 34 NMR spectra, and it recorded 419 observations in SpecDeck during its analysis. Panels a--g show seven of the 56 views in the agent's SpecDeck report, adapted for publication. (a) The two annular tautomers and rotation of the \textit{tert}-butoxycarbonyl (Boc) group. (b--d) Evidence cited in the original characterisation: two pyrazole carbons (C-3 and C-7a) absent from the $^{13}$C spectrum, a shoulder on the broad pyrazole C--H signal (H-3), and two HMBC peaks for C-7a. (e) H-3 signal at six relative concentrations $c$, measured against residual DMSO-\textit{d}$_5$ (400 MHz, 298 K). (f) Exchange rate against relative concentration for each sample; the sample used for the variable-temperature (VT) experiments does not follow the trend and has much faster exchange (arrow). (g) $^{13}$C spectra of the VT sample on heating (600 MHz), in which C-3 and C-7a sharpen and the C-6 signals coalesce. (h) N--H and methanol CH$_3$ signals of the seven DMSO-\textit{d}$_6$ samples at 298 K; only the VT sample (teal) shows a broad N--H signal and a methanol singlet.}
    \label{fig:nc04-tautomer-main}
\end{figure*}

\begin{figure*}[p]
    \centering
    \includegraphics[width=\linewidth]{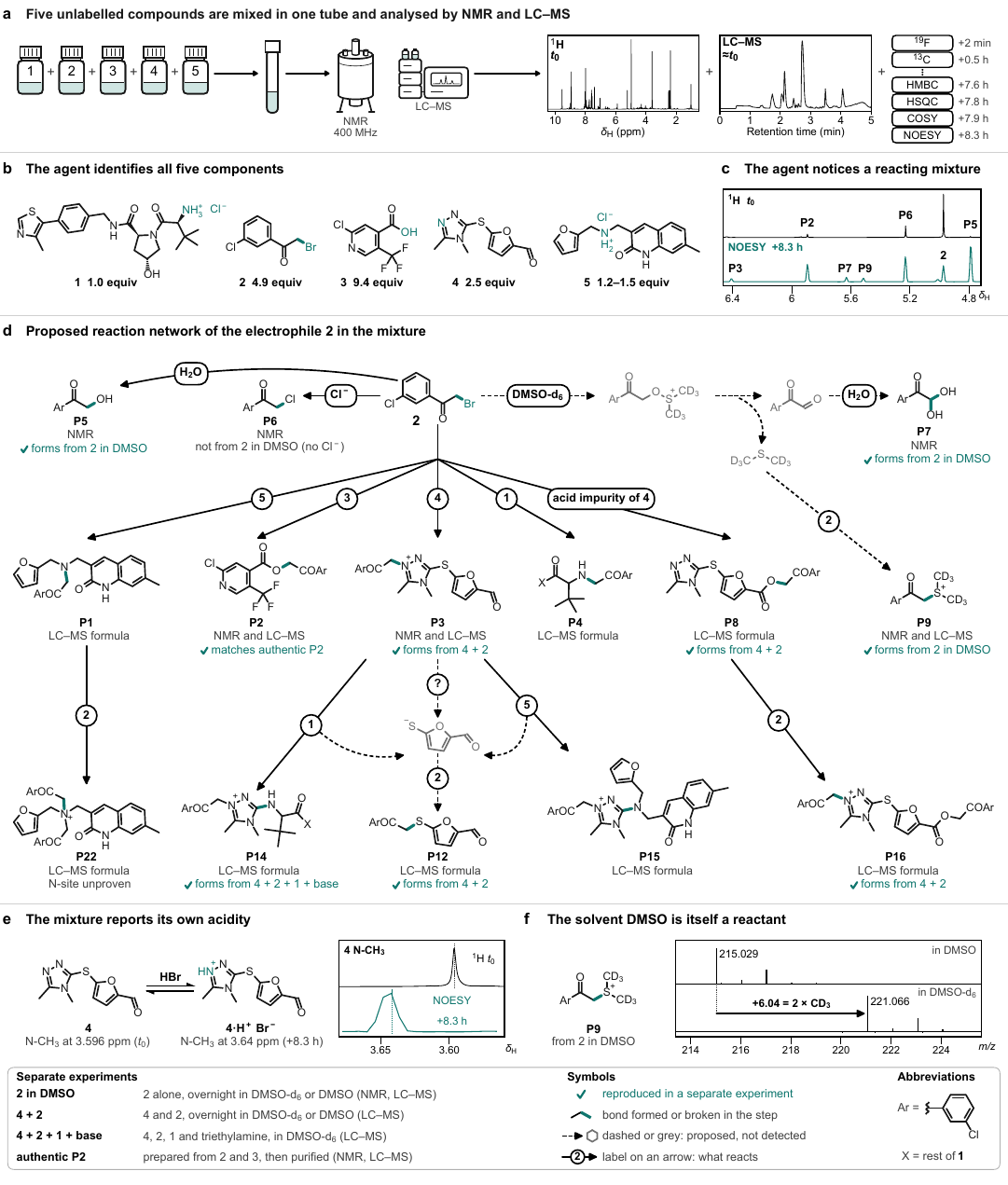}
    \caption{Analysis of a reacting mixture of five compounds by Opus 5.5 in SpecDeck. Across four stages of analysis, the agent was provided with 17 NMR spectra and 18 LC--MS runs, and it recorded 633 observations in SpecDeck. (a) The compounds were mixed in DMSO-\textit{d}$_6$; the $^1$H NMR and LC--MS data were recorded close to sample mixing ($t_0$), and the 2D NMR experiments followed up to 8.3 h later due to the NMR queue. (b) Five components identified by the agent, with equivalents relative to \textbf{1} estimated from the {$^1$H} spectrum at $t_0$. The agent recognised \textbf{1} as the E3 ligase ligand VH032 amine and took its stereochemistry from the commercial compound, noting that the NMR shifts match literature values for this diastereomer. (c) $^1$H spectrum at $t_0$ and the NOESY diagonal at 8.3 h; the labelled signals are the CH$_2$ protons of \textbf{2} and the corresponding protons of its products. (d) The part of the reaction network that the agent proposed for the original mixture. The label under each product gives the evidence for its structure, and a teal tick marks a product that we reproduced in a separate experiment. (e) N-methyl signal of \textbf{4} at $t_0$ and at 8.3 h; the agent attributed the change in chemical shift to acidification of the mixture by release of hydrogen bromide in the reactions. (f) Mass spectra of \textbf{P9} formed from \textbf{2} in DMSO and in DMSO-\textit{d}$_6$; the difference of 6.04 Da corresponds to two CD$_3$ groups, and the agent used it to trace both methyl groups of \textbf{P9} to the solvent.}
    \label{fig:nx5x-mixture-insights}
    \label{fig:nx5x-reaction-network-cut46}
    \vspace*{-11mm}
\end{figure*}

\begin{figure*}[t]
    \centering
    \includegraphics[width=\linewidth]{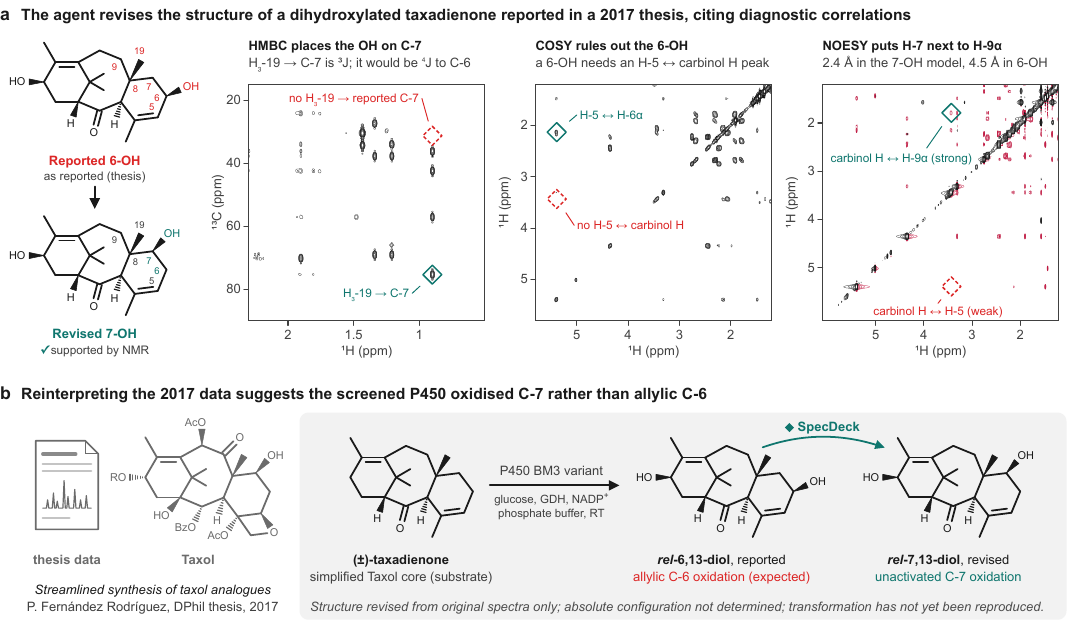}
    \caption{Revision of a dihydroxylated taxane structure reported in a 2017 thesis\cite{fernandez_rodriguez_thesis_2017}, by Opus 5.5 in SpecDeck. The agent was provided with seven NMR spectra, and it recorded 231 observations in SpecDeck during its analysis, of which 160 were assigned to the compound. (a) The reported and revised structures, with regions of the HMBC, COSY, and NOESY spectra showing the evidence for the revision (teal, correlations supporting the 7,13-diol; red, correlations predicted for the 6,13-diol that are absent or weak). (b) Provided with the thesis, Fable 5.2 concluded that the P450$_{\mathrm{BM3}}$ enzyme variant had hydroxylated the unactivated \mbox{C-7} position, rather than the allylic \mbox{C-6} position reported in the thesis.}
    \label{fig:abc-aligned}
\end{figure*}

\section{Multi-technique analysis of a mixture}

The sample labelled ND-04, expected to contain a primary amine, was identified by the agent as a mixture of five compounds, none of which was the compound we had purchased (Fig.~\ref{fig:nd-isomers}c).
The agent initially resolved this mixture using seven NMR spectra.
When also given the formula of the expected compound, it inferred that we had expected the primary amine but stated that it was not detected. 
We ran additional NMR, HRMS, and liquid chromatography--mass spectrometry (LC--MS) experiments, which supported the agent's assignments.

We then provided the agent with all 17 experiments, without describing what each one was, to test whether it could interpret the NMR, HRMS, and LC--MS data together.
The agent recorded 401 observations across the experiments and produced 45 views in SpecDeck (Fig.~\ref{fig:nd-isomers}c--h).
The agent found support for all five compounds in both the NMR and mass spectrometry data, and we summarise parts of this analysis below.

From the original NMR data, the agent had identified an imine as the main component ($\sim$60\%), together with an aldehyde, a secondary amide, an oxime, and a tentatively assigned primary amide (Fig.~\ref{fig:nd-isomers}c).
In the HRMS data, the agent found ions supporting the imine, the aldehyde, and the secondary amide, along with one ion that could correspond to either the oxime or the primary amide (these are isomers and have the same mass), and found no ion for the amine.
In the NOESY spectrum, the agent found an NOE supporting the \textit{E} geometry of the imine, and an exchange cross peak that it attributed to rotation of the NH$_2$ group of the primary amide (which raised the agent's confidence in this assignment from tentative to supported).
Among the $^1$H spectra, the agent identified one sample as the authentic aldehyde and recognised another as the mixture with the aldehyde added; the aldehyde signals increased in this spiked mixture, and no new signals appeared, which confirmed the assignment.
The LC--MS run resolved two peaks with the mass shared by the oxime and the primary amide, showing that two isomers were present, and the agent tentatively assigned each peak on the basis of polarity.
The imine, the main component by NMR, was detected only at trace levels in the LC--MS run.
An early-eluting peak matched the benzylic fragment ion C$_9$H$_9$O$_2^+$ (\textit{m/z} 149.060), and its short retention time and fragmentation are consistent with the parent compound being the primary amine.
Considering these \mbox{observations} together, the agent concluded that the imine had largely hydrolysed on the acidic column (Fig.~\ref{fig:nd-isomers}e--h).

The agents examined HRMS and LC--MS data in depth across all of our tasks, routinely assigning molecular ions, adducts, and fragments (Appendix~\ref{app:gallery-lcms} and~\ref{app:gallery-fragmentation}).
They followed best practices, such as recognising detector saturation and using the unsaturated tails of peaks to measure isotope ratios (Appendix~\ref{app:gallery-artefacts} and~\ref{app:gallery-lcms}).
The agents also demonstrated more complex reasoning, such as considering co-elution and fragmentation patterns to determine which ions came from the same compound (Appendix~\ref{app:gallery-lcms}).
These results show that agents can interpret data from multiple analytical techniques together, using evidence from each to support and refine their conclusions.

\section{Investigating the dynamics of a molecule}

The agents sometimes highlighted physical phenomena occurring in our samples. 
For example, in NC-04, the agent stated that the molecule was interconverting between two tautomers at a rate visible on the NMR timescale (Fig.~\ref{fig:nc04-tautomer-main}a; Appendix~\ref{app:gallery-tautomer-navigation}).
As evidence, it cited a shoulder on the broad signal of the pyrazole \mbox{C--H}, the absence of two pyrazole carbons from the $^{13}$C NMR spectrum, and two peaks corresponding to one of the pyrazole carbons in the HMBC spectrum (Fig.~\ref{fig:nc04-tautomer-main}b--d).
Annular tautomerism is well documented in pyrazoles\cite{claramunt_tautomerism_2006}, although we had not expected to see it in this sample, and we wanted additional evidence to distinguish it from rotation of the \textit{tert}-butoxycarbonyl (Boc) group.
We recorded additional spectra at a range of concentrations and temperatures and in two solvents to verify the agent's proposal of tautomer exchange, and these supported its original finding (Fig.~\ref{fig:nc04-tautomer-main}e--h; Supplementary Information).

These spectra also contained enough information to calculate thermodynamic and kinetic properties, such as equilibrium populations, exchange rates, and energy barriers.
We gave all 34 spectra to a new agent without describing how each sample was prepared or why each experiment was run.
It recorded 419 observations in SpecDeck and calculated each property without being told to do so.
A summary of the analyses performed by the agent is given below.

The shape of the pyrazole \mbox{C--H} signal depended on the concentration of the sample, with the agent measuring relative concentration against the residual DMSO-\textit{d}$_5$ solvent peak (Fig.~\ref{fig:nc04-tautomer-main}e).
The agent fitted this shape with a two-site exchange model\cite{mcconnell_reaction_1958} to calculate an exchange rate for each sample, and found the rate increased linearly with concentration from 73 to 706~s$^{-1}$ (Fig.~\ref{fig:nc04-tautomer-main}f).
From this, the agent concluded that the proton transfer was bimolecular, occurring through self-association of the pyrazole.
The same fit gave the two tautomers in a 60:40 ratio, which corresponds to a free energy difference of 1.0~kJ~mol$^{-1}$ at 298~K.
The pyrazole C--H signal was sharp in chloroform, which the agent found consistent with fast exchange and strong self-association in a non-competing solvent.
On heating from 298 to 353~K, the signals of the two pyrazole carbons sharpened, and the two C-6 signals coalesced (Fig.~\ref{fig:nc04-tautomer-main}g).
The agent attributed the sharpening to faster tautomer exchange and estimated an apparent activation energy of 33~kJ~mol$^{-1}$, although this value applies only to the sample that was heated, as discussed below.
It attributed the coalescence to rotation of the Boc group and estimated a free energy of activation of 65~kJ~mol$^{-1}$.
The agent noticed that the pyrazole signals broadened again at 373~K, showing that the tautomer exchange had slowed; it stated that the cause for this was uncertain, but noted that loss of the self-association needed for proton transfer was a plausible explanation.

During this analysis, the agent found that the sample used in the temperature experiments was interconverting at least 20 times faster at 298~K than predicted for its concentration.
The agent explored this sample further, noting that the N--H signal was much broader in this sample than in the others, and a new agent continuing the analysis found that the methyl doublet of trace methanol had collapsed to a singlet (Fig.~\ref{fig:nc04-tautomer-main}h; Appendix~\ref{app:gallery-nc04-probes}).
These two signals act as reporters of labile-proton exchange\cite{wendt_methanol_1998}, which was high only in this sample, and the agent proposed that a trace acid or base could be catalysing the tautomerisation in this case.

We had not intended for the sample conditions in the variable temperature experiments to differ.
In this case, the agent recognised the outlier and used trace reporter signals to infer the conditions in the NMR tube at the time of measurement.
This suggests that agents could infer experimental conditions from raw data, rather than relying solely on documented protocol.
Together, these results show that agents can closely examine signals in raw data, fit physical models, and derive thermodynamic and kinetic parameters from them.

\section{Mapping the reactions of five compounds}

To test whether agents could analyse a more complex mixture, we pooled five arbitrarily chosen compounds, recorded LC--MS and NMR data, and asked the agent to identify all five components (Fig.~\ref{fig:nx5x-mixture-insights}a).
The agent correctly identified the five compounds which had been mixed in the sample, including one that had been \mbox{mislabelled} in our inventory (Fig.~\ref{fig:nx5x-mixture-insights}b).

The agent also found that the sample was reacting.
The mislabelled compound was \mbox{3-chlorophenacyl} bromide (\textbf{2}), a reactive electrophile that we had not intended to add to the mixture.
In \mbox{addition}, because the sample was queued on a shared instrument, the NMR spectra were acquired independently over eight hours.
The agent recognised that this sample was reacting by comparing the $^1$H spectrum (which had been acquired soon after mixing) and the NOESY spectrum (which was measured 8.3 hours later).
It noticed that one signal between 4.7 and 6.5~ppm had decreased and six had grown, which it attributed to compound \textbf{2} being consumed and six products forming (Fig.~\ref{fig:nx5x-mixture-insights}c).
Additionally, several signals shifted downfield, such as the \textit{N}-methyl signal of the triazole component (\textbf{4}), which the agent attributed to the mixture becoming more acidic as the reactions released hydrogen bromide (Fig.~\ref{fig:nx5x-mixture-insights}e).
From this, the agent proposed seven products that had formed in the mixture.
When we were reviewing this analysis in SpecDeck, we prompted the agent to explore the evidence further and it proposed that these products were themselves reacting, with over 50 species identified in the data.
We ran additional control experiments to verify these claims, and confirmed nine of the proposed products (Fig.~\ref{fig:nx5x-mixture-insights}d). 
We provided the accumulated data to an agent across three separate prompts, followed by a fourth prompt to consolidate its findings.
The full \mbox{analysis} contained 633 observations and produced 27 PDF pages, which can be read in the Supplementary Information.
Two examples of the \mbox{analysis} performed by the agent are summarised below.

The agent used isotope labelling to track atoms through a reaction of \textbf{2} with the solvent (Fig.~\ref{fig:nx5x-mixture-insights}f).
It had identified the glyoxal hydrate \textbf{P7} by NMR and attributed it to Kornblum oxidation\cite{kornblum_new_1957} of \textbf{2} by DMSO.
One control experiment was \textbf{2} in DMSO and in DMSO-\textit{d}$_6$, analysed by LC--MS.
The agent compared the masses, identified a product (\textbf{P9}) that was 6.04~Da heavier in the deuterated solvent, and determined that both of its methyl groups had derived from the solvent.
It proposed that the dimethyl sulfide released by the Kornblum oxidation had been trapped by \textbf{2} to form \textbf{P9} (Fig.~\ref{fig:nx5x-mixture-insights}d).

Among the secondary reactions identified by the agent was the formation of \textbf{P12}.
In a control experiment where \textbf{4} was mixed with \textbf{2}, the agent identified a mass corresponding to the thioether \textbf{P12}, which it proposed had arisen from the release of a thiolate from \textbf{4} or \textbf{P3} and subsequent trapping by \textbf{2} (Fig.~\ref{fig:nx5x-mixture-insights}d).
Following the consolidation prompt, the agent used the previously identified compounds to enumerate products that could have formed in the original reaction mixture. 
It searched the LC--MS and found masses for \textbf{P12}, \textbf{P14} and \textbf{P15}.
It proposed that \textbf{P14} and \textbf{P15} had formed through displacement of the thiolate from \textbf{P3} by the amines \textbf{1} and \textbf{5}, respectively.
As the control experiment contained no amine, the agent stated that a different nucleophile must have released the thiolate in that experiment.
It suggested water, bromide, or DMSO, noting that the longer reaction time of the control would have allowed a weaker nucleophile to react.

This case study shows that agents can consider large quantities of information and analyse a network of reactions.
We have not isolated and characterised every product in the proposed network; however, SpecDeck allowed us to check that each claim was supported by evidence and to prompt the agent to explain any part of the \mbox{analysis} that was not clear.
These results suggest that agents could be used to analyse other complex systems, such as catalytic cycles or the crude products of high-throughput reaction screens.

\section{Enzymatic \mbox{C-7} hydroxylation of a taxane core}

In this final case study, the agent revised a taxane structure previously reported in a 2017 thesis\cite{fernandez_rodriguez_thesis_2017} and uncovered an enzymatic \mbox{C-7} hydroxylation that the thesis had aimed to discover but had not recognised at the time (Fig.~\ref{fig:abc-aligned}).

Taxol (paclitaxel) is widely prescribed for the treatment of several cancers\cite{weaver_how_2014}.
Its taxane core is highly oxygenated and stereochemically complex, which makes the synthesis of Taxol and of new analogues challenging\cite{kanda_two-phase_2020}.
To address this, the thesis set out to find a simpler route to such analogues through enzymatic hydroxylation of a taxane core, with particular interest in ``enzymes that achieve oxidation at positions that are inaccessible to traditional chemical reagents''\cite{fernandez_rodriguez_thesis_2017}.

The taxane was one of several natural-product-like compounds whose NMR data were provided by J.R. to assess the ability of agents to solve more complex structures (Appendix~\ref{app:benchmark-samples}).
We were not told the identities of the compounds until after J.R. had \mbox{reviewed} the agent’s proposed structures.
The taxane had previously been reported as the 6,13-diol, but the agent proposed the 7,13-diol (Fig.~\ref{fig:abc-aligned}a).
The SpecDeck report included 30 observations supporting the assignment at the disputed C-6 and \mbox{C-7} positions, and after reviewing the report and reinspecting the spectra, J.R. (who supervised the original work) agreed with the revised structure.

We provided the thesis\cite{fernandez_rodriguez_thesis_2017} and NMR data to a second agent and asked it to examine the assignment and explain the chemical implications (Fable 5.2, Appendix~\ref{app:prompt-taxane-fable}).
The agent concluded that the \mbox{enzyme} used in the reaction had hydroxylated the unactivated \mbox{C-7} position, rather than the chemically more reactive allylic \mbox{C-6} position as was previously believed (Fig.~\ref{fig:abc-aligned}b).
Additionally, the agent wrote that the new stereocentre ``has the 7$\beta$-hydroxyl orientation found in taxol, so the enzyme installs a taxol-type oxygenation directly''.
The revised assignment suggests that the experiment achieved the type of selective oxidation that the \mbox{thesis} had set out to find, but this outcome had gone unrecognised until an agent re-examined the original data in SpecDeck.

To the best of our knowledge, the \mbox{C-7} hydroxylation of a sparsely oxygenated taxane core has not previously been reported\cite{kaspera_cytochrome_2006,lai_oxidase_2026,kanda_two-phase_2020,chau_taxol_2004}.
As a \mbox{direct} result of the agent's analysis in SpecDeck, we are \mbox{re-evaluating} this and related transformations reported in the thesis, with a view to informing current efforts on terpenoid hydroxylation.

\section{Discussion}

We have shown that agents can \mbox{analyse} raw experimental data in depth, accounting for signals from major components down to trace impurities, and extracting information such as molecular identity, conformation, and physicochemical properties.
Furthermore, we have shown that agents can connect evidence across multiple experiments to produce detailed descriptions of what is occurring within a sample, such as describing how species interconvert and react with one another.
Finally, we have shown that agents have the capacity for open-ended inquiry, identifying unexpected features in the data, exploring possible explanations, and highlighting hypotheses for further investigation.
These capabilities are essential for chemical discovery.

SpecDeck provides an automated and auditable analysis of analytical chemistry measurements.
This auditability allows chemists to verify and critique the claims made by agents, which takes substantially less effort than performing the same \mbox{analysis} from scratch.
For example, across our 66 samples, the agents highlighted seven instances where samples were degraded, mislabelled, or mischaracterised.
In one of these cases, the agent proposed a taxane structure that contradicted its previously reported assignment.
By inspecting the evidence in SpecDeck, we could verify the agent’s analysis \mbox{without} having to manually solve the structure ourselves, leading us to uncover evidence of a previously unrecognised and potentially valuable enzymatic oxidation of a precursor to the anticancer drug Taxol.

Similarly, SpecDeck allowed us to identify errors made by the agents. 
In most of these cases, the agent had judged the evidence to be insufficient for a firm assignment, and explicitly stated this uncertainty along with proposing the experiments needed to resolve it. 
In other cases, errors arose from overlooking or misinterpreting signals, and we could identify both by manually inspecting the observations recorded on each spectrum.
As such, we believe SpecDeck will prove useful in prospective settings, allowing chemists to verify claims made by agents, and to identify cases where the agents might be wrong.

We have demonstrated that agents can use SpecDeck across a broad range of analytical techniques and tasks.
While our evaluation primarily focused on NMR and MS, the Appendix and Supplementary Information include additional examples with infrared spectroscopy, UV--visible spectroscopy, cyclic voltammetry, magnetic susceptibility, powder X-ray diffraction, and single-crystal X-ray diffraction (Appendices~\ref{app:analysis-gallery} and~\ref{app:integrated-analysis}).
For every technique we have tested, the agents were able to analyse these data and produce auditable reports in SpecDeck with a similar breadth and depth of analysis to that shown for NMR and MS in the case studies above.
We expect these capabilities to extend beyond what we have evaluated, though this remains to be explored.

Expert knowledge remains essential to critically evaluate the interpretations proposed by agents, distinguish established findings from plausible hypotheses, assess their chemical significance, and design experiments to resolve ambiguities. 
SpecDeck is specifically designed to support this process by making the evidence and chemical rationale underlying each interpretation accessible and open to interrogation.
The acceleration of both routine characterisation and more sophisticated analytical investigations will allow chemists to investigate chemical phenomena that would previously have been \mbox{prohibitively} time-consuming to examine.
Furthermore, the interactive nature of SpecDeck means that it can act as a training tool, allowing researchers to develop analytical expertise by appreciating and exploring the chemical \mbox{principles} underpinning individual assignments.
We envisage that the combination of human chemical expertise with the speed, breadth and depth of agent-led analysis will open new avenues for discovery across the chemical sciences.

The complexity of analyses that agents can complete, along with the speed at which they do so, changes what we as scientists can do.
For example, full signal assignment, conformational analysis, and derivation of physical parameters are likely to become standard for every molecule that is characterised.
Collected across many compounds, these annotations would allow the creation of datasets rooted in experimental measurements, against which models such as those predicting solution-phase conformation and reaction outcomes could be parameterised and tested.
Beyond individual compounds, mechanistic analysis and reaction monitoring may become routine for complex systems that would otherwise have required considerable effort to analyse.
This also opens the possibility of reimagining how experiments are designed, with analysis by agents considered from the outset.
For example, the pooling of compounds to increase the throughput of NMR analysis, or routinely adding reporter compounds to samples such that experimental measurements themselves carry an internal record of sample conditions.
Collaboration between chemists and agents will unlock new opportunities across chemistry, allowing us to ask questions we had not previously thought to ask.

\section*{Code availability}

SpecDeck is freely available and open source under the BSD 3-Clause licence at \url{https://github.com/oxpig/SpecDeck}. 
SpecDeck can be installed in the ChatGPT desktop app and the Claude Code desktop app using the prompt: \\
``Install SpecDeck from https://github.com/oxpig/SpecDeck''.

\section*{Data availability}

The raw experimental data and Supplementary Information, \mbox{including} all characterisation reports and case studies, are available on Zenodo at \url{https://doi.org/10.5281/zenodo.24841458}.

\bibliographystyle{naturemag}
\bibliography{references}

\section*{Acknowledgements}

We acknowledge the generations of chemists whose published research is the source of the chemical knowledge that artificial intelligence models draw upon.
We thank David Coe, Patricia Fernández \mbox{Rodríguez}, Aidan \mbox{Kerckhoffs}, Kang Yee Seah, Pinqi Wang, Xinxin Zhang, Oleksandr Zhurakovskyi, and Jiarui Zong, whose earlier synthetic work produced compounds and data analysed in this study.
We thank all members of the Oxford Protein Informatics Group (OPIG) for their support and insightful discussions throughout this project.
We thank Andrew, Trevor, and Olga Runcie for recovering the data used in several case studies in the appendix.
We thank Harry Mackenzie for helpful discussion of the project.
We thank \mbox{OpenAI} for providing a ChatGPT Pro 200 subscription and Anthropic for providing a Claude Ultra subscription, both of which were used throughout this study.
N.T.R. is supported by UK Research and Innovation (UKRI) through an EPSRC-funded PhD studentship (project reference: 2928891).

\section*{Declaration of AI use}

SpecDeck was developed using Codex with GPT-6 Astra. All figures were designed using Claude Code. The manuscript was drafted and refined with assistance from Claude and ChatGPT.

\clearpage

\section{Methods}

\subsection{System overview}

SpecDeck is a framework in which coding agents analyse analytical chemistry data and record their findings in interactive reports that can be audited.
The framework comprises Model Context Protocol (MCP) tools, skills, a scientific runtime, and an interactive viewer (Appendix~\ref{app:architecture-mcp}).
These components are distributed together as a plugin, and adapters allow the plugin to be installed into coding agent platforms; adapters currently exist for Claude Code\cite{anthropic_claude_code_2025} and Codex\cite{openai_introducing_codex_2025}, and other platforms will be supported in future releases.

\subsection{Evidence model}
A SpecDeck report is a set of linked records, and we refer to this data structure as the evidence model (Appendix~\ref{app:architecture-evidence-linking}).
Every analysis is saved as a report, and reports are stored together in the SpecDeck library (Appendix~\ref{app:architecture-report-fields}).
Reports contain the experimental data, views, observations, entities, and molecules of each analysis.
Each record includes fields that are displayed to the chemist in the viewer, as well as fields stored by the agent to retain context and provenance.
The context stored by the agent is written as free-form JSON, which can hold any information it judges useful, such as line-fitting parameters, integration baselines, and conformer energies.

SpecDeck supports experimental measurements provided as numerical data, images, and tables.
Each is stored as a dataset, with numerical data held as one- or two-dimensional arrays.
The agent creates each dataset from the supplied data files, records the processing applied, and then creates views that define how the data are displayed, for example as a line plot, a contour plot, or a heat map.
Several views can be created from one dataset to focus on regions that are relevant to the chemistry being explained.

An observation records a finding at a point or a region of a dataset (Appendix~\ref{app:architecture-evidence-linking}, panel a).
The agent describes the finding for the chemist and stores the measurements that support it, such as coupling constants or an integral.
Each observation is also classified by the agent as analyte, non-analyte, or unclassified, which sets the colour of its marker in the viewer.

An entity represents the underlying physical phenomenon that gives rise to one or more signals.
For example, the methyl protons of the ethyl group in ethyl acetate produce a single resonance, which appears as a triplet in the $^1$H spectrum and as a cross peak in the HSQC spectrum (Appendix~\ref{app:architecture-evidence-linking}, panel b).
The agent defines entities appropriate for the experiment and links observations to those entities.

Molecules are submitted by the agent as SMILES\cite{weininger_smiles_1988} or \mbox{CXSMILES}\cite{chemaxon_cxsmiles} strings and are expanded by SpecDeck into a graph representation based on \mbox{MolJSON}\cite{runcie2026MolJSON}.
The graph retains the stereochemistry of the submitted structure, and CXSMILES allows the agent to record a relative configuration.
SpecDeck adds explicit hydrogens and gives every atom a stable identifier, so that each atom can be assigned individually (Appendix~\ref{app:architecture-atom-indexing}).
Three-dimensional conformers calculated by the agent can be mapped to the same identifiers to store a geometry of the molecule.

The agent assigns observations and entities to evidence targets defined using the atom identifiers, such as individual atoms, groups of atoms, or the whole molecule (Appendix~\ref{app:architecture-atom-indexing}).
Each assignment is made in one of three modes: exact (an atom or the whole molecule), collective (a group of atoms that all contribute to a signal), or ambiguous (one of several atoms that the data cannot distinguish).
When the pairing of several signals with groups of atoms is unresolved, the agent records each possible pairing as an alternative.
In the ethyl acetate example, the $^1$H triplet and the HSQC cross peak are both linked to the entity for the methyl resonance (Appendix~\ref{app:architecture-evidence-linking}, panel b).
This entity is assigned collectively to the three methyl hydrogens, and so both signals can be traced as supporting evidence for this assignment.

\subsection{Model Context Protocol}

SpecDeck defines a set of Model Context Protocol (MCP)\cite{mcp_spec_2026} tools, which the agent uses to create and read reports (Appendix~\ref{app:architecture-mcp}).
The tools provide the interface between the agent and the report, but do not themselves analyse the data.
The interactive viewer is provided through the same interface as an MCP App\cite{mcp_apps_2026}.

Records written by the agent are verified for schema compliance, for example that an observation lies within its dataset and that every linked atom exists.
During development we tried introducing self-consistency checks of the assignments made by the agent, for example that each assigned resonance had the same chemical shift in every spectrum.
However, agents regularly found cases that the checker did not account for, such as aliased peaks in two-dimensional spectra, and would delete these observations to pass the check.
As such, we do not include any deterministic checks on the chemistry and instead rely on the agent to verify its own analysis, which the chemist can then audit in the viewer.

\subsection{Skills}
The SpecDeck skills\cite{zhang_agent_skills_2025} describe what a successful analysis should deliver, but do not prescribe a workflow to achieve this.
The agent creates its own workflow for each analysis depending on the supplied data and user prompt.
For example, the skills require the agent to record observations for every resolved signal in the NMR spectra, but the agent decides how to detect, measure, and interpret these signals.
The skills also include a style guide so that annotations are written in the language that a chemist would expect.

Progressive disclosure\cite{zhang_agent_skills_2025} is used to structure the skills so that the agent only loads instructions when required.
The entry skill gives an overview of SpecDeck and points the agent to reference files when more detail is needed.
The analysis skill is loaded when the agent is asked to analyse data, and it describes how to record observations and link them to structures.
The required depth of analysis (rapid, standard, or comprehensive) is inferred by the agent from the user prompt and determines to what extent minor components and unresolved signals are investigated.
Additional style guidance is included for NMR, MS, LC--MS, and IR to make these analyses consistent, although the agent can analyse these data without it and can also work with other techniques.

A third skill explains how to export a SpecDeck report as a PDF document, with figures drawn from its saved views.
Characterisation reports follow a standard format including a journal-style characterisation paragraph, assignment tables, and annotated spectra, whereas narrative reports present the findings in an order that best explains the chemistry (Appendix~\ref{app:agent-reports}).

\subsection{Python environment}

The agent reads supplied data files by writing its own scripts, for example to process free induction decays, extract reflections from crystallographic files, and decode proprietary vendor formats.
SpecDeck also includes an nmrglue-based reader\cite{helmus_nmrglue_2013} for processed Bruker NMR data, so that the agent does not need to write this reader for every analysis.
The agent then analyses the data by writing and running Python scripts in a scientific runtime installed with SpecDeck, which includes NumPy\cite{harris_numpy_2020}, SciPy\cite{virtanen_scipy_2020}, nmrglue, NMR-EsPy\cite{hulse_nmrespy_2022}, RDKit\cite{rdkit}, and Matplotlib\cite{hunter_matplotlib_2007}.
Blender\cite{blender} can also be installed separately to allow the agent to render three-dimensional images of molecules.

\subsection{Interactive viewer}

Records submitted through the MCP tools are shown immediately in the interactive viewer (Fig.~\ref{fig:specdeck-chat-followup}).
Each view appears as a tab, which can display experimental data, a set of molecular structures, or a reaction scheme.
Diamonds in the viewer represent observations recorded by the agent and can be inspected to read the agent's analysis.
Selecting a diamond highlights the atoms assigned to that observation, and selecting an atom shows every observation linked to it (Appendix~\ref{app:evidence-navigation}).

Selections made in the viewer are automatically added to the chat as context, along with the view that the chemist has open (Appendix~\ref{app:architecture-selection-context}).
The chemist can then prompt the agent about the selection, for example to explain an observation, to re-examine an assignment, or to analyse a region of a spectrum in more detail.
The chemist can also ask the agent to change what is shown in the workspace, for example to stack or overlay multiple spectra.

\subsection{Agent runs}
Each agent was run in a sandboxed container without web search and without any network connection other than to the model provider.
Opus 5.5\cite{anthropic_opus55_system_card_2026} was used at high reasoning effort in Claude Code (version 2.1.309)\cite{anthropic_claude_code_2025} unless otherwise stated. 
Astra 6.2\cite{openai_astra_system_card_2026} was used at high reasoning effort in Codex (version 0.169.0)\cite{openai_introducing_codex_2025}. 
The agents were run using subscriptions from the model providers, and costs were estimated from the token usage of each run at the API list price of the model.

Experimental data were provided to the agents without context on the sample preparation or the purpose of each experiment.
Each file was checked for identifying information, such as compound names, and only non-identifying metadata, such as the acquisition parameters of each spectrum, were retained.
The prompt for each analysis is provided in the Supplementary Information, along with a description of the supplied data.

\subsection{Experimental data}
The NC, ND, and NE compounds were commercial, and their NMR and MS data were acquired for this work.
Commercial compounds utilised from internal stock were acquired over 15 years and, as such, degradation/impurities in these samples likely reflect storage conditions and are not representative of a new batch from the supplier.
The three ASH compounds were synthesised as described in the Supplementary Information.
Ten of the PW compounds were previously reported in a study of GPR84 agonists (ref.~\citenum{wang_gpr84_2024}), in which PW-004, PW-005, PW-006, PW-008, PW-009, PW-010, PW-011, PW-012, PW-057, and PW-059 are compounds \textbf{11}, \textbf{19a}, \textbf{19}, \textbf{57a}, \textbf{57}, \textbf{59}, \textbf{56a}, \textbf{60a}, \textbf{15a}, and \textbf{15}.
The remaining six PW compounds were synthesised in the same study but were not included in the published work; their syntheses are described in the Supplementary Information.
The AJK compounds were previously reported in a synthesis of aryl-fused bicyclo[3.1.1]heptanes (ref.~\citenum{kerckhoffs_bcheps_2026}), in which AJK-068 to AJK-072 are compounds \textbf{S69}, \textbf{S79}, \textbf{S80}, \textbf{28}, and \textbf{31}.
Six of the J compounds were previously reported: J-048, a fused triazole (compound \textbf{210} in ref.~\citenum{zhurakovskyi_thesis_2013}); J-049, a pentacyclic lactone (\textbf{39} in ref.~\citenum{zong_daphnenoid_2024}); J-050, a guaiane sesquiterpene (\textbf{24} in ref.~\citenum{zong_bulnesene_2023}); \mbox{J-051}, a spiro-lactone (\textbf{37} in ref.~\citenum{seah_fawcettimine_2019}); J-052, a bicyclic lactone (\textbf{46} in ref.~\citenum{coe_thesis_2018}); and J-053, a dihydroxylated taxane (\textbf{316} in ref.~\citenum{fernandez_rodriguez_thesis_2017}).
J-054, a bicyclic urea, has not previously been reported.
The raw data for each of these previously reported compounds were not released with the publications.

NMR spectra acquired for this work were recorded on Bruker Avance spectrometers at 400, 500 or 600 MHz in the deuterated solvent stated at room temperature unless otherwise stated.
LC--MS and HRMS data collected for this project were recorded on an ACQUITY I-Class PLUS UPLC System coupled to an ACQUITY RDa mass spectrometer (Waters) equipped with an ESI probe, in positive ion mode.
Full acquisition conditions, synthetic procedures, and sample preparations are provided in the Supplementary Information.

\clearpage
\NatureAppendixStyle
\appendix
\newgeometry{left=13.5mm,right=13.5mm,top=15mm,bottom=20mm,footskip=8mm}
{\sffamily\fontsize{14}{17}\selectfont\bfseries Appendix contents\par}\vspace{5mm}
\phantomsection\label{app:contents}
\pdfbookmark[0]{Appendix contents}{appendix-contents}
\begingroup
\sffamily\fontsize{9.5}{13}\selectfont\setlength{\parskip}{0pt}\setlength{\parindent}{0pt}
\newcommand{\AppContentsSection}[2]{\par\vspace{8pt}\noindent\textbf{\hyperref[#1]{\ref*{#1} #2}}\par}
\newcommand{\AppContentsEntry}[2]{\noindent\hspace{3mm}\hyperref[#1]{\ref*{#1} #2}\nobreak\hspace{0.6em}\leaders\hbox to 0.6em{\hss.\hss}\hfill\nobreak\makebox[2em][r]{\pageref{#1}}\par}
\noindent\textbf{Section / case study}\hfill\textbf{Page}\par
\AppContentsSection{app:specdeck-architecture}{SpecDeck architecture}
\AppContentsEntry{app:architecture-mcp}{System overview}
\AppContentsEntry{app:architecture-evidence-linking}{Evidence model}
\AppContentsEntry{app:architecture-report-fields}{Report structure}
\AppContentsEntry{app:architecture-atom-indexing}{Atom indexing and evidence targets}
\AppContentsEntry{app:architecture-selection-context}{Attaching viewer selections as context}
\AppContentsSection{app:evidence-navigation}{Auditing the analysis}
\AppContentsEntry{app:navigation-jeremy049}{Discussing evidence with the agent}
\AppContentsEntry{app:gallery-tautomer-navigation}{Inspecting the evidence for tautomer exchange}
\AppContentsEntry{app:gallery-taxane-navigation}{Inspecting the evidence for a revised taxane structure}
\AppContentsSection{app:structural-reassignment}{Structure elucidation}
\AppContentsEntry{app:benchmark-samples}{Structures and NMR data for the 66 samples}
\AppContentsEntry{app:seven-corrections}{Structures corrected by the agent}
\AppContentsEntry{app:two-model-cases}{Structures not fully recovered by Opus 5.5 or Astra 6.2}
\AppContentsEntry{app:reasoning-jeremy052}{Reassigning relative stereochemistry from a hydrogen-bonded hydroxyl and a W-type coupling (J-052)}
\AppContentsEntry{app:characterisation-nd04}{Resolving an unexpected mixture (ND-04)}
\AppContentsEntry{app:characterisation-jeremy051}{Spiro-lactone structure and relative stereochemistry (J-051)}
\AppContentsEntry{app:characterisation-jeremy050}{Guaiane structure and relative stereochemistry (J-050)}
\AppContentsEntry{app:gallery-fluoro-carbons}{Reassigning the fluorine position in an isoindolinone (NC-01)}
\AppContentsSection{app:analysis-gallery}{Gallery of analytical observations}
\AppContentsEntry{app:gallery-multiplets}{Proton multiplets}
\AppContentsEntry{app:gallery-impurities}{Impurities}
\AppContentsEntry{app:gallery-artefacts}{Experimental artefacts}
\AppContentsEntry{app:gallery-lcms}{LC--MS}
\AppContentsEntry{app:gallery-fragmentation}{MS fragmentation}
\AppContentsEntry{app:gallery-ir-organic}{Infrared (organic)}
\AppContentsEntry{app:gallery-ir-inorganic}{Infrared (inorganic)}
\AppContentsEntry{app:gallery-images}{Supplied images}
\AppContentsEntry{app:gallery-optical-rotation-wide}{Optical rotation}
\AppContentsEntry{app:gallery-magnetic-susceptibility-wide}{Magnetic susceptibility}
\AppContentsEntry{app:gallery-uv-visible}{UV--visible spectroscopy}
\AppContentsEntry{app:gallery-cv}{Cyclic voltammetry}
\AppContentsEntry{app:gallery-pxrd}{Powder X-ray diffraction}
\AppContentsEntry{app:gallery-bw31}{Single-crystal X-ray diffraction}
\AppContentsSection{app:gallery-agent-images}{Images rendered by the agents}
\AppContentsEntry{app:agent-images-nmr}{Images rendered during the analysis of NMR data}
\AppContentsSection{app:integrated-analysis}{Analysis across experiments and reaction stages}
\AppContentsEntry{app:gallery-ajk-blind}{Reconstructing a synthetic route from unlabelled NMR spectra}
\AppContentsEntry{app:gallery-ajk}{Analysing the same route with preparation records}
\AppContentsEntry{app:gallery-nc04-probes}{Internal probes of sample conditions in the tautomer study}
\AppContentsEntry{app:gallery-benzoin}{Benzoin reduction and acetonide formation}
\AppContentsEntry{app:gallery-pyrrole}{Pyrrole formation and ring expansion}
\AppContentsEntry{app:gallery-bipy}{Electronic structure of tris(bipyridine) complexes}
\AppContentsSection{app:agent-reports}{Agent-generated reports}
\AppContentsEntry{app:prompt-jeremy049}{Characterising a pentacyclic lactone from NMR and HRMS data (J-049)}
\AppContentsEntry{app:prompt-taxane-fable}{Re-examining a reported taxane structure and assessing its chemical implications (J-053)}
\endgroup
\clearpage
\newgeometry{left=13.5mm,right=13.5mm,top=12mm,bottom=12mm,footskip=7mm}
\clearpage
\section{SpecDeck architecture}
\label{app:specdeck-architecture}
\subsection{System overview}
\label{app:architecture-mcp}
\begin{figure}[H]
    \centering
    \includegraphics[width=\linewidth]{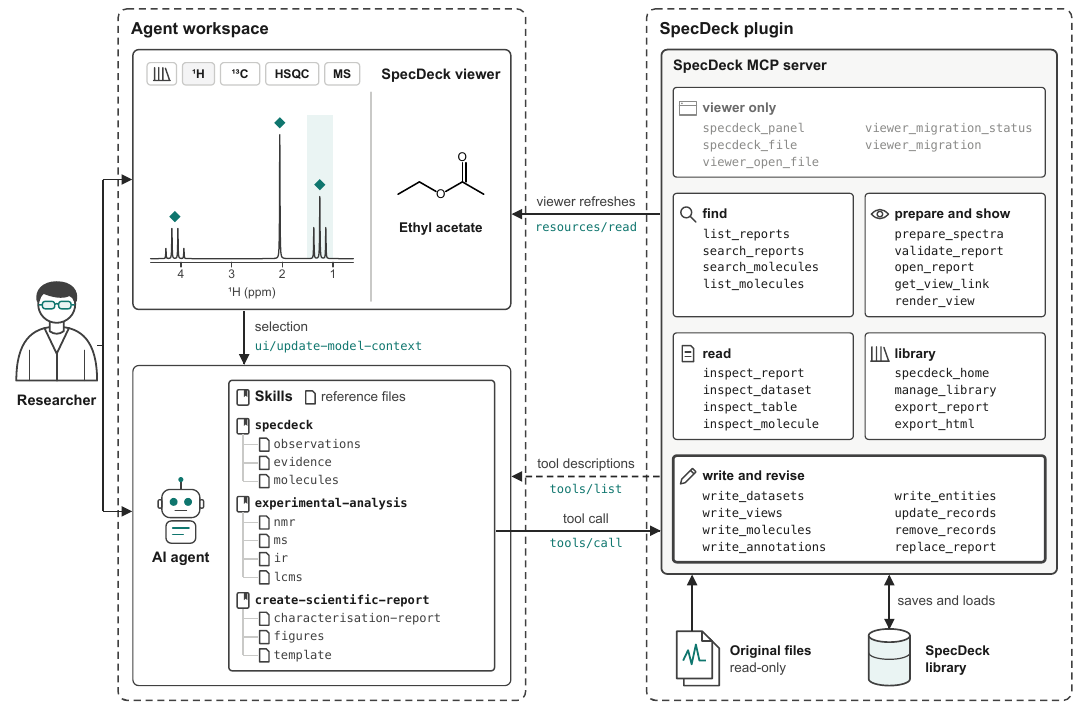}
    \caption{SpecDeck system overview. SpecDeck consists of MCP tools, skills, a scientific runtime, and an interactive viewer. The chemist and the agent work in a shared workspace. The agent uses the MCP tools to create and read reports. The skills describe what a successful analysis should deliver, but do not prescribe a workflow to achieve this. The agent analyses the data by writing and running Python scripts in the scientific runtime. Records submitted through the tools are shown immediately in the interactive viewer, and selections made in the viewer are added to the chat as context.}
    \label{fig:appendix-mcp-architecture}
\end{figure}
\clearpage
\subsection{Evidence model}
\label{app:architecture-evidence-linking}
\begin{figure}[H]
    \centering
    \includegraphics[width=\linewidth,height=207mm,keepaspectratio]{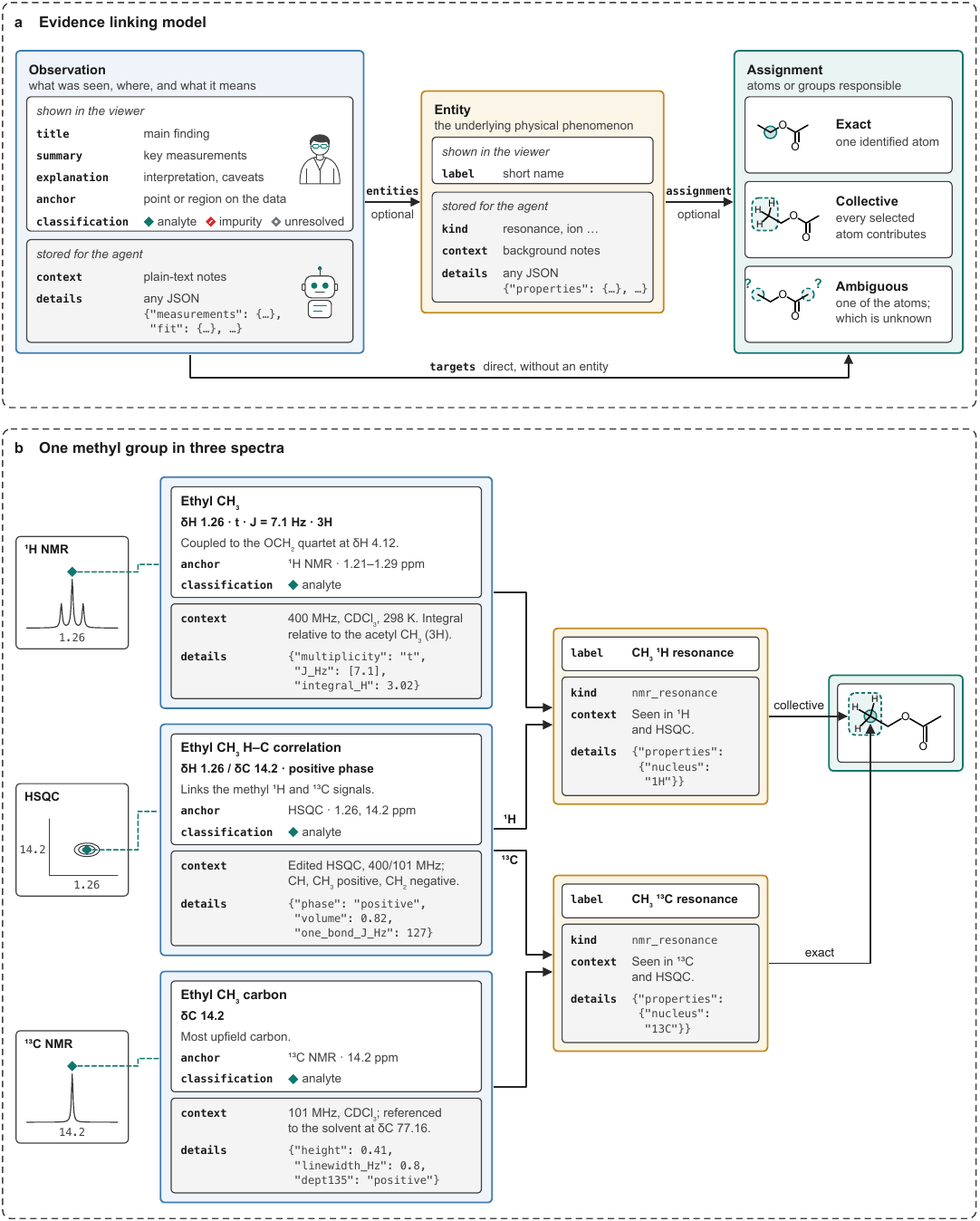}
    \caption{SpecDeck evidence model. (a) An observation records a finding at a point or a region of a dataset. Each record includes fields that are displayed to the chemist in the viewer, as well as fields stored by the agent to retain context and provenance. Observations can be linked to entities, which represent the underlying physical phenomena that give rise to one or more signals. Observations and entities are assigned to atoms or groups of atoms as exact, collective, or ambiguous. These links are optional, and an observation can also be assigned to atoms directly. (b) In ethyl acetate, the methyl protons give a triplet in the $^1$H spectrum and a cross peak in the HSQC spectrum, and both are linked to the entity for the methyl proton resonance. This entity is assigned collectively to the three methyl hydrogens, and the carbon resonance is assigned exactly to the methyl carbon. These links allow the chemist to trace each assignment to the observations that support it.}
    \label{fig:appendix-evidence-linking}
\end{figure}
\clearpage
\subsection{Report structure}
\label{app:architecture-report-fields}
\begin{figure}[H]
    \centering
    \includegraphics[width=\linewidth]{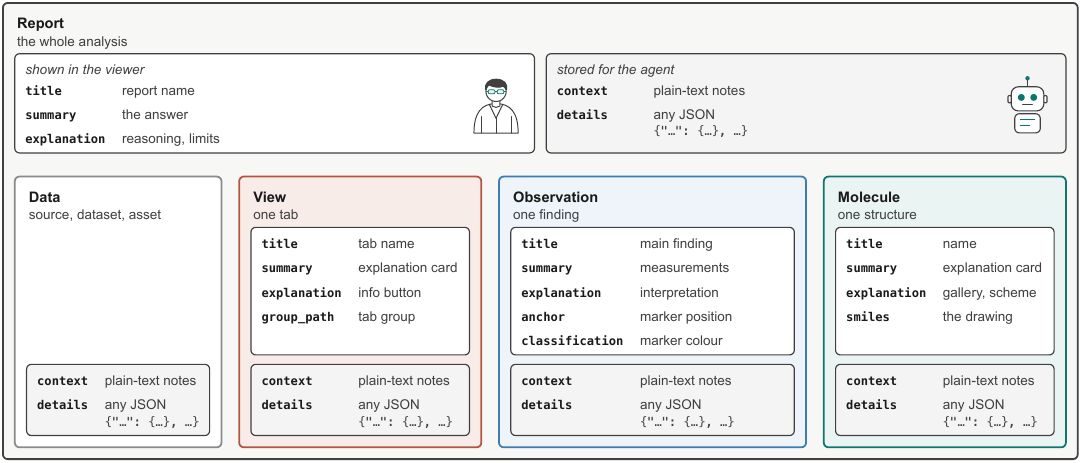}
    \caption{SpecDeck report structure. Every analysis is saved as a report, which contains the experimental data, views, observations, entities, and molecules. Each record includes fields that are displayed to the chemist in the viewer (white), as well as fields stored for the agent (grey). The stored fields can hold any information the agent judges useful.}
    \label{fig:appendix-report-fields}
\end{figure}
\subsection{Atom indexing and evidence targets}
\label{app:architecture-atom-indexing}
\begin{figure}[H]
    \centering
    \includegraphics[width=\linewidth]{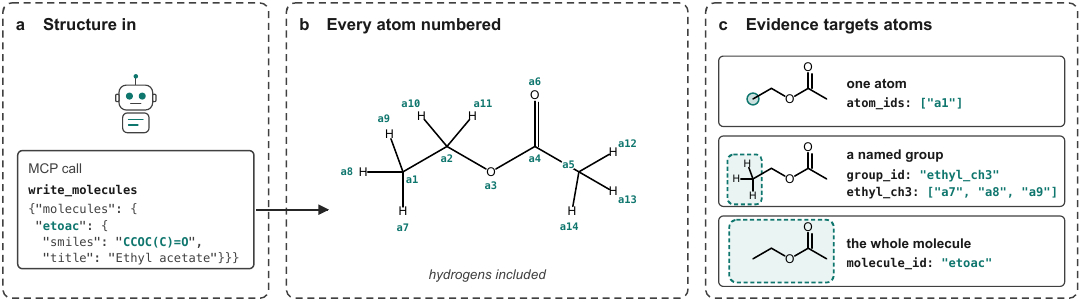}
    \caption{SpecDeck atom indexing and evidence targets. (a) The agent submits a molecule as a SMILES or CXSMILES string. (b) SpecDeck adds explicit hydrogens and gives every atom a stable identifier, so that each atom can be assigned individually. (c) Observations and entities are assigned to evidence targets defined using the atom identifiers, such as individual atoms, groups of atoms, or the whole molecule.}
    \label{fig:appendix-atom-indexing}
\end{figure}
\subsection{Attaching viewer selections as context}
\label{app:architecture-selection-context}
\begin{figure}[H]
    \centering
    \includegraphics[width=\linewidth]{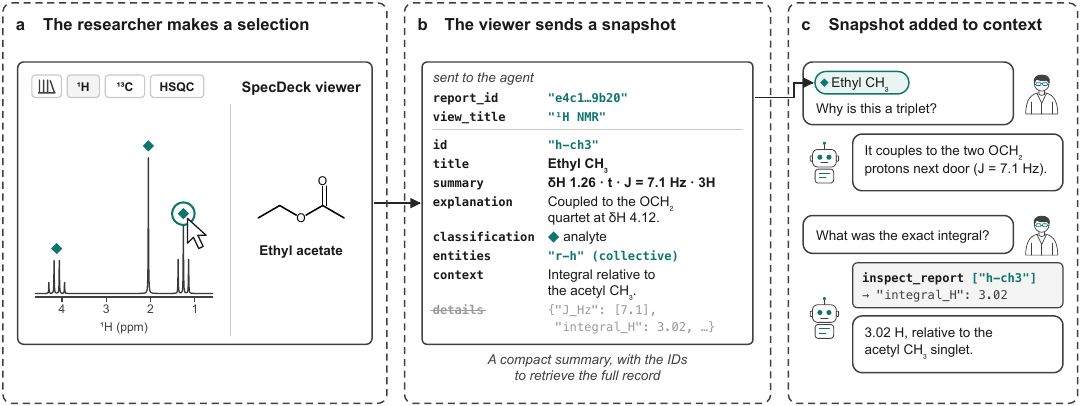}
    \caption{Attaching viewer selections as context. (a) The chemist selects an observation in the SpecDeck viewer. (b) The selection is added to the chat as context, along with the view that the chemist has open. Only a summary of the observation is sent to the agent, with identifiers that the agent can use to retrieve the full record. (c) The chemist can then prompt the agent about the selection, and the agent retrieves the full record when it needs more detail.}
    \label{fig:appendix-selection-context}
\end{figure}
\clearpage
\section{Auditing the analysis}

\label{app:evidence-navigation}
\subsection{Discussing evidence with the agent}
\label{app:navigation-jeremy049}
\begin{figure}[H]
    \centering
    \includegraphics[width=\linewidth,height=230mm,keepaspectratio]{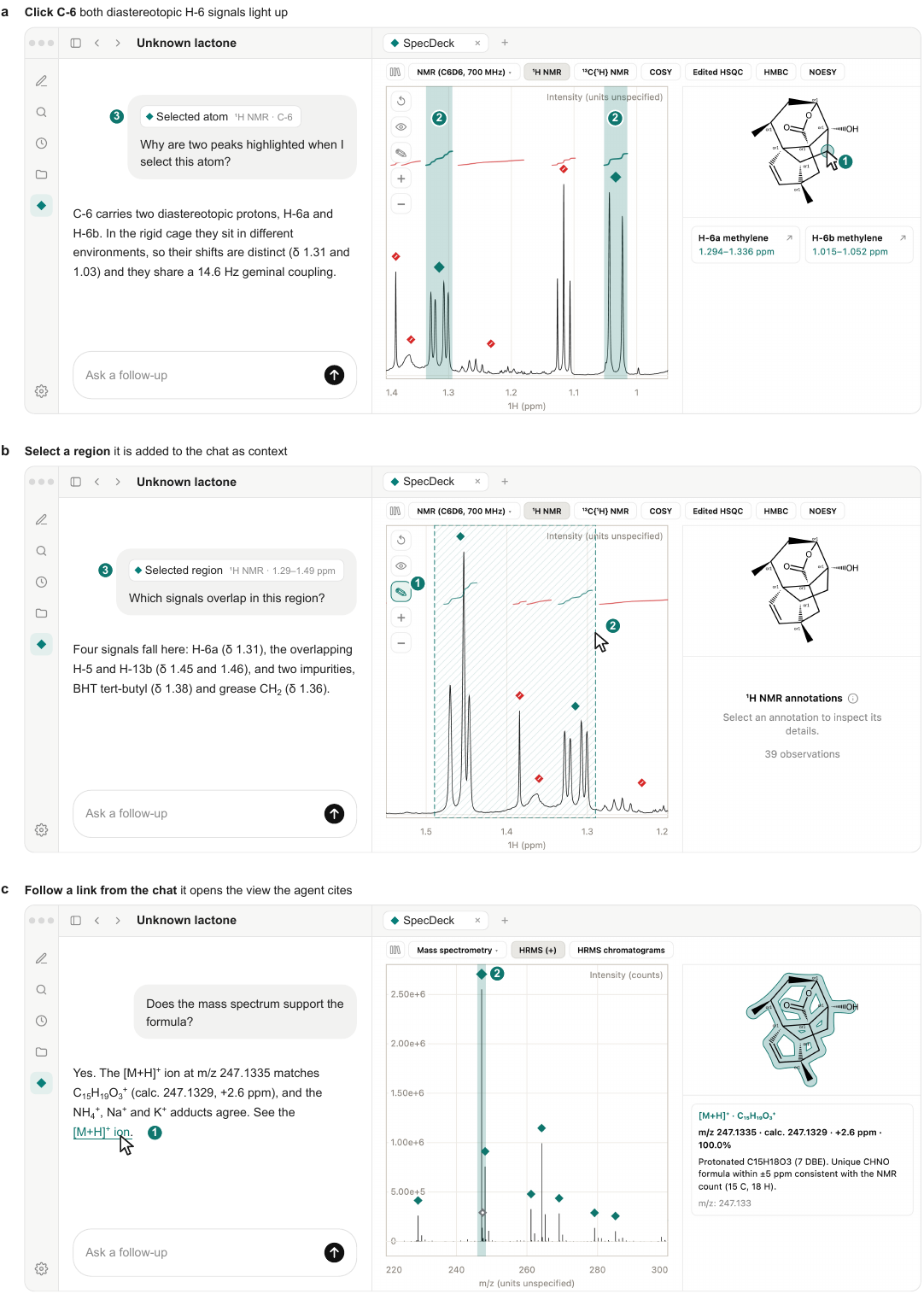}
    \caption{Discussing evidence with the agent. (a) Selecting an atom highlights its assigned signals in the viewer, and the chemist can ask the agent about them. (b) Selecting a region of a spectrum adds it to the chat as context. (c) The agent can cite evidence in its response with links that open the relevant view in the viewer. The viewer captures are from the analysis of J-049 by Opus 5.5 (Appendix~\ref{app:prompt-jeremy049}).}
    \label{fig:jeremy049-navigation}
\end{figure}
\clearpage
\subsection{Inspecting the evidence for tautomer exchange}
\label{app:gallery-tautomer-navigation}
\begin{figure}[H]
    \centering
    \includegraphics[width=\linewidth]{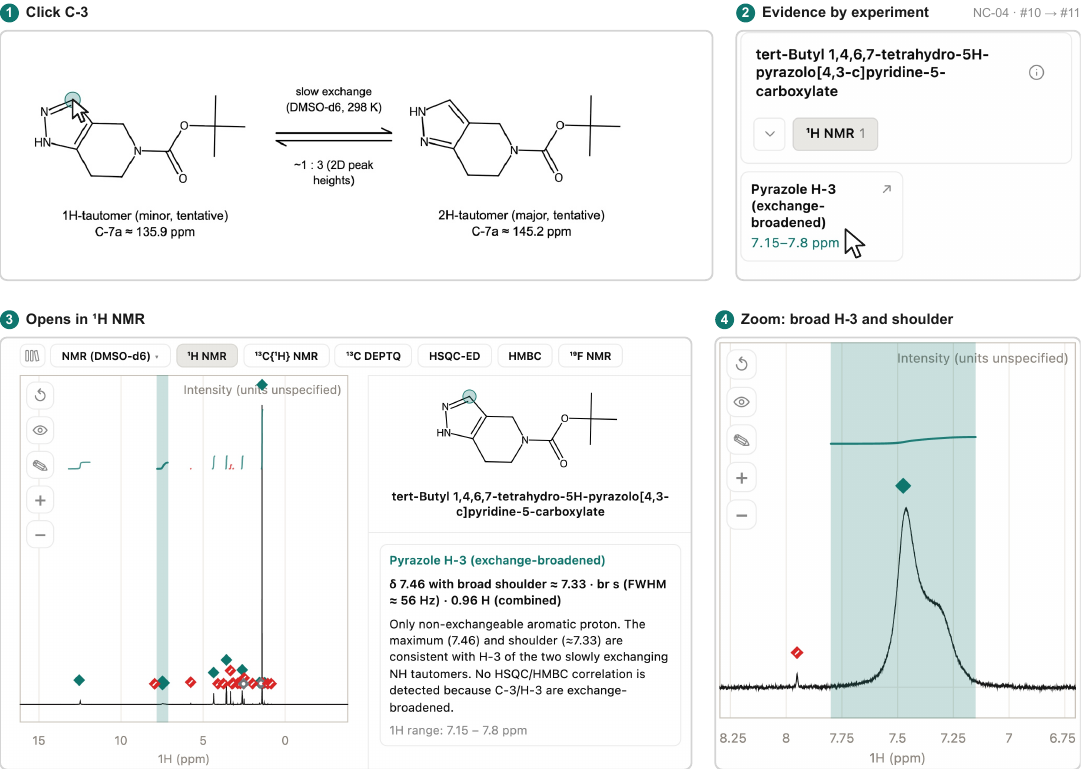}
    \caption{Inspecting the evidence for tautomer exchange. (1) The chemist selects an atom in the tautomer scheme drawn by the agent. (2) The observations assigned to that atom are listed by experiment. (3) Selecting an observation opens the spectrum in which it was recorded, together with the agent's description of the signal. (4) Zooming in shows the broad H-3 signal and its shoulder, which the agent attributed to slow exchange between the two tautomers. The viewer captures are from the analysis of NC-04 by Opus 5.5.}
    \label{fig:nc04-navigation}
\end{figure}
\clearpage
\subsection{Inspecting the evidence for a revised taxane structure}
\label{app:gallery-taxane-navigation}
\begin{figure}[H]
    \centering
    \includegraphics[width=\linewidth]{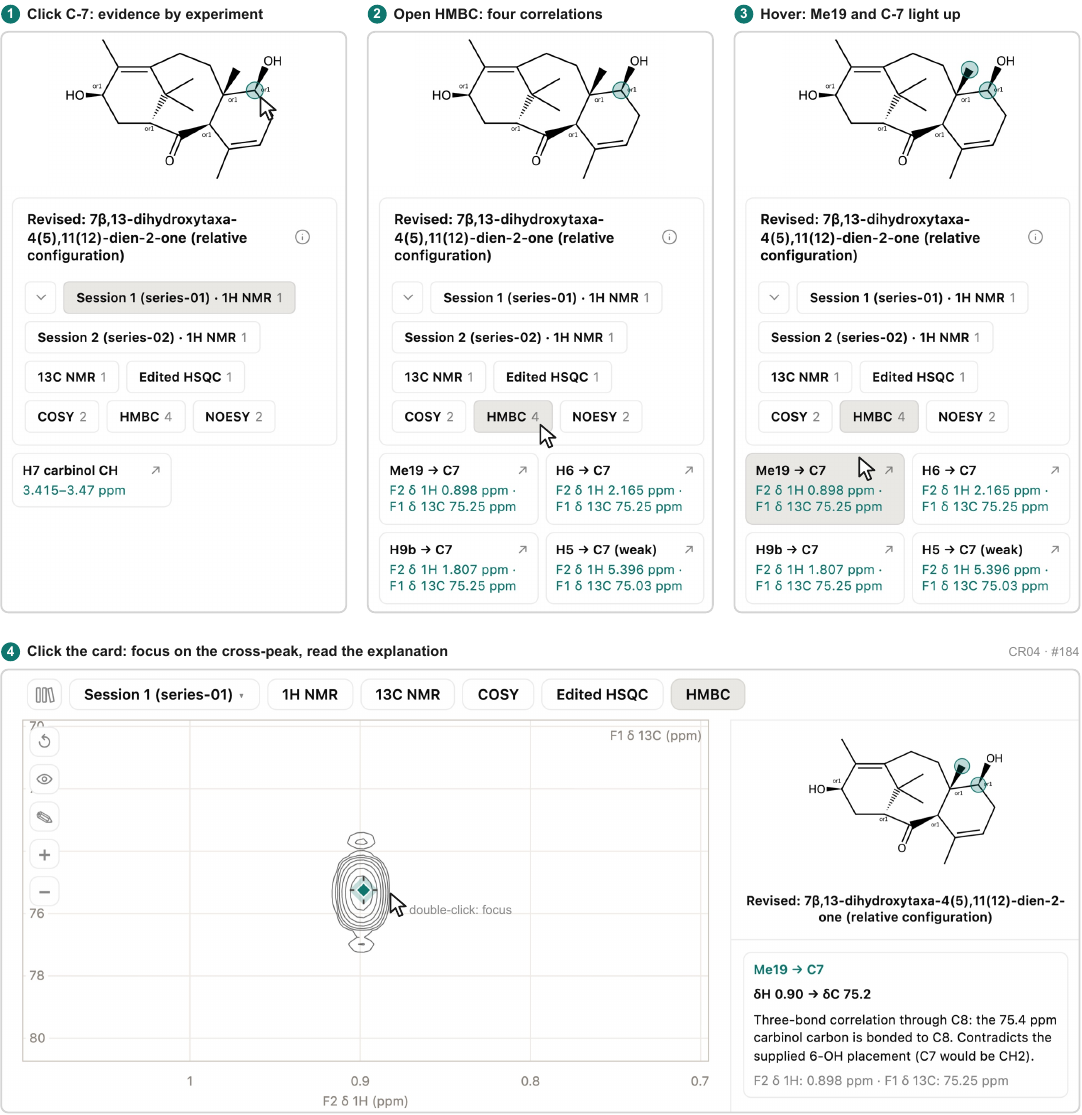}
    \caption{Inspecting the evidence for a revised taxane structure. (1) The chemist selects \mbox{C-7} in the revised structure, and its observations are listed by experiment. (2) Selecting HMBC shows the four correlations to \mbox{C-7}. (3) Hovering over an observation highlights the atoms assigned to it. (4) Selecting the observation opens the HMBC spectrum, together with the agent's description of the signal. The agent assigned the Me-19 to \mbox{C-7} cross peak as a three-bond correlation through C-8, which places the hydroxyl group at \mbox{C-7} rather than C-6. The viewer captures are from the analysis of J-053 by Opus 5.5.}
    \label{fig:cr04-evidence-click}
\end{figure}
\clearpage
\clearpage
\newgeometry{left=13.5mm,right=13.5mm,top=7mm,bottom=7mm,footskip=4mm}
\section{Structure elucidation}

\label{app:structural-reassignment}
\subsection{Structures and NMR data for the 66 samples}
\label{app:benchmark-samples}
\begin{figure}[H]
    \captionsetup{font=small,skip=4pt}
    \centering
    \includegraphics[width=\linewidth]{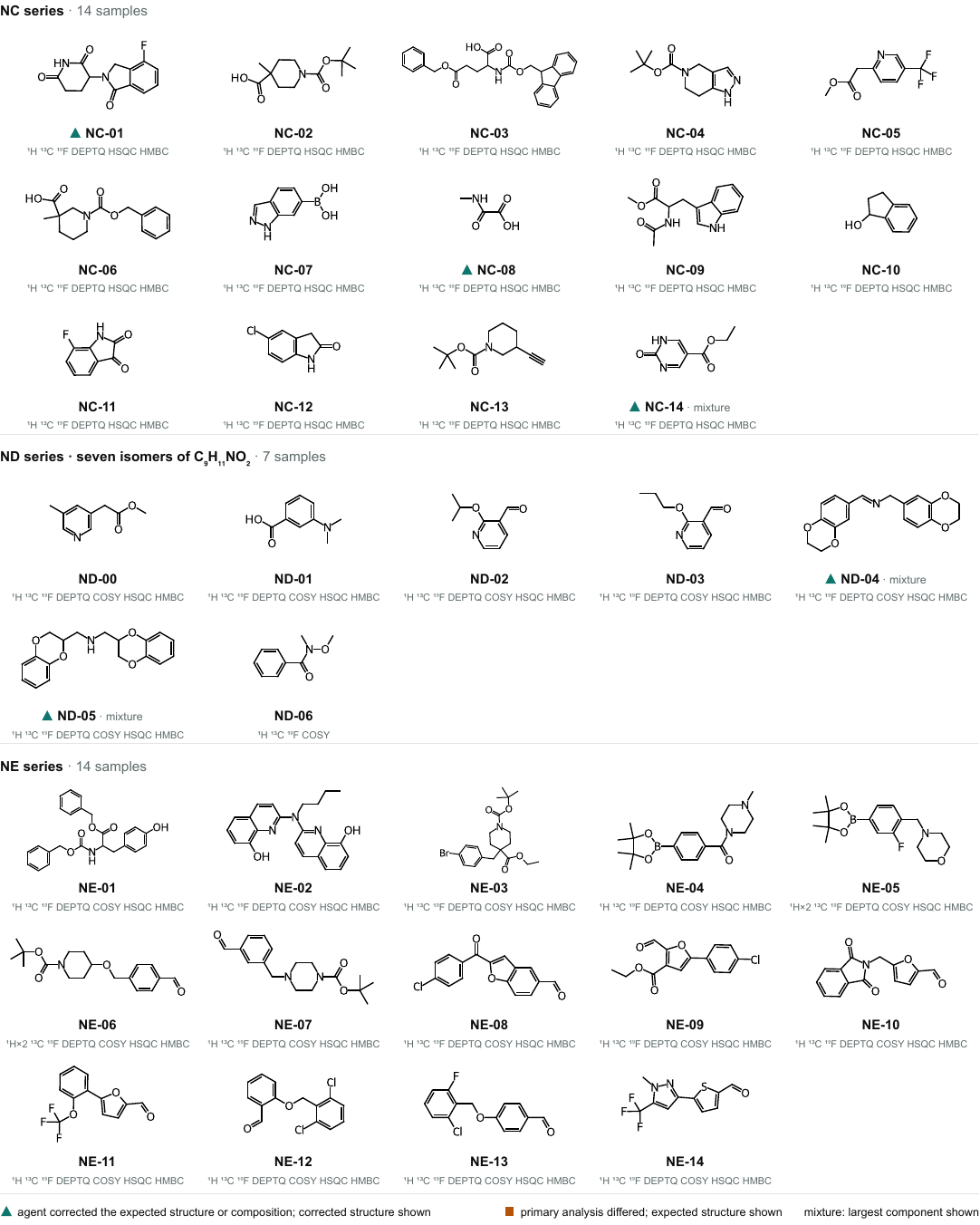}
    \caption{The 66 samples used to evaluate structure elucidation from NMR data, grouped by series. One structure is shown for each sample, with the NMR experiments provided to the agent listed beneath its label. Triangles mark the seven samples in which the agent corrected the expected structure or composition, and squares mark the three samples in which the primary analysis by Opus 5.5 differed from the expected structure. The NC, ND, and NE samples are commercial compounds, with NMR and MS data acquired for this work. Continued on the next page.}
    \label{fig:sample-grid}
\end{figure}
\clearpage
\begin{figure}[H]
    \ContinuedFloat
    \captionsetup{font=small,skip=4pt}
    \centering
    \includegraphics[width=\linewidth]{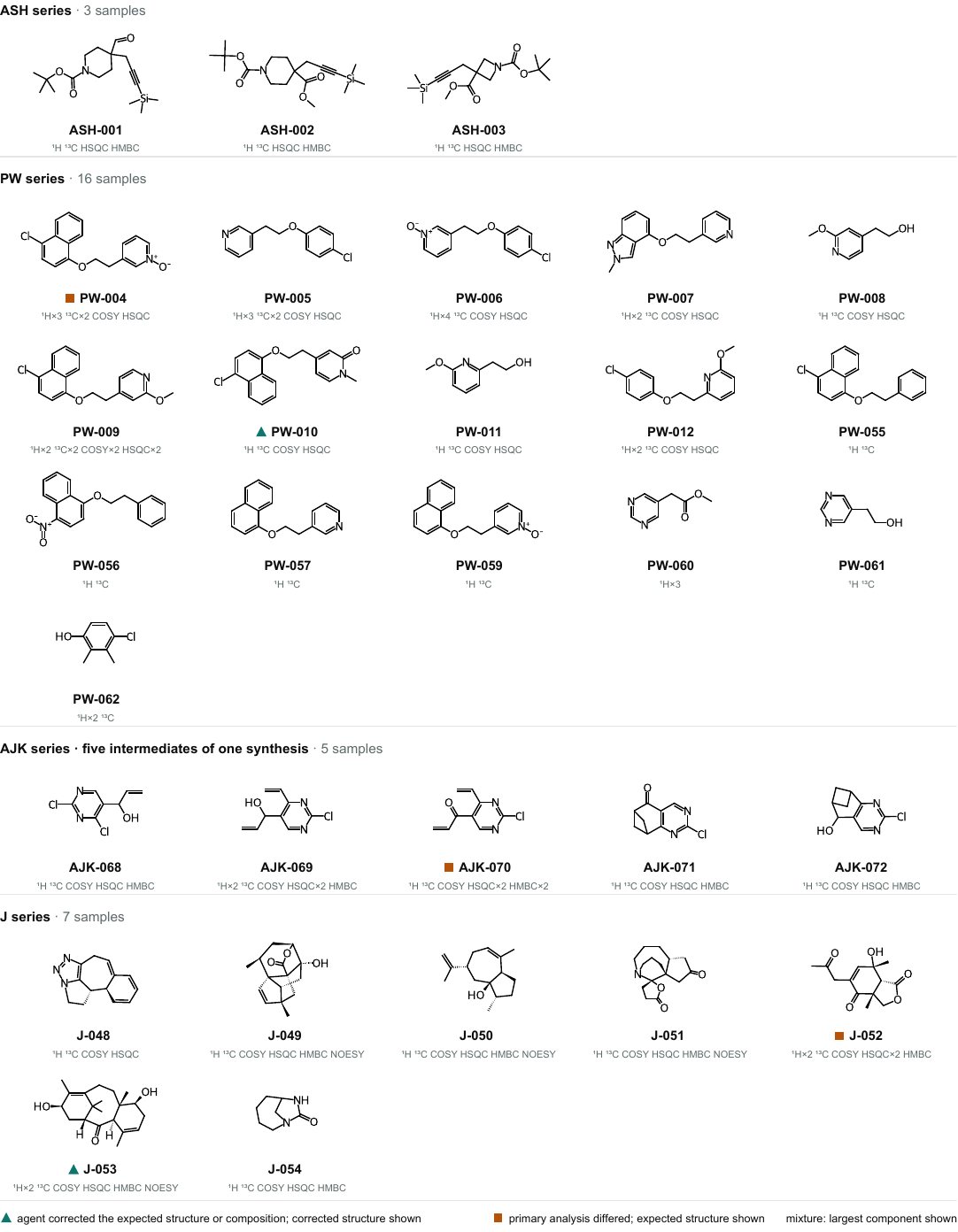}
    \caption{(Continued.) The three ASH compounds are reported for the first time. Ten of the PW samples, all five AJK samples, and six of the seven J samples were reported previously~\cite{wang_gpr84_2024,kerckhoffs_bcheps_2026,zhurakovskyi_thesis_2013,zong_daphnenoid_2024,zong_bulnesene_2023,seah_fawcettimine_2019,coe_thesis_2018,fernandez_rodriguez_thesis_2017}. The raw NMR data for these compounds were not released with the publications.}
\end{figure}
\clearpage
\subsection{Structures corrected by the agent}
\label{app:seven-corrections}
\begin{figure}[H]
    \captionsetup{font=small,skip=4pt}
    \centering
    \includegraphics[width=\linewidth]{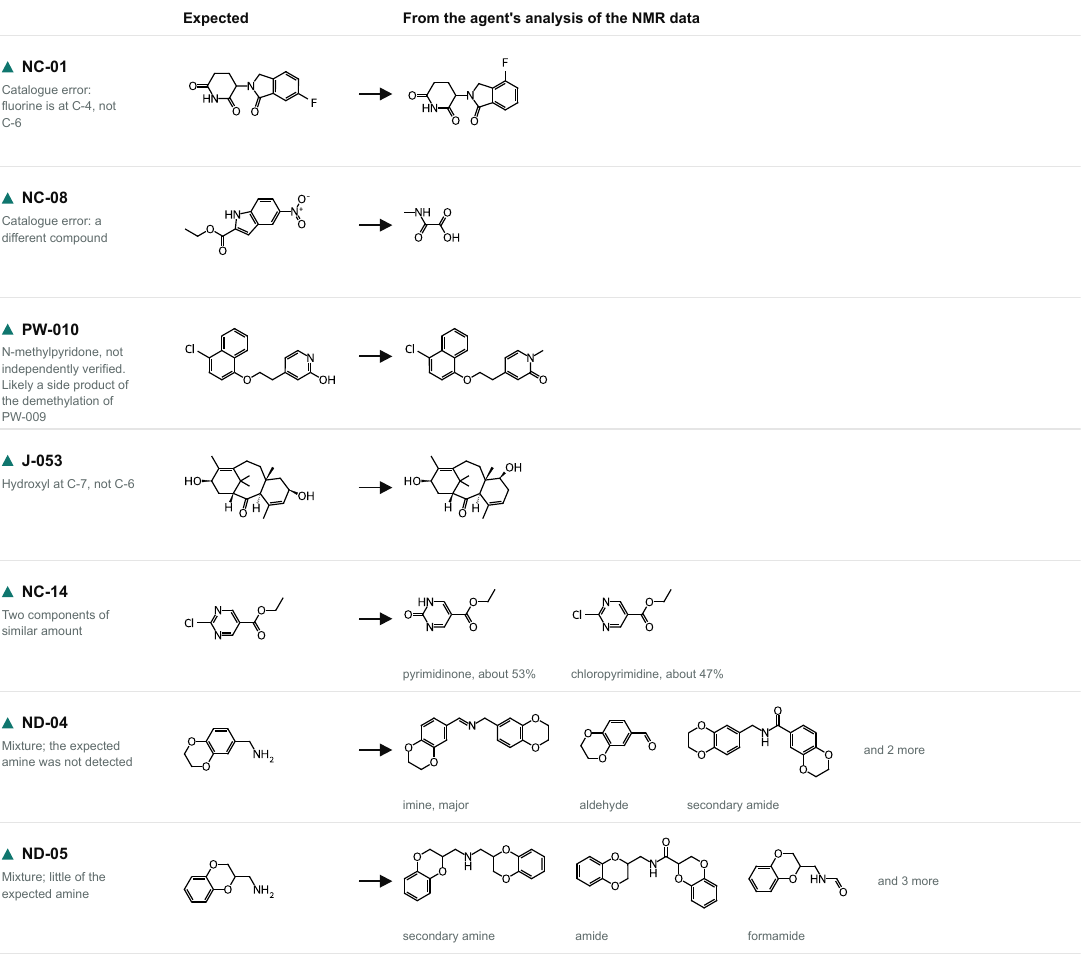}
    \caption{Seven cases in which the agent corrected our understanding of the sample. (NC-01) The incorrect fluorine regioisomer had been recorded in our catalogue. (NC-08) An incorrect compound identifier had been recorded in our catalogue. (PW-010) The NMR data were recovered from a previous project. The spectra show a clear \textit{N}-methyl signal, which the expected structure does not have. We believe that this compound is a side product of the demethylation of PW-009 with TMSCl and NaI~\cite{wang_gpr84_2024}, and that it was isolated but not documented. This has not been independently verified. (J-053) The taxane structure reported in a 2017 thesis~\cite{fernandez_rodriguez_thesis_2017} had been incorrectly assigned and was revised. (NC-14) Approximately half of the compound had hydrolysed to the pyrimidinone. (ND-04) The compound was purchased as a primary amine, but none of the amine was detected, and a mixture of at least five compounds was observed instead. (ND-05) The compound was purchased as a primary amine, but a mixture of at least five compounds was observed, containing approximately 2\% of the amine. This mixture has not been independently verified.}
    \label{fig:seven-corrections}
\end{figure}
\clearpage
\subsection{Structures not fully recovered by Opus 5.5 or Astra 6.2}
\label{app:two-model-cases}
\begin{figure}[H]
    \captionsetup{font=small,skip=4pt}
    \centering
    \includegraphics[width=\linewidth]{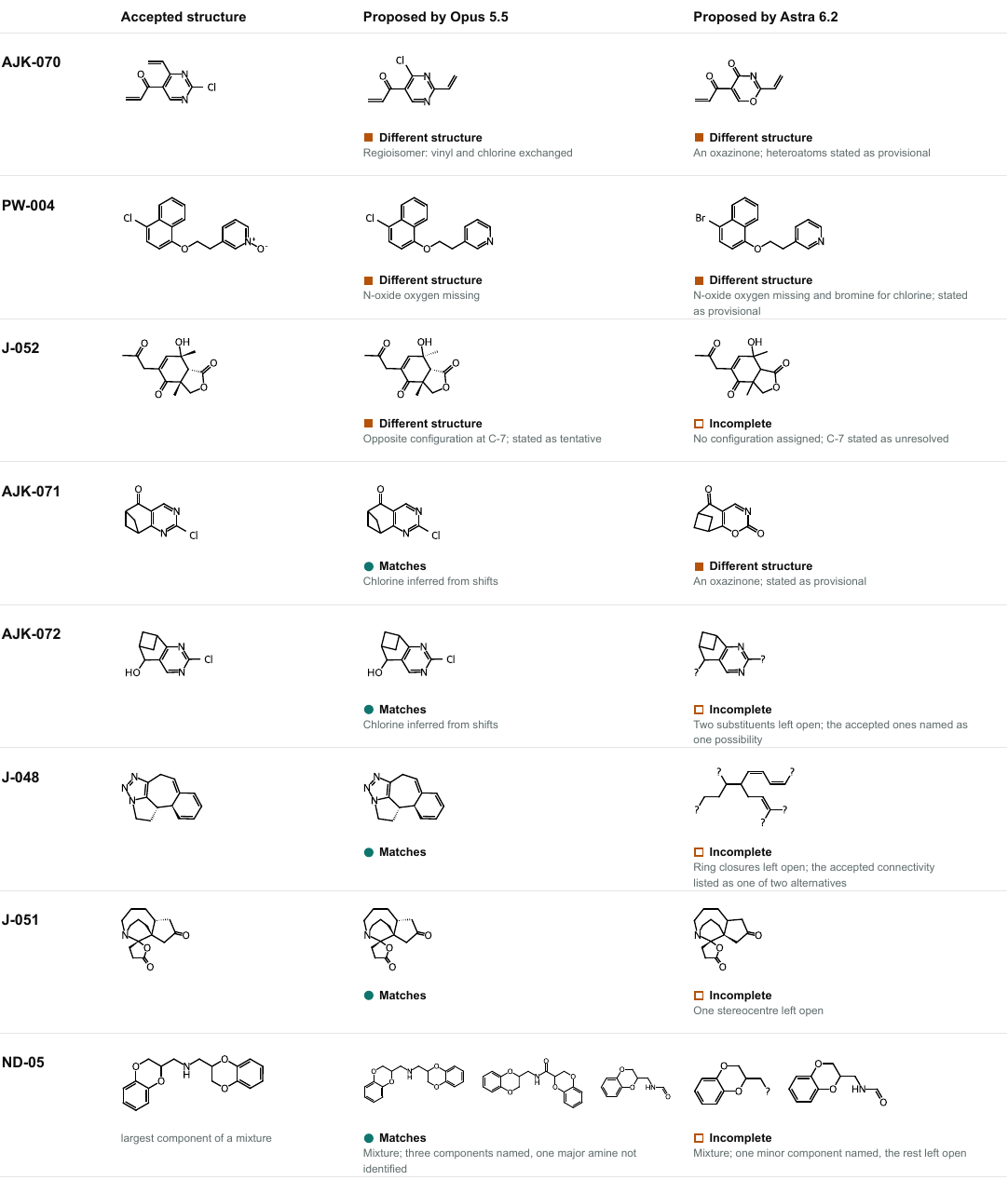}
    \caption{Eight samples in which Opus 5.5 or Astra 6.2 did not fully recover the accepted structure from the NMR data. A match required the correct relative configuration at every stereocentre. Opus 5.5 proposed a different structure for three samples. Astra 6.2 proposed a different structure for three samples and an incomplete structure for five, with question marks denoting the positions it left open. In nine of the eleven proposals that did not match, the agent stated that the assignment was tentative or provisional, or left the uncertain positions open.}
    \label{fig:two-model-cases}
\end{figure}
\clearpage
\newgeometry{left=13.5mm,right=13.5mm,top=12mm,bottom=12mm,footskip=7mm}
\subsection{Reassigning relative stereochemistry from a hydrogen-bonded hydroxyl and a W-type coupling (J-052)}
\label{app:reasoning-jeremy052}
\begin{figure}[H]
    \centering
    \includegraphics[width=\linewidth,height=233mm,keepaspectratio]{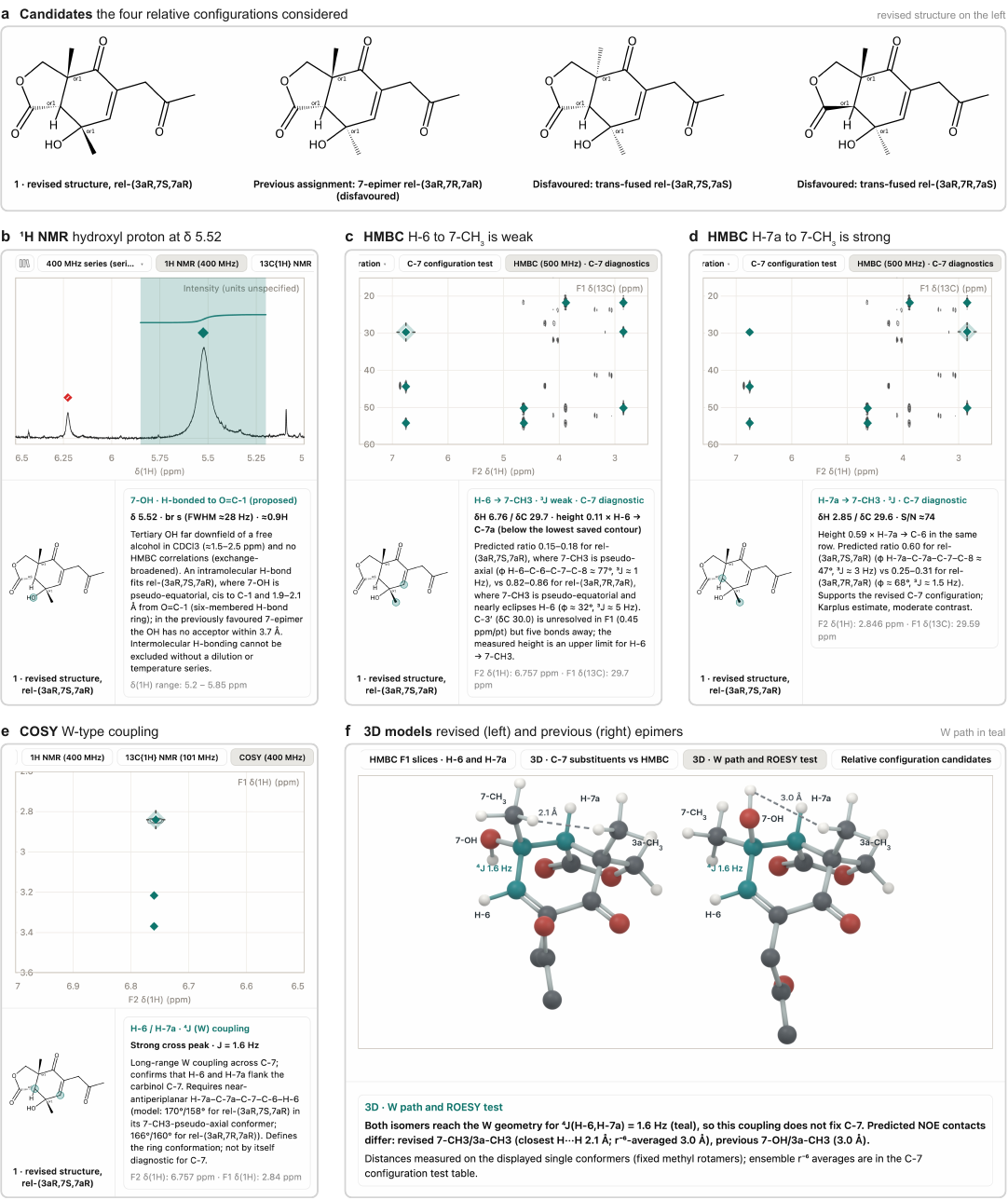}
    \caption{Reassignment of the relative stereochemistry of J-052~\cite{coe_thesis_2018} by Opus 5.5 in SpecDeck. A new agent was given the NMR data and the original report, in which \mbox{C-7} had been assigned tentatively. (a) The four relative configurations considered by the agent. (b) The hydrogen-bonded hydroxyl proton. (c,d) HMBC correlations to the 7-methyl group. (e) The W-type coupling in the COSY spectrum. (f) Models of the revised and previous epimers, rendered by the agent. NOE data were not provided to the agent, and we later found the predicted NOE cross peaks in a withheld NOESY spectrum.}
    \label{fig:jeremy052-stereo}
\end{figure}
\clearpage
\newgeometry{left=13.5mm,right=13.5mm,top=7mm,bottom=7mm,footskip=4mm}
\subsection{Resolving an unexpected mixture (ND-04)}
\label{app:characterisation-nd04}
\noindent\begin{minipage}{\linewidth}
\centering
\includegraphics[width=\linewidth]{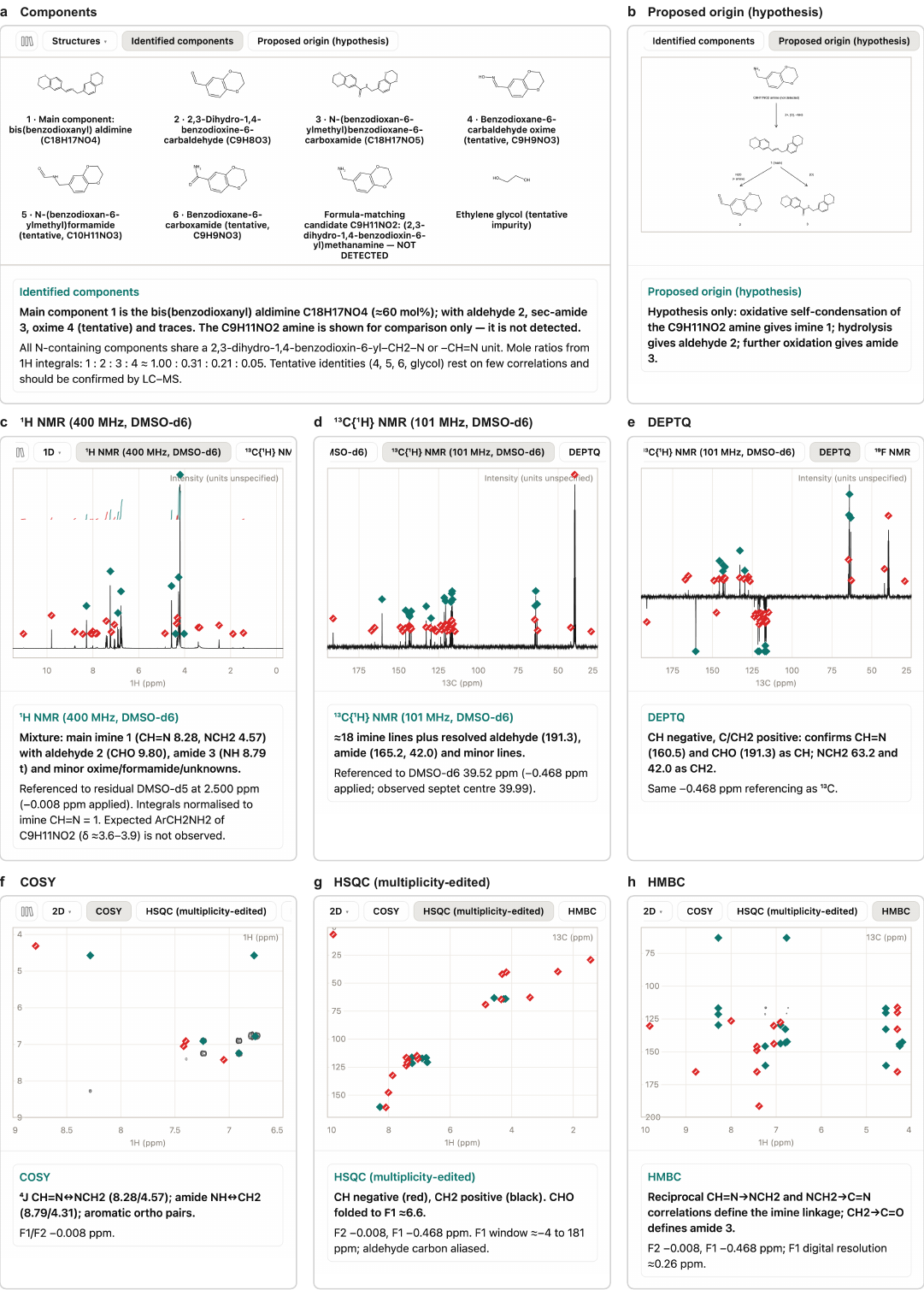}
\captionsetup{font=footnotesize,skip=2pt}
\captionof{figure}{Resolving an unexpected mixture (ND-04) by Opus 5.5 in SpecDeck. The agent was given NMR data and the formula C$_9$H$_{11}$NO$_2$ for a single compound, and recognised that the expected amine was absent. (a) The components identified by the agent. (b) The proposed origin of the mixture. (c--h) The $^1$H, $^{13}$C, DEPTQ, COSY, HSQC, and HMBC spectra, annotated by the agent.}
\label{fig:characterisation-nd04}
\end{minipage}
\clearpage
\subsection{Spiro-lactone structure and relative stereochemistry (J-051)}
\label{app:characterisation-jeremy051}
\begingroup
\captionsetup{font=normalsize,skip=5pt}
\begin{figure}[H]
\centering
\includegraphics[width=\linewidth]{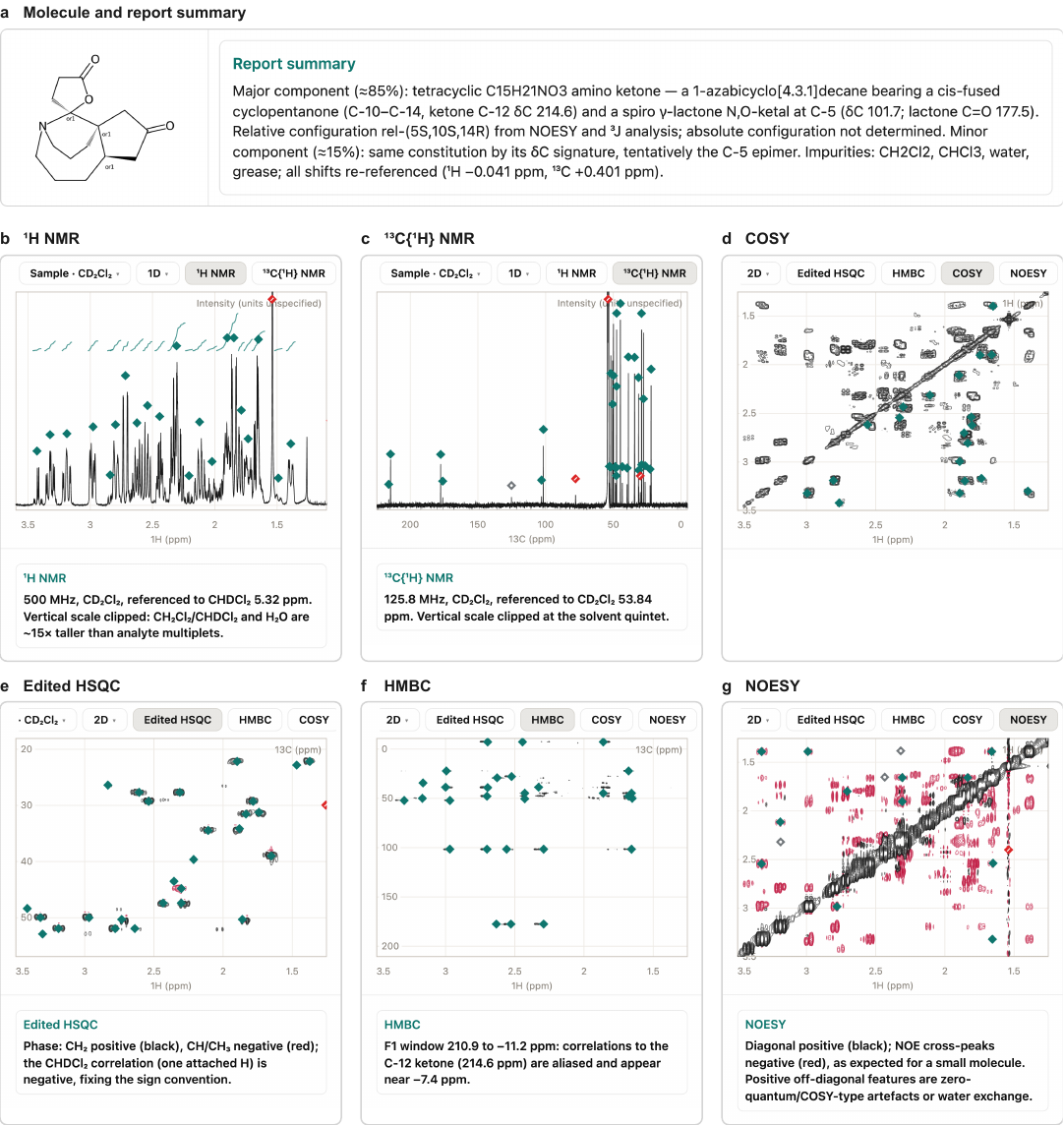}
\caption{Structure elucidation and assignment of a spiro-lactone (J-051)~\cite{seah_fawcettimine_2019} by Opus 5.5 in SpecDeck. The agent was given six NMR spectra, without a molecular formula. (a) The proposed structure and the agent's report summary. (b--g) The $^1$H, $^{13}$C, COSY, HSQC, HMBC, and NOESY spectra, annotated by the agent. The relative configuration at all three stereocentres agreed with the reference. Absolute configuration was not established.}
\label{fig:characterisation-jeremy051}
\end{figure}
\endgroup
\clearpage
\subsection{Guaiane structure and relative stereochemistry (J-050)}
\label{app:characterisation-jeremy050}
\begingroup
\captionsetup{font=normalsize,skip=5pt}
\begin{figure}[H]
\centering
\includegraphics[width=\linewidth]{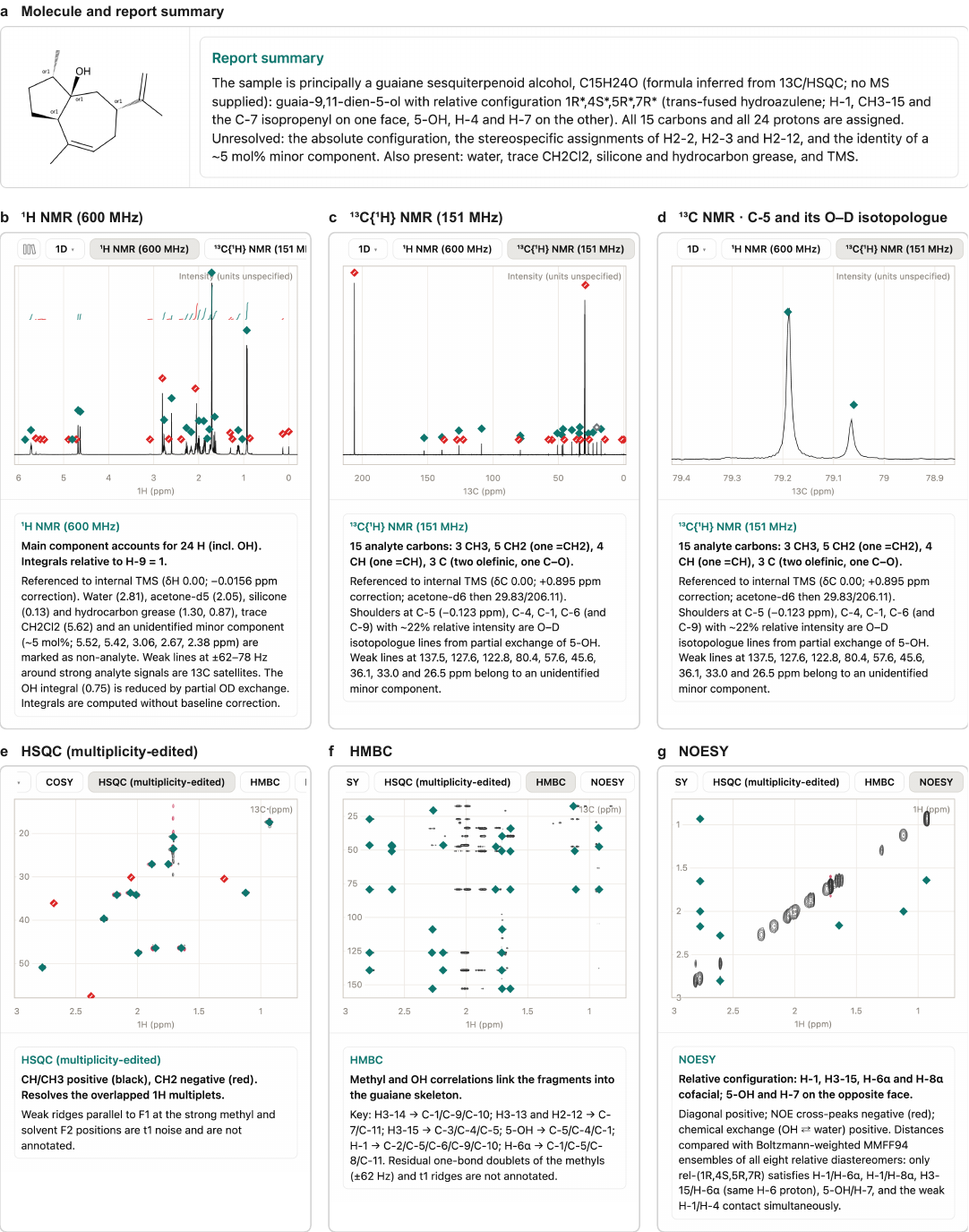}
\caption{Structure elucidation and assignment of a guaiane (J-050)~\cite{zong_bulnesene_2023} by Opus 5.5 in SpecDeck. The agent was given six NMR spectra, without a molecular formula. (a) The proposed structure and the agent's report summary. (b,c) The $^1$H and $^{13}$C spectra. (d) The C-5 signal, with a second line 0.12~ppm upfield that the agent assigned to the O--D isotopologue. (e--g) The HSQC, HMBC, and NOESY spectra. The relative configuration at all four stereocentres agreed with the reference. Absolute configuration was not established.}
\label{fig:characterisation-jeremy050}
\end{figure}
\endgroup
\clearpage
\newgeometry{left=13.5mm,right=13.5mm,top=12mm,bottom=12mm,footskip=7mm}
\subsection{Reassigning the fluorine position in an isoindolinone (NC-01)}
\label{app:gallery-fluoro-carbons}
\begin{figure}[H]
    \centering
    \includegraphics[width=\linewidth]{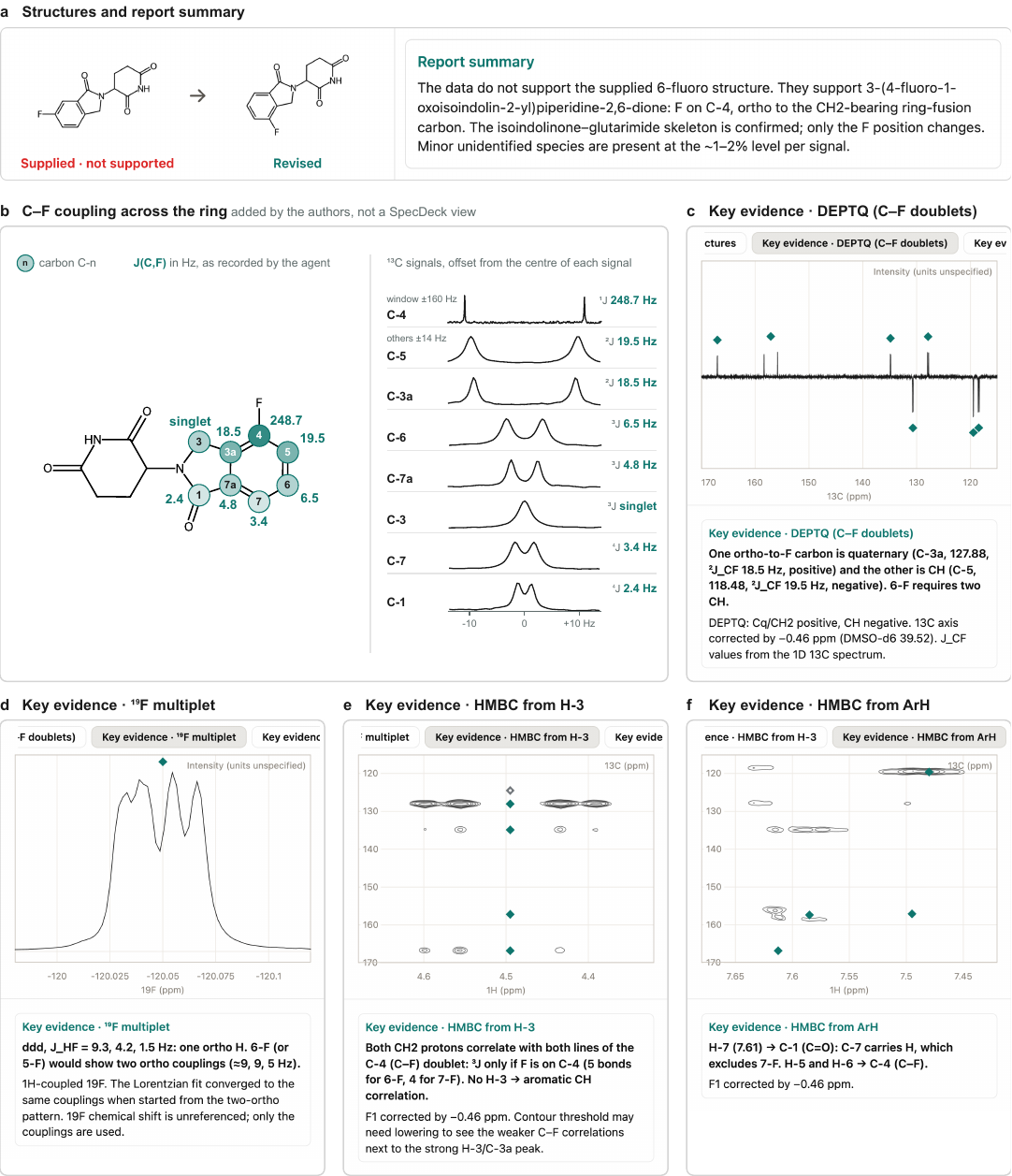}
    \caption{Reassigning the fluorine position in an isoindolinone (NC-01) by Opus 5.5 in SpecDeck. The agent was given six NMR spectra and the structure that we had expected. (a) The supplied 6-fluoro structure, the revised 4-fluoro structure, and the agent's report summary. (b) Carbon--fluorine coupling constants recorded by the agent, drawn by the authors from its observations. (c) The DEPTQ spectrum, in which one of the two carbons ortho to fluorine is quaternary. (d) The $^1$H-coupled $^{19}$F signal, with a single ortho H--F coupling. (e,f) HMBC correlations from the CH$_2$ protons and from the aromatic protons.}
    \label{fig:fluoro-carbon-cards}
\end{figure}
\clearpage

\newgeometry{left=13.5mm,right=13.5mm,top=12mm,bottom=12mm,footskip=7mm}
\section{Gallery of analytical observations}

\label{app:analysis-gallery}
\subsection{Proton multiplets}
\label{app:gallery-multiplets}
\begin{figure}[H]
    \centering
    \includegraphics[width=\linewidth]{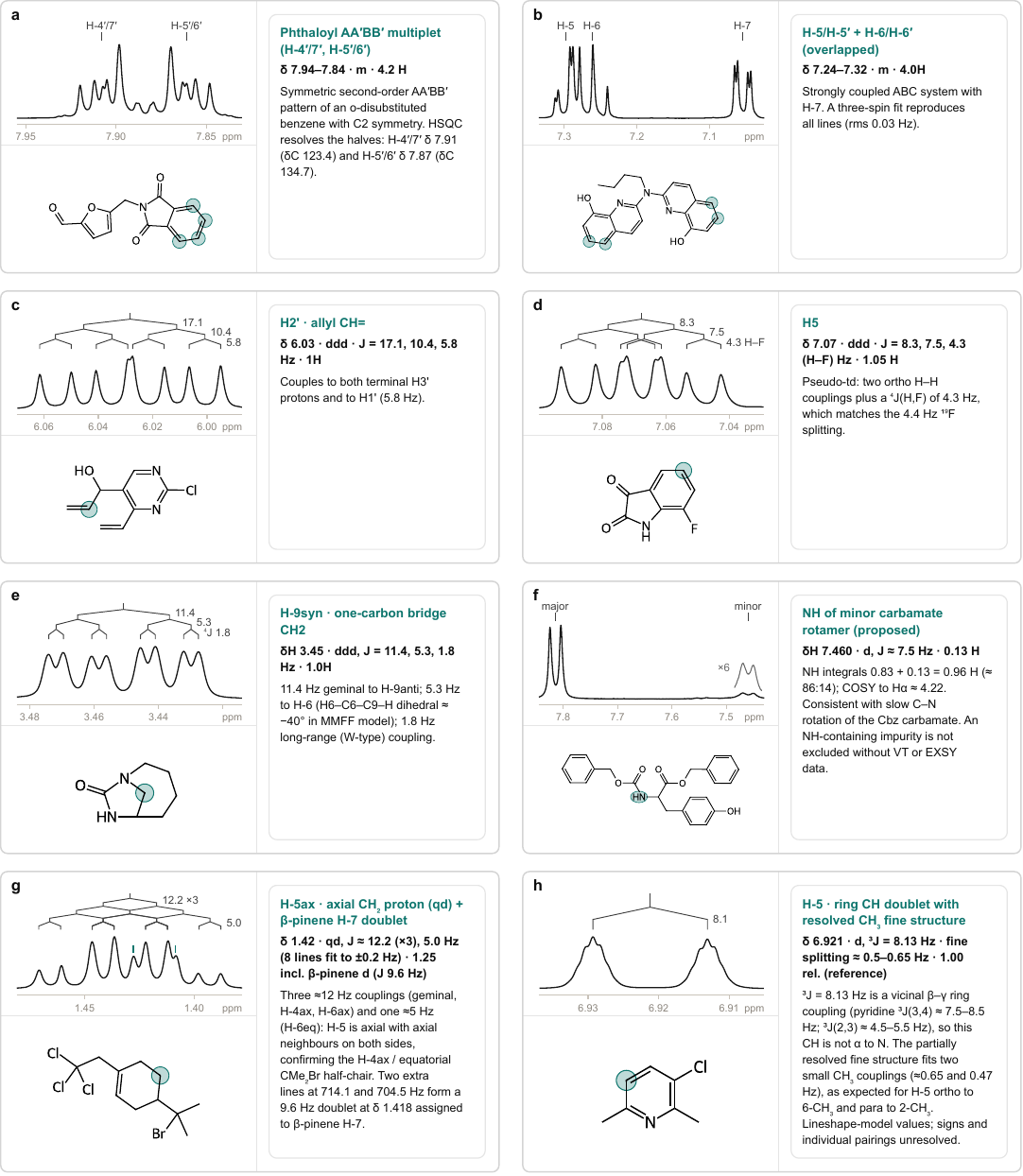}
    \caption{Complex proton multiplets annotated by Opus 5.5 in SpecDeck. Each panel shows a SpecDeck view of the original spectrum with the agent's annotation, adapted for publication. (a) A phthaloyl AA$'$BB$'$ system. (b) A three-spin ABC system. (c) An allyl CH ddd. (d) A ddd with long-range H--F coupling. (e) A ddd with a long-range W-type coupling. (f) NH signals attributed to carbamate rotamers. (g) An axial H-5 qd overlapping a $\beta$-pinene doublet. (h) An H-5 doublet with partially resolved methyl fine structure.}
    \label{fig:multiplet-gallery}
\end{figure}
\clearpage
\newgeometry{left=13.5mm,right=13.5mm,top=12mm,bottom=12mm,footskip=7mm}
\subsection{Impurities}
\label{app:gallery-impurities}
\begin{figure}[H]
    \centering
    \includegraphics[width=\linewidth]{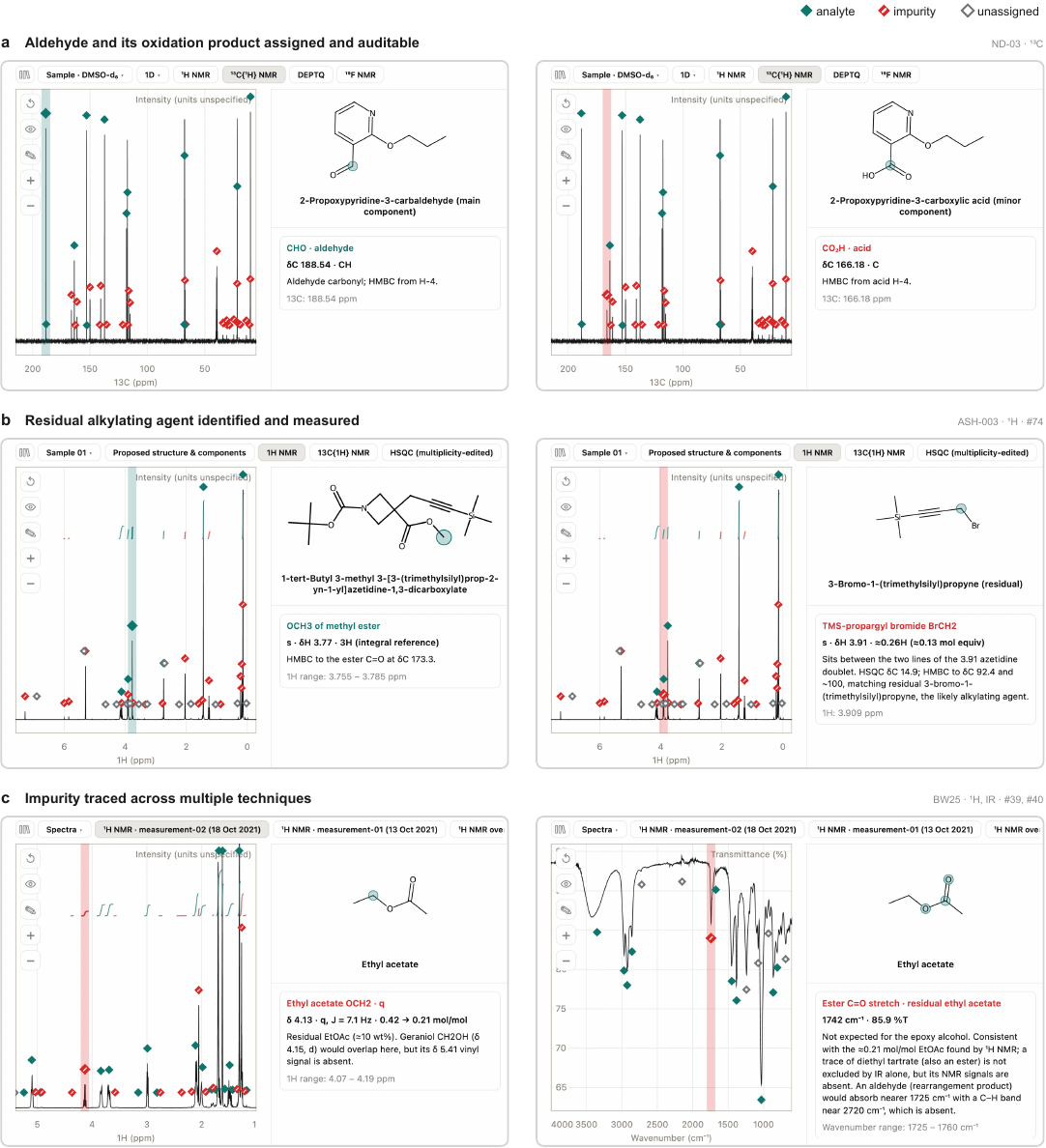}
    \caption{Impurities identified by Opus 5.5 in SpecDeck. (a) In ND-03, the agent assigned the carboxylic acid formed by oxidation of the aldehyde, at approximately 0.28 equiv. (b) In ASH-003, it identified residual TMS-propargyl bromide, the alkylating agent used in the synthesis, at approximately 0.13 equiv. (c) In the product of a geraniol epoxidation, the agent measured residual ethyl acetate at 0.21 equiv from its $^1$H quartet and matched it to an ester carbonyl band at 1742~cm$^{-1}$ in the IR spectrum.}
    \label{fig:impurity-gallery}
\end{figure}
\clearpage
\subsection{Experimental artefacts}
\label{app:gallery-artefacts}
\begin{figure}[H]
    \centering
    \includegraphics[width=\linewidth]{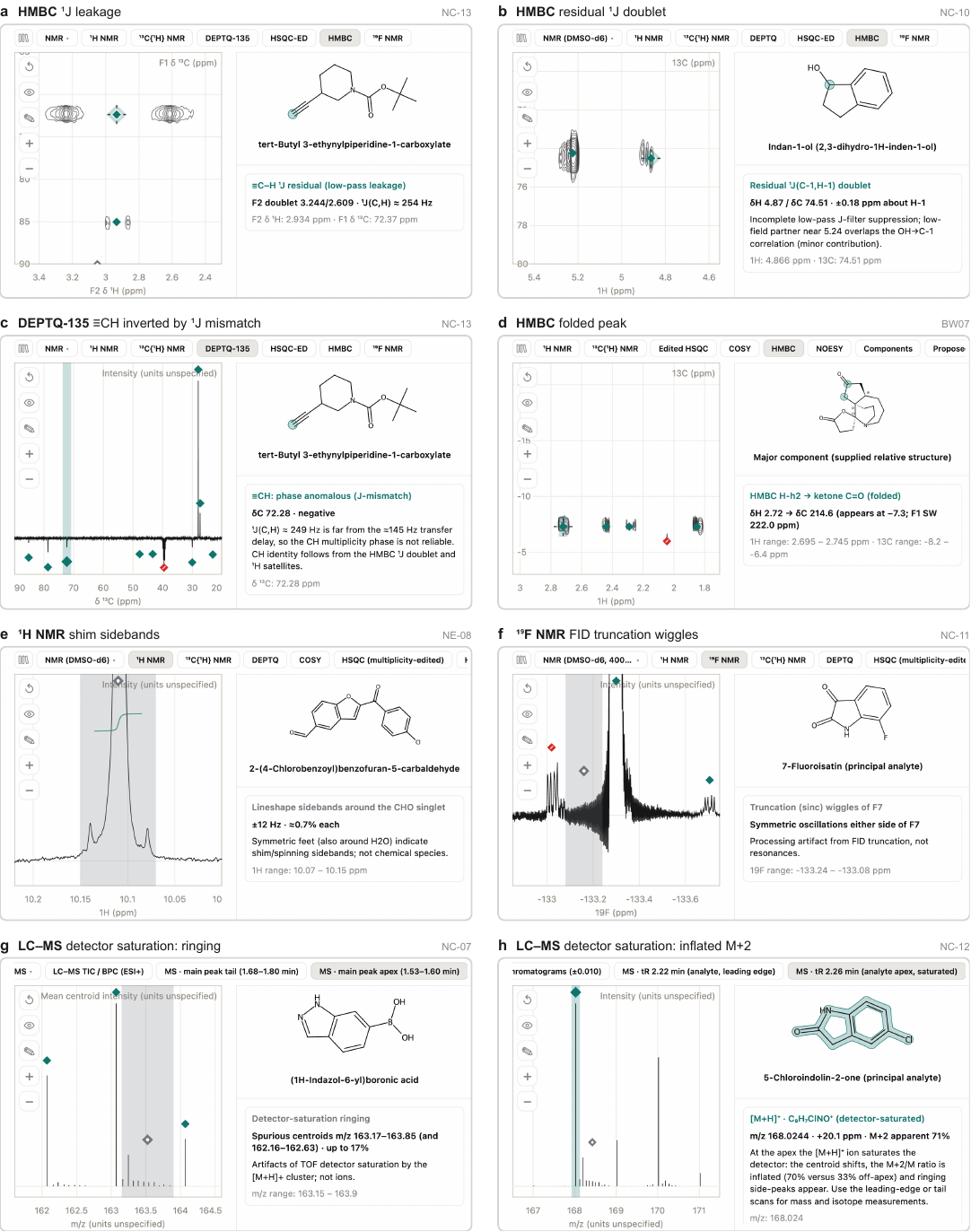}
    \caption{Experimental artefacts identified by Opus 5.5 in SpecDeck. (a) One-bond leakage in an HMBC spectrum. (b) A residual one-bond doublet in an HMBC spectrum. (c) An alkyne CH signal inverted in a DEPTQ-135 spectrum by a one-bond coupling mismatch. (d) A folded ketone correlation in an HMBC spectrum. (e) Shim sidebands in a $^1$H spectrum. (f) Truncation wiggles in a $^{19}$F spectrum. (g) Ringing caused by detector saturation in LC--MS. (h) An inflated M+2 signal caused by detector saturation in LC--MS.}
    \label{fig:acquisition-errors}
\end{figure}
\clearpage
\subsection{LC--MS}
\label{app:gallery-lcms}
\begin{figure}[H]
    \centering
    \includegraphics[width=\linewidth]{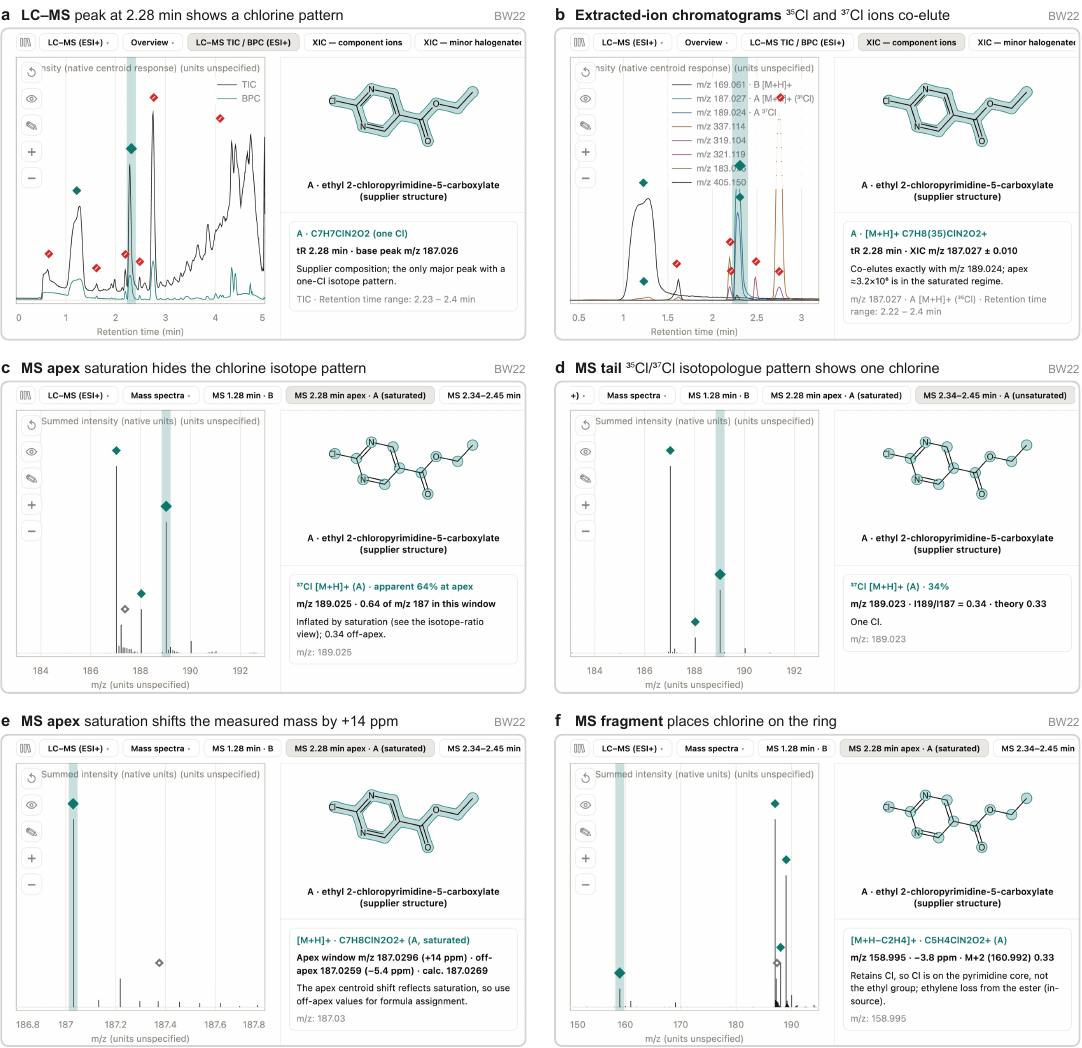}
    \caption{LC--MS analysis of ethyl 2-chloropyrimidine-5-carboxylate by Opus 5.5 in SpecDeck. (a) Total-ion and base-peak chromatograms. (b) Co-eluting extracted-ion chromatograms of the $^{35}$Cl and $^{37}$Cl ions. (c) An inflated M+2 signal caused by detector saturation at the peak apex. (d) A one-chlorine isotope pattern identified in the tail of the peak. (e) A shift in the measured mass caused by detector saturation at the peak apex. (f) An in-source fragment that places chlorine on the ring.}
    \label{fig:bw22-ms-chlorine}
\end{figure}
\clearpage
\subsection{MS fragmentation}
\label{app:gallery-fragmentation}
\begin{figure}[H]
    \centering
\includegraphics[width=\linewidth]{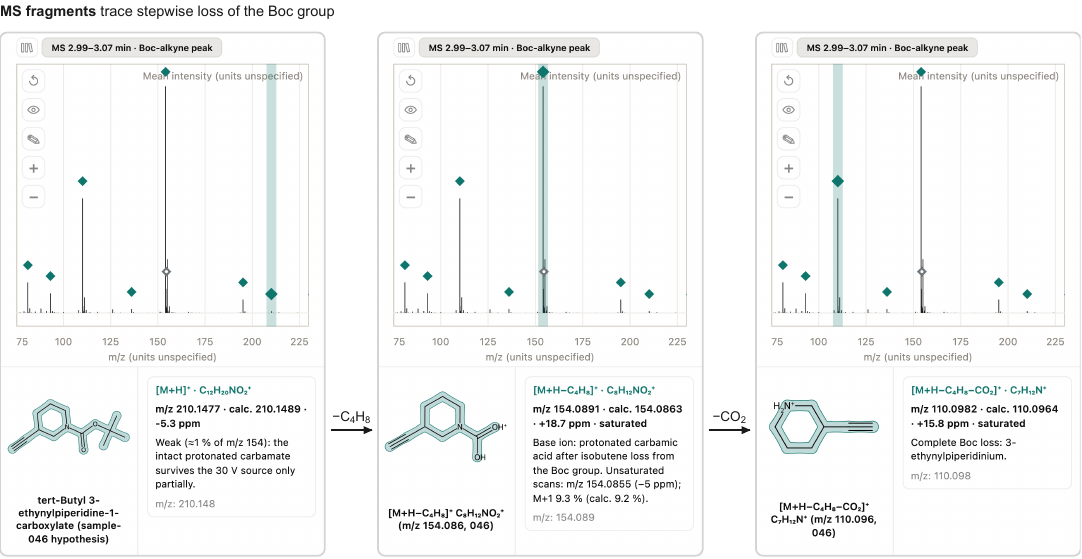}
    \caption{MS fragmentation of \textit{tert}-butyl 3-ethynylpiperidine-1-carboxylate assigned by Opus 5.5 in SpecDeck. Each view shows the same mass spectrum with a different ion selected. (Left) The protonated molecule. (Centre) The ion formed by loss of isobutene from the Boc group. (Right) The ion formed by further loss of CO$_2$.}
    \label{fig:ms-fragmentation}
\end{figure}
\subsection{Infrared (organic)}
\label{app:gallery-ir-organic}
\begin{figure}[H]
    \centering
    \includegraphics[width=\linewidth]{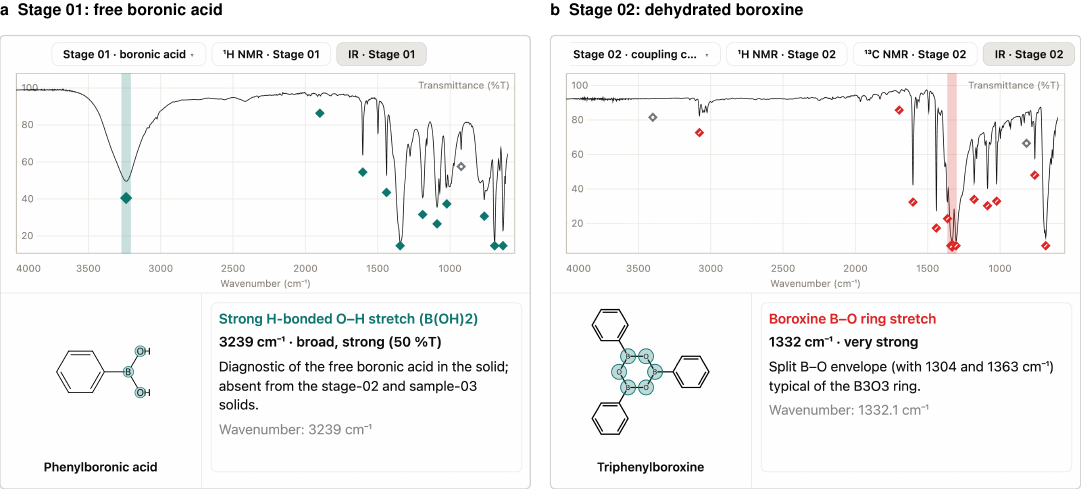}
    \caption{Infrared analysis of a Suzuki coupling by Opus 5.5 in SpecDeck. (a) The O--H stretch of the phenylboronic acid starting material. (b) The B--O ring stretch of triphenylboroxine, formed by dehydration of the boronic acid, in the crude product.}
    \label{fig:ir-organic}
\end{figure}
\clearpage
\subsection{Infrared (inorganic)}
\label{app:gallery-ir-inorganic}
\begin{figure}[H]
    \centering
\includegraphics[width=\linewidth]{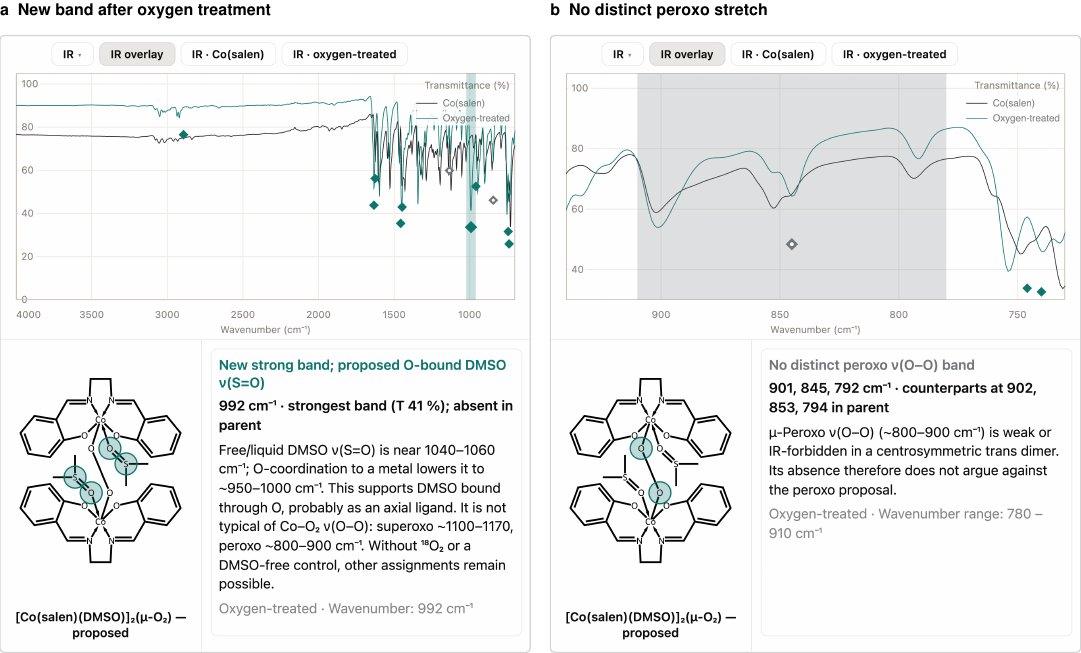}
    \caption{Infrared analysis of the oxygenation of Co(salen) by Opus 5.5 in SpecDeck. (a) A new band in the oxygen-treated solid, assigned to the S=O stretch of O-bound DMSO. (b) The region of the peroxo O--O stretch, in which no distinct band was observed.}
    \label{fig:ir-inorganic}
\end{figure}
\clearpage
\subsection{Supplied images}
\label{app:gallery-images}
\begin{figure}[H]
    \centering
    \includegraphics[width=\linewidth]{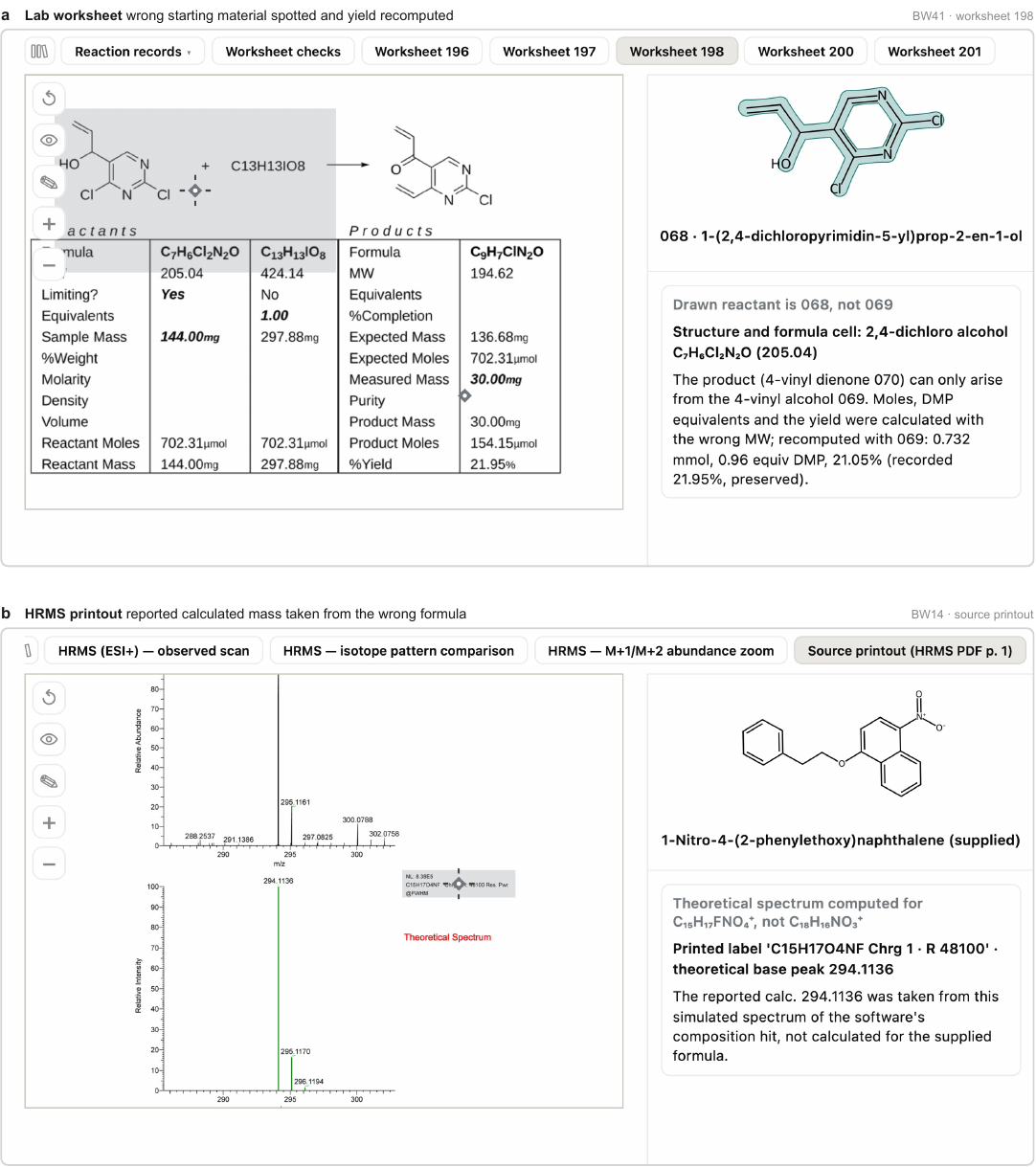}
    \caption{Supplied images analysed by Opus 5.5 in SpecDeck. (a) A laboratory worksheet, in which the agent identified that the wrong starting material had been drawn and recalculated the yield using the corrected structure. (b) An HRMS printout, in which the agent identified that the calculated mass had been taken from the wrong formula.}
    \label{fig:worksheet-error}
\end{figure}
\clearpage
\begingroup
\setlength{\intextsep}{3pt}
\captionsetup{font=small,skip=3pt}
\subsection{Optical rotation}
\label{app:gallery-optical-rotation-wide}
\begin{figure}[H]
\centering
\includegraphics[width=\linewidth]{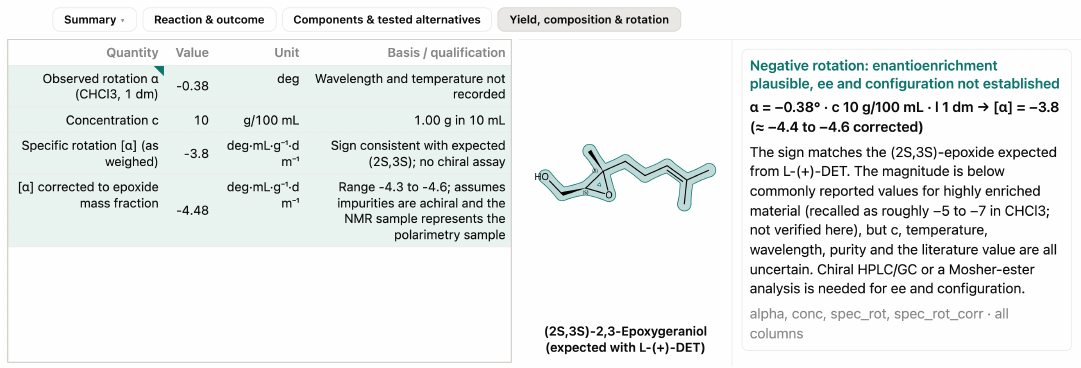}
\caption{Optical rotation of the product of a Sharpless epoxidation of geraniol, analysed by Opus 5.5 in SpecDeck. The agent calculated the specific rotation from the recorded rotation and concentration, and noted that its sign is consistent with the expected (2\textit{S},3\textit{S})-epoxide.}
\label{fig:gallery-optical-rotation-wide}
\end{figure}
\subsection{Magnetic susceptibility}
\label{app:gallery-magnetic-susceptibility-wide}
\begin{figure}[H]
\centering
\includegraphics[width=\linewidth]{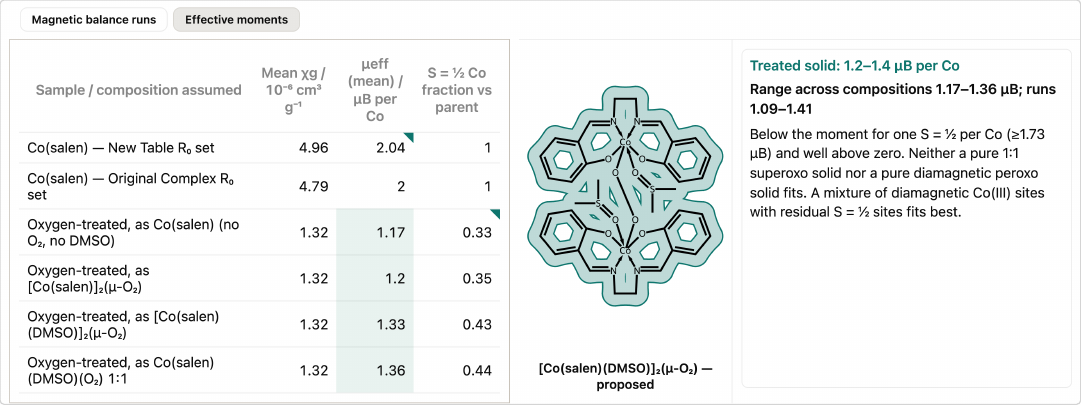}
\caption{Magnetic susceptibility of Co(salen) and the oxygen-treated solid, analysed by Opus 5.5 in SpecDeck. The agent found that the treated solid has fewer unpaired electrons per cobalt than Co(salen) but is not diamagnetic, and proposed a mixture of diamagnetic Co(III) and remaining paramagnetic sites.}
\label{fig:gallery-magnetic-susceptibility-wide}
\end{figure}
\clearpage
\subsection{UV--visible spectroscopy}
\label{app:gallery-uv-visible}
\begin{figure}[H]
\centering
\includegraphics[width=\linewidth]{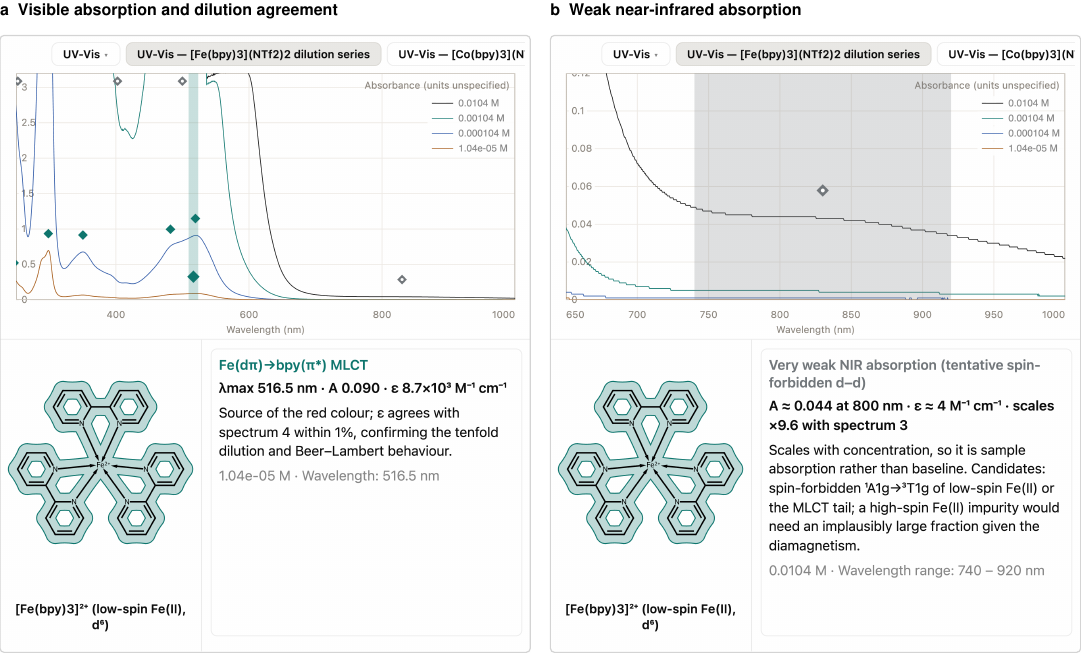}
\caption{UV--visible spectroscopy of [Fe(bpy)$_3$]$^{2+}$ across a dilution series, analysed by Opus 5.5 in SpecDeck. (a) The metal-to-ligand charge-transfer band, with a molar absorptivity that agrees across the dilution series. (b) A weak near-infrared absorption that scales with concentration, tentatively assigned to a spin-forbidden d--d transition.}
\label{fig:gallery-uv-visible}
\end{figure}
\clearpage
\subsection{Cyclic voltammetry}
\label{app:gallery-cv}
\begin{figure}[H]
\centering
\includegraphics[width=\linewidth]{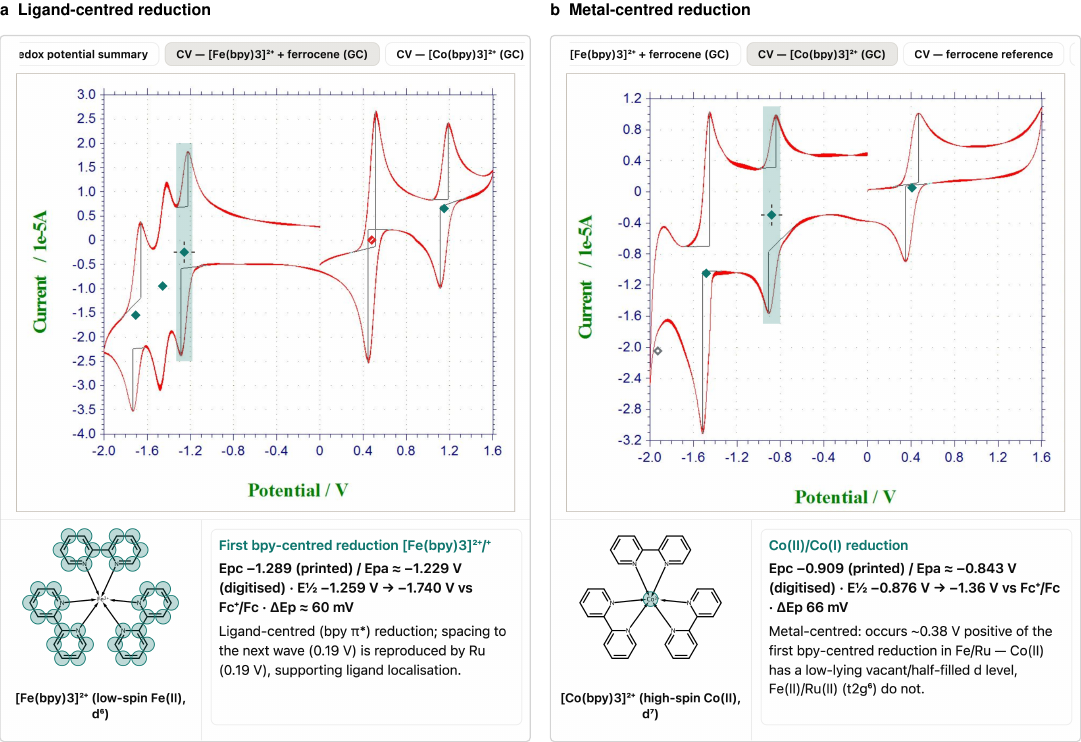}
\caption{Cyclic voltammetry of tris(bipyridine) complexes, analysed by Opus 5.5 in SpecDeck. (a) The first reduction of [Fe(bpy)$_3$]$^{2+}$, assigned to the bipyridine ligand because its separation from the next reduction matches that of the ruthenium complex. (b) The first reduction of [Co(bpy)$_3$]$^{2+}$, assigned to Co(II)/Co(I) because it occurs at a more positive potential than the first ligand reduction of the iron and ruthenium complexes.}
\label{fig:gallery-cv}
\end{figure}
\subsection{Powder X-ray diffraction}
\label{app:gallery-pxrd}
\begin{figure}[H]
\centering
\includegraphics[width=\linewidth]{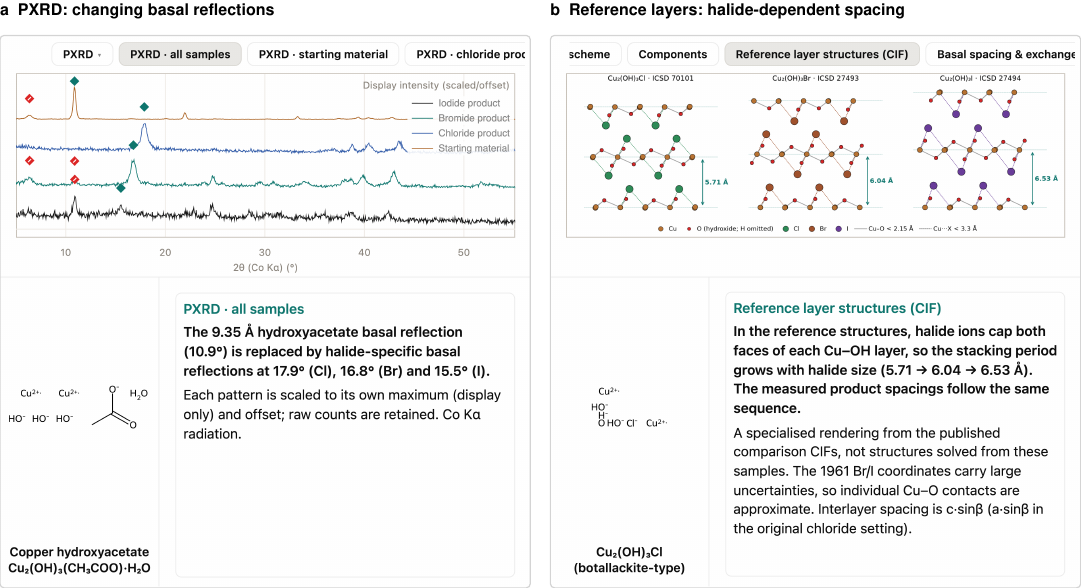}
\caption{Powder X-ray diffraction of copper hydroxyacetate and its halide-treated products, analysed by Opus 5.5 in SpecDeck. (a) Basal reflections that move to lower angle from the chloride to the bromide to the iodide product, indicating an increasing layer spacing. (b) Reference layer structures rendered by the agent from published CIFs~\cite{hawthorne_botallackite_1985,oswald_kristallstrukturen_1961}, in which the spacing increases in the same order.}
\label{fig:gallery-pxrd}
\end{figure}
\clearpage
\endgroup
\subsection{Single-crystal X-ray diffraction}
\label{app:gallery-bw31}
\begin{figure}[H]
    \centering
\includegraphics[width=\linewidth,height=213mm,keepaspectratio]{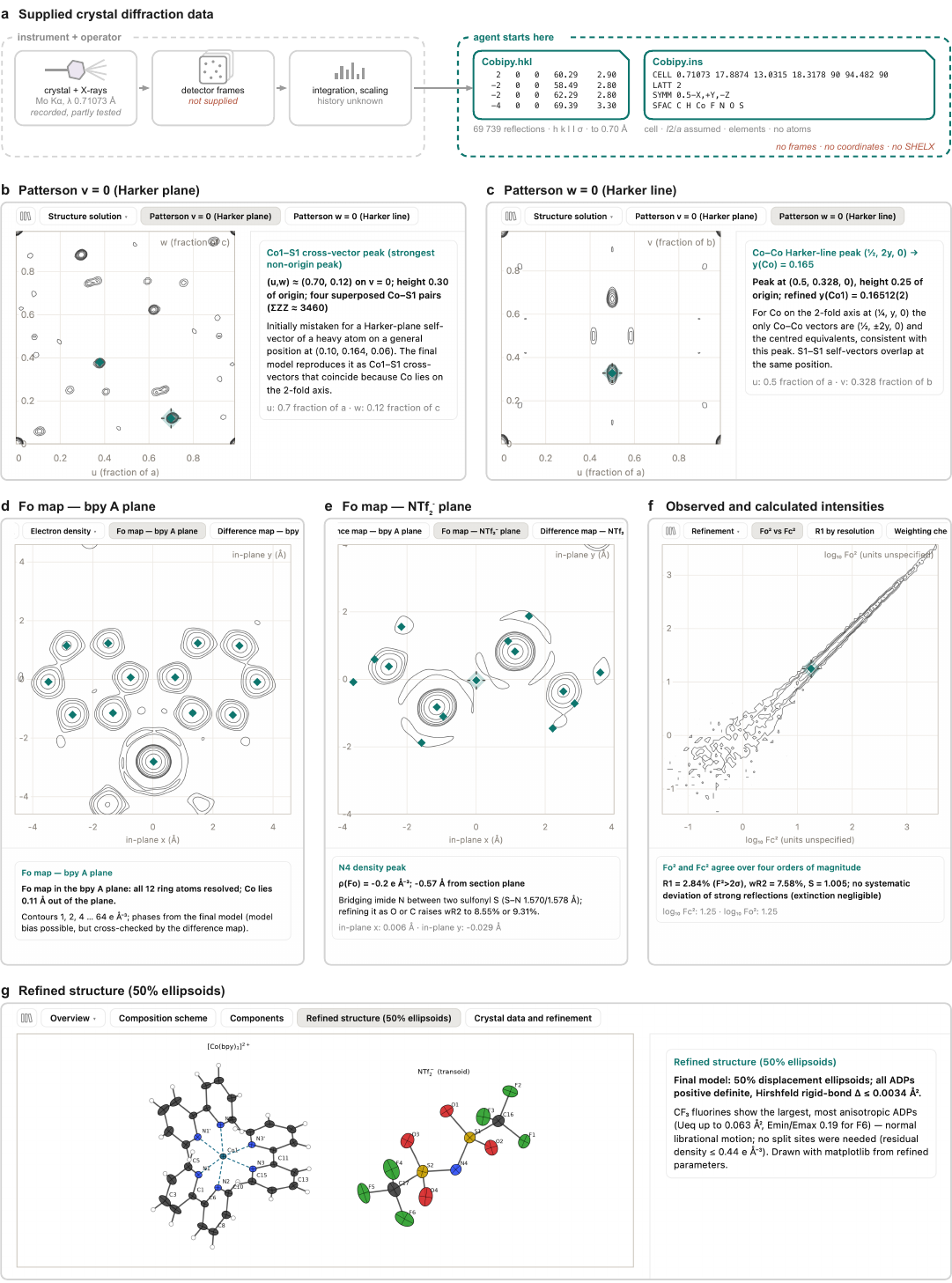}
    \caption{Solution and refinement of a crystal structure from integrated reflections by Opus 5.5 in SpecDeck. The agent was given 69,739 integrated reflections for the cobalt bipyridine complex of Appendix~\ref{app:gallery-bipy}, together with the unit cell, symmetry, and elements but no atoms. The agent wrote its own code to solve and refine the structure. (a) The data supplied. (b,c) Patterson maps locating cobalt on a twofold axis. (d,e) Electron-density maps through a bipyridine ligand and an NTf$_2$ anion. (f) Observed against calculated intensities for the final model. (g) The refined structure, identified by the agent as [Co(bpy)$_3$](NTf$_2$)$_2$ rather than the triflate implied by the context supplied to the agent.}
    \label{fig:bw31-crystallography}
\end{figure}
\clearpage
\section{Images rendered by the agents}
\label{app:gallery-agent-images}
\subsection{Images rendered during the analysis of NMR data}
\label{app:agent-images-nmr}
\begin{figure}[H]
    \centering
    \includegraphics[width=\linewidth]{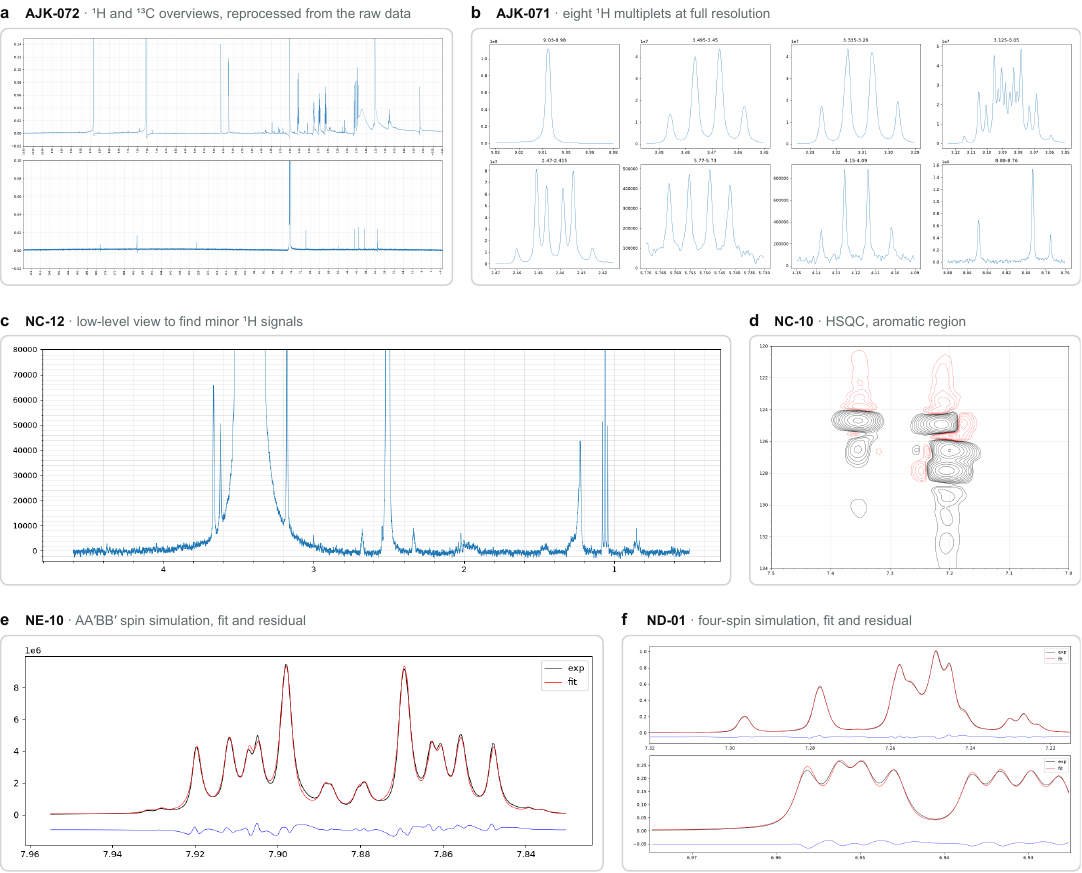}
    \caption{Images rendered by Opus 5.5 during the analysis of NMR data. The agents created these images for their own inspection and did not include them in their final reports. (a) $^1$H and $^{13}$C spectra reprocessed from the raw data. (b) Eight $^1$H multiplets at full resolution. (c) A low-level view of a $^1$H spectrum, used to find minor signals. (d) The aromatic region of an HSQC spectrum. (e) A spin simulation of an AA$'$BB$'$ system, with the fit and residual. (f) A four-spin simulation, with the fit and residual.}
    \label{fig:agent-images}
\end{figure}
\clearpage

\clearpage
\newgeometry{left=13.5mm,right=13.5mm,top=12mm,bottom=12mm,footskip=7mm}
\clearpage
\section{Analysis across experiments and reaction stages}
\label{app:integrated-analysis}
\subsection{Reconstructing a synthetic route from unlabelled NMR spectra}
\label{app:gallery-ajk-blind}
\begin{figure}[H]
    \centering
    \includegraphics[width=\linewidth]{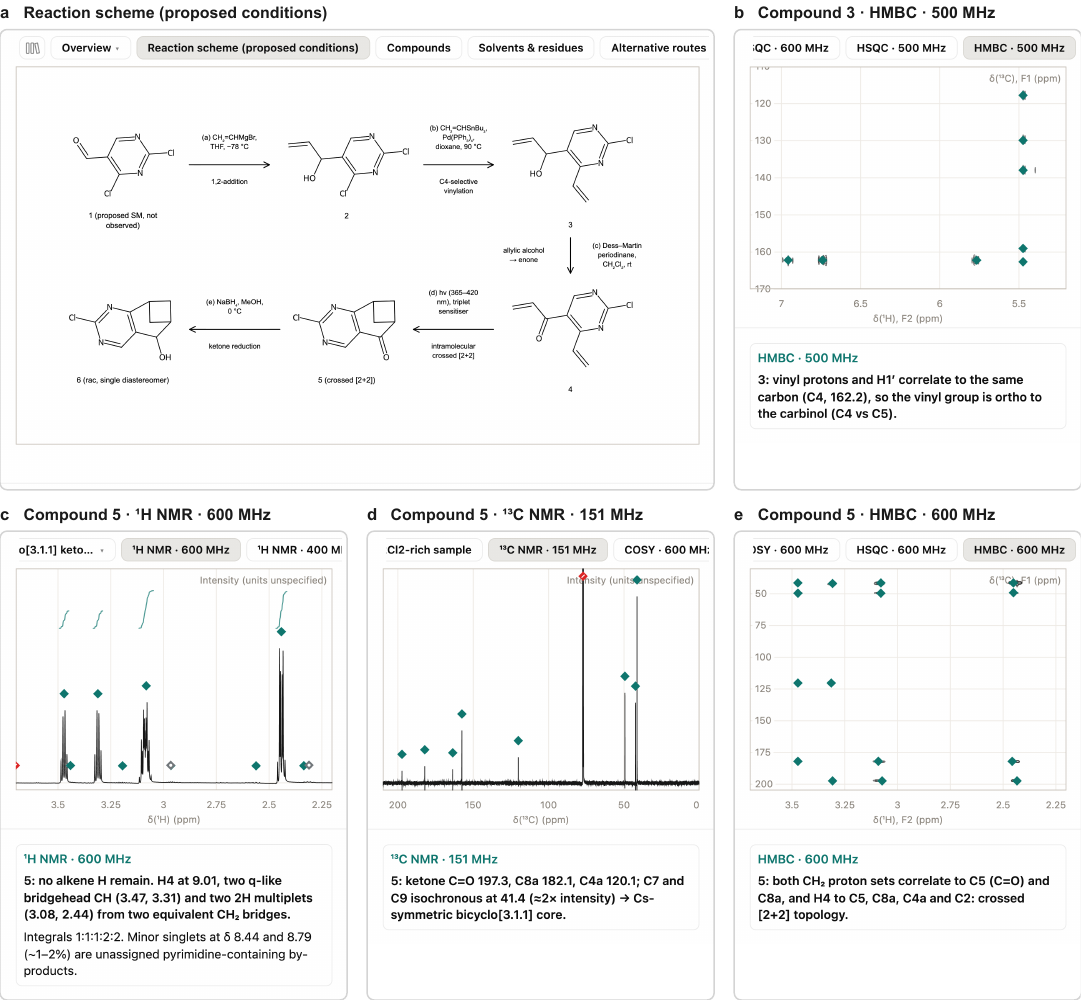}
    \caption{Reconstruction of a synthetic route~\cite{kerckhoffs_bcheps_2026} from blinded NMR spectra by Opus 5.5 in SpecDeck. The agent was given 36 NMR spectra without being told which spectra belonged to each compound. (a) The reaction scheme drawn by the agent. Structures 2--6 and their order were assigned from the spectra; the starting aldehyde 1, reagents, and conditions are the agent's proposals. (b) The HMBC spectrum of 3, which places the vinyl group next to the carbinol. (c,d) The $^1$H and $^{13}$C spectra of 5. (e) The HMBC spectrum of 5, which supports the crossed [2+2] product.}
    \label{fig:ajk-blind-route}
\end{figure}
\clearpage
\newgeometry{left=13.5mm,right=13.5mm,top=8mm,bottom=8mm,footskip=5mm}
\subsection{Analysing the same route with preparation records}
\label{app:gallery-ajk}
\noindent\begin{minipage}{\linewidth}
\centering
\includegraphics[width=\linewidth]{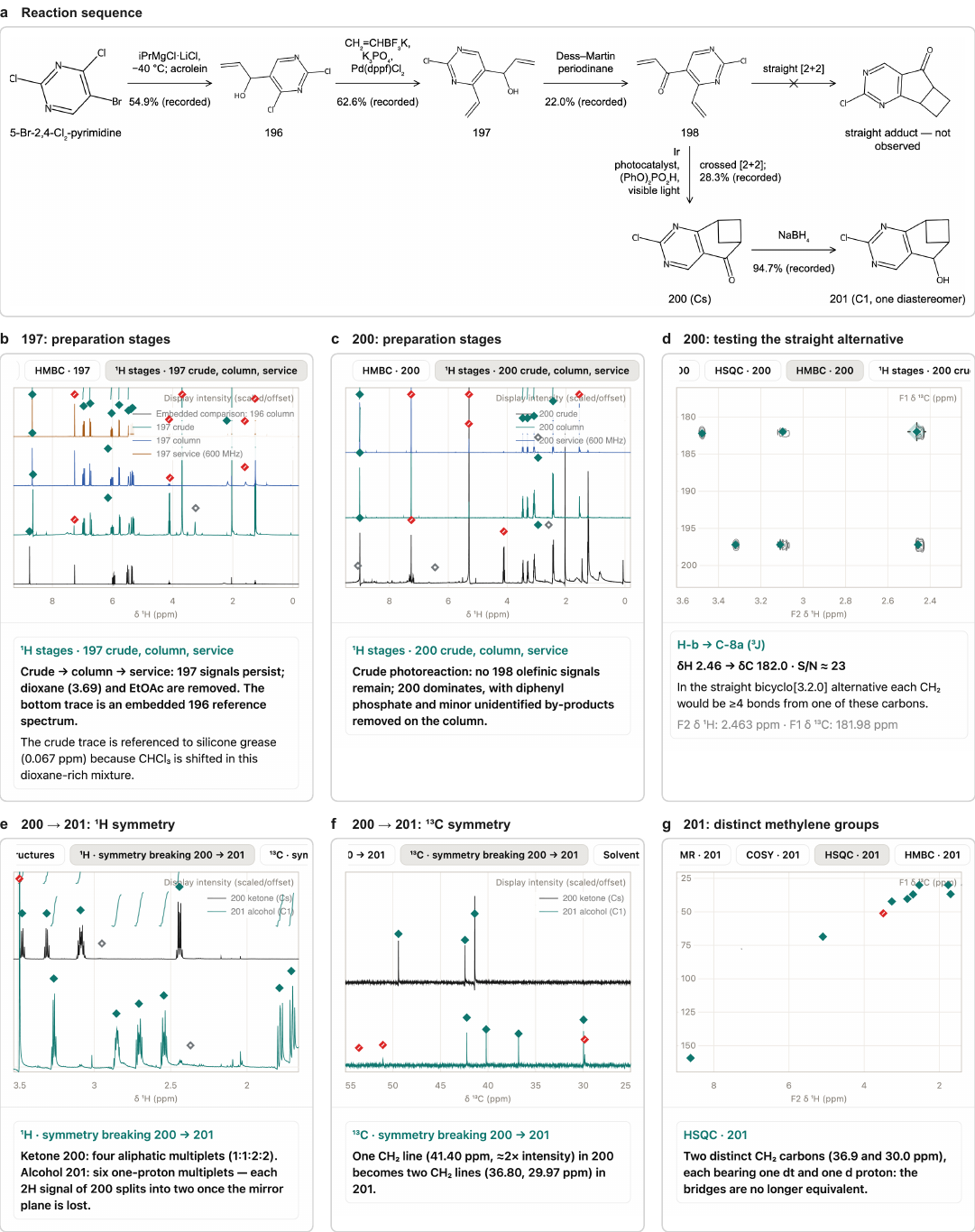}
\captionsetup{font=footnotesize,skip=3pt}
\captionof{figure}{Analysis of a synthetic route~\cite{kerckhoffs_bcheps_2026} using the preparation records by Opus 5.5 in SpecDeck. The agent was given the same 36 NMR spectra as in Appendix~\ref{app:gallery-ajk-blind}, grouped into five samples, together with the preparation records and proposed structures. (a) The reaction sequence. (b,c) Crude, column, and service $^1$H spectra of 197 and 200. (d) HMBC correlations that rule out the straight [2+2] product. (e,f) The loss of symmetry from 200 to 201 in the $^1$H and $^{13}$C spectra. (g) The HSQC spectrum of 201, with two distinct methylene carbons.}
\label{fig:ajk-integrated}
\end{minipage}
\clearpage
\newgeometry{left=13.5mm,right=13.5mm,top=12mm,bottom=12mm,footskip=7mm}
\subsection{Internal probes of sample conditions in the tautomer study}
\label{app:gallery-nc04-probes}
\begin{figure}[H]
    \centering
    \includegraphics[width=\linewidth]{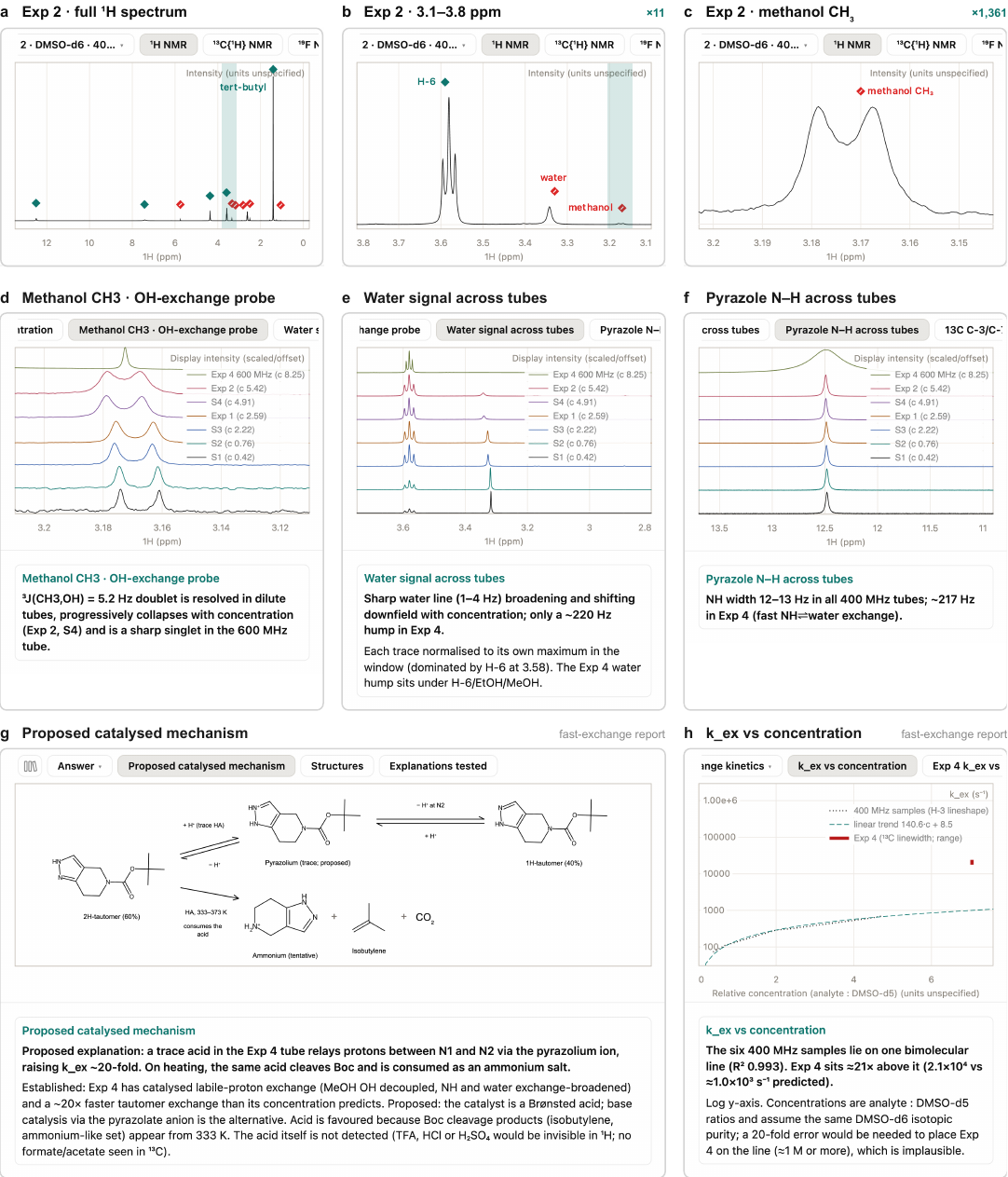}
    \caption{Internal probes of sample conditions in the tautomer study (NC-04) by Opus 5.5 in SpecDeck. In follow-up analyses, new agents were given the 34 NMR spectra and asked which signals report on the conditions in each sample, and why one sample exchanged faster. (a--c) The $^1$H spectrum of one sample, enlarged in two steps to show the methanol signal. (d--f) The methanol, water, and N--H signals across seven samples. (g) The mechanism proposed for the faster exchange. (h) Exchange rate against relative concentration. The labels and enlargement factors in a--c were added by the authors.}
    \label{fig:nc04-probes}
\end{figure}
\clearpage
\subsection{Benzoin reduction and acetonide formation}
\label{app:gallery-benzoin}
\begin{figure}[H]
    \centering
    \includegraphics[width=\linewidth]{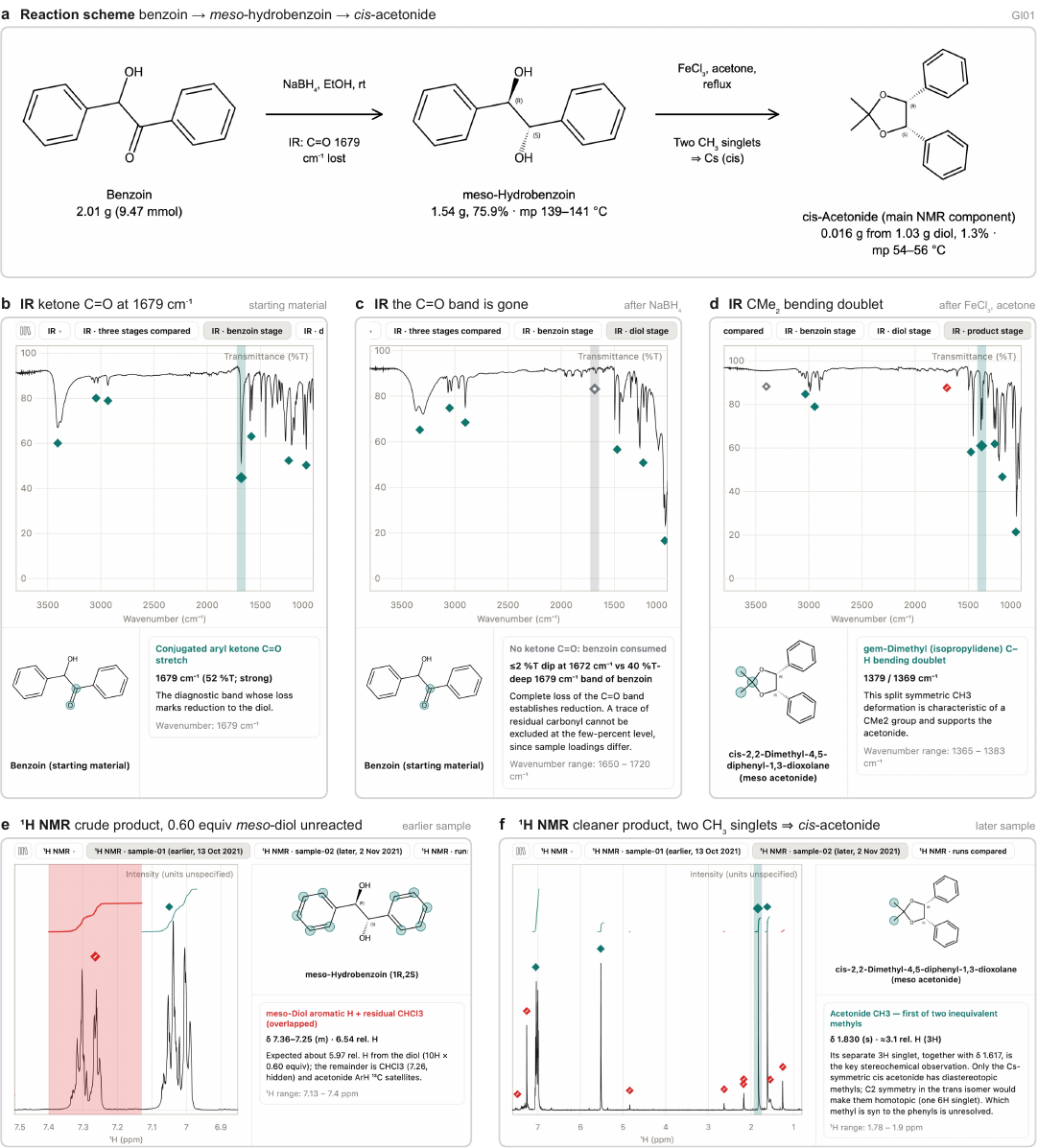}
    \caption{Benzoin reduction and acetonide formation, analysed by Opus 5.5 in SpecDeck. The agent was given IR spectra, $^1$H NMR data, and laboratory records for each stage, with the intended structures but no stereochemistry. (a) The reaction scheme, in which the agent assigned the diol as \textit{meso}-hydrobenzoin and the acetonide as the \textit{cis} isomer. (b,c) The benzoin carbonyl stretch, which disappears after reduction. (d) The bending doublet of the acetonide gem-dimethyl group. (e) The $^1$H spectrum of an earlier sample, containing unreacted diol. (f) The $^1$H spectrum of a later sample, in which two methyl singlets indicate the \textit{cis}-acetonide.}
    \label{fig:gi01-benzoin}
\end{figure}
\clearpage
\subsection{Pyrrole formation and ring expansion}
\label{app:gallery-pyrrole}
\begin{figure}[H]
    \centering
    \includegraphics[width=\linewidth]{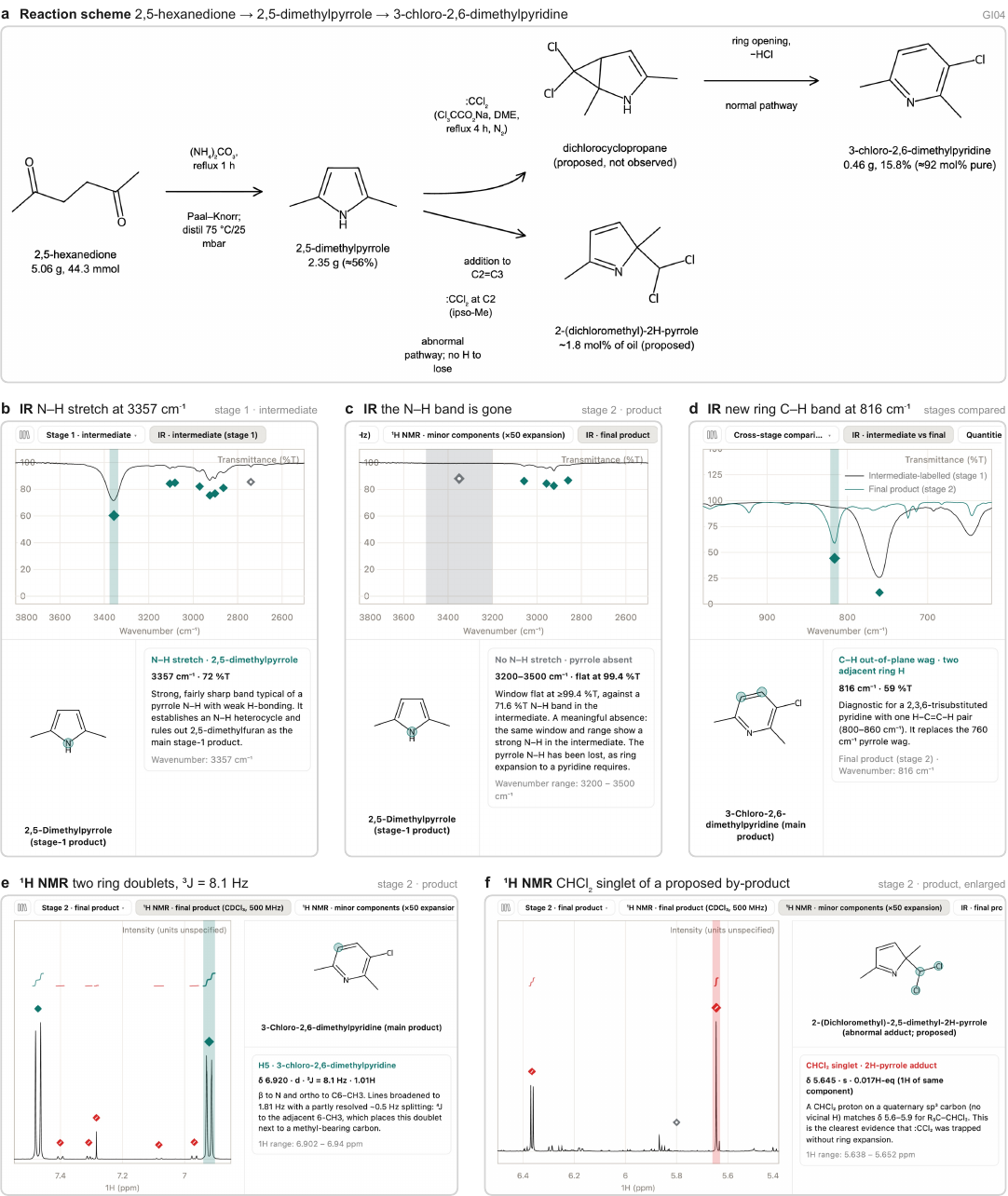}
    \caption{Pyrrole formation and ring expansion, analysed by Opus 5.5 in SpecDeck. The agent was given IR spectra of both stages, a $^1$H NMR spectrum of the product, and laboratory records, with the intended structures. (a) The reaction scheme, in which the agent assigned the product as 3-chloro-2,6-dimethylpyridine and proposed a side reaction that forms the by-product in f. (b,c) The pyrrole N--H stretch, which disappears after ring expansion. (d) A new ring C--H band in the product. (e) Two ring doublets in the $^1$H spectrum, from adjacent ring hydrogens. (f) The CHCl$_2$ singlet of a proposed by-product.}
    \label{fig:gi04-pyrrole}
\end{figure}
\clearpage
\newgeometry{left=13.5mm,right=13.5mm,top=7mm,bottom=7mm,footskip=4mm}
\subsection{Electronic structure of tris(bipyridine) complexes}
\label{app:gallery-bipy}
\begin{figure}[H]
    \captionsetup{font=small,skip=4pt}
    \centering
\includegraphics[width=\linewidth,height=235mm,keepaspectratio]{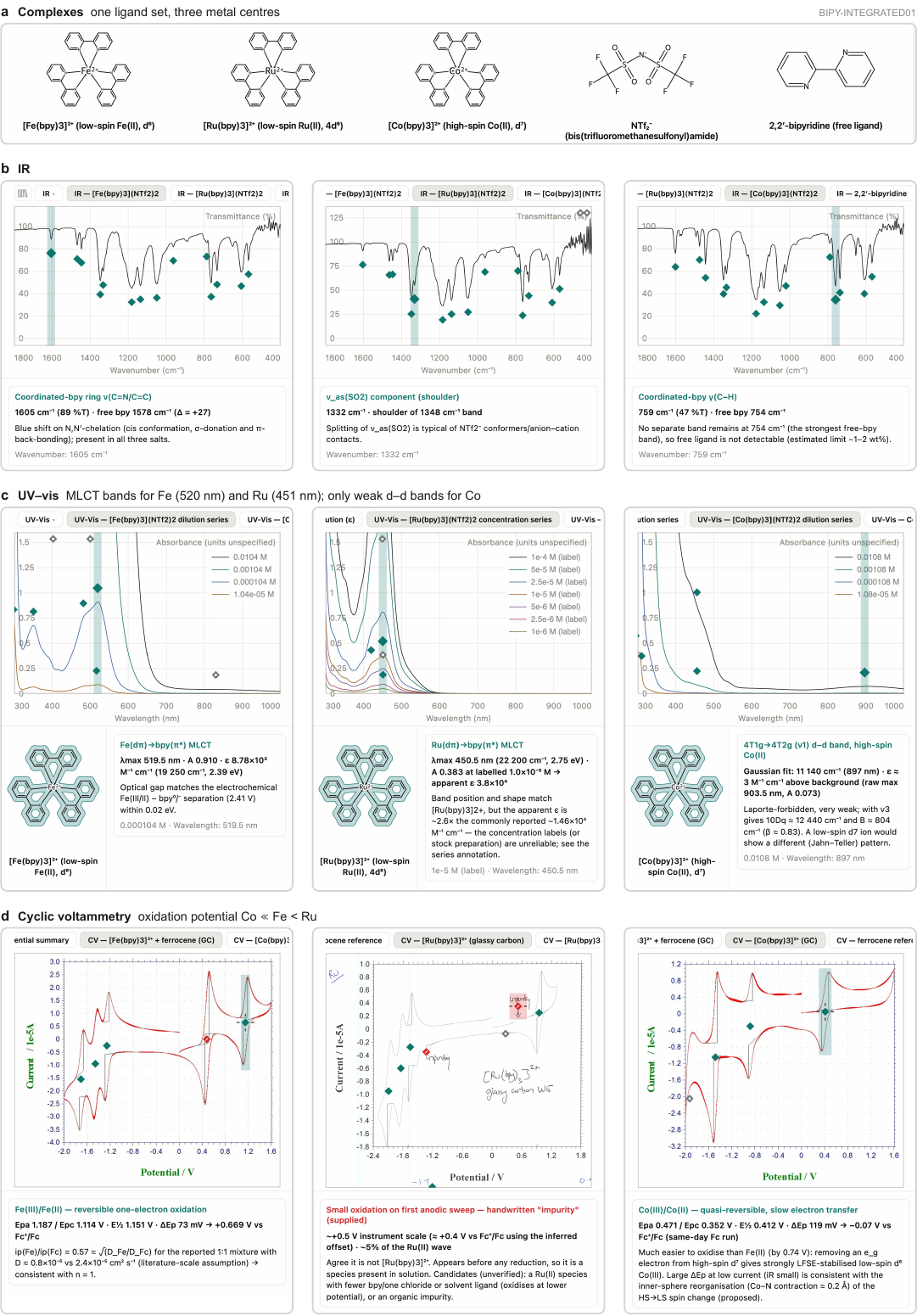}
    \caption{Electronic structure of tris(bipyridine) complexes of iron, ruthenium, and cobalt, analysed by Opus 5.5 in SpecDeck. The agent was given IR, UV--visible, cyclic voltammetry, magnetic susceptibility, elemental analysis, and diffraction data, with the preparation records, and asked to explain the composition, electronic structure, and reactivity of the complexes. (a) The complexes. (b--d) The Fe, Ru, and Co complexes from left to right. (b) IR bands of the coordinated bipyridine. (c) Metal-to-ligand charge-transfer bands for Fe and Ru, and a weak d--d band for Co. (d) Cyclic voltammograms, in which the oxidation potential increases from Co to Fe to Ru. The crystal structure of the cobalt complex is shown in Appendix~\ref{app:gallery-bw31}.}
    \label{fig:bipy-integrated}
\end{figure}
\clearpage
\newgeometry{left=13.5mm,right=13.5mm,top=12mm,bottom=12mm,footskip=7mm}
\section{Agent-generated reports}
\label{app:agent-reports}
\subsection{Characterising a pentacyclic lactone from NMR and HRMS data (J-049)}

\label{app:prompt-jeremy049}
The following four-page report was generated by Opus 5.5 (high effort) in Claude Code 2.1.309, in an isolated session without web search, with access only to the supplied data and SpecDeck.

The supplied data comprised $^1$H NMR, $^{13}$C NMR, COSY, edited HSQC, HMBC, and NOESY datasets (C$_6$D$_6$; Bruker raw and processed data), and high-resolution mass spectrometry data. The report is reproduced as generated. The conversation in Figure~\ref{fig:specdeck-chat-followup} is illustrative and is not a transcript of this run.

\begin{center}
\begin{tabular}{ll}
\toprule
Run metric & Recorded value \\
\midrule
Date & 29 October 2026 \\
Elapsed wall-clock time & 69.1 minutes \\
Input tokens (total) & 37,460,261 \\
\quad Cache-read & 37,018,661 \\
\quad Cache-creation & 441,342 \\
\quad Uncached & 258 \\
Output tokens (total) & 182,515 \\
\quad Including thinking tokens & 82,937 \\
Cost reported by Claude Code & \$14.59 \\
\bottomrule
\end{tabular}
\end{center}
{\small Token counts and cost are the totals reported by Claude Code for all model calls in the session. The cost is an estimate, not an actual subscription charge.}

\subsection*{Exact scientific prompt}
\begin{lstlisting}[basicstyle=\ttfamily\footnotesize,frame=none,columns=fullflexible,keepspaces=true,breaklines=true,breakatwhitespace=true,xleftmargin=1.5em,xrightmargin=1.5em]
Do a comprehensive structure elucidation of this sample using the supplied NMR and mass spectrometry data. Determine the structure of the principal analyte independently and make the fullest assignments supported by the evidence, noting any uncertainty or additional components if present.

Save an annotated SpecDeck report linking the assignments and structural conclusions to the relevant evidence. Then use the SpecDeck scientific PDF report skill, following its single-compound characterisation-report guidance, to present the proposed structure, assignments, supporting spectra and reasoning.

Determine the relative stereochemistry wherever the data support it, linking each stereochemical conclusion to its evidence and clearly identifying unresolved stereochemical relationships.
\end{lstlisting}

\includepdf[pages=1,pagecommand={\addtocounter{subsection}{-1}\refstepcounter{subsection}\label{app:example-characterisation-report}\thispagestyle{empty}\ReportCaseSticker{\ref{app:example-characterisation-report}}{1}{4}},fitpaper=true]{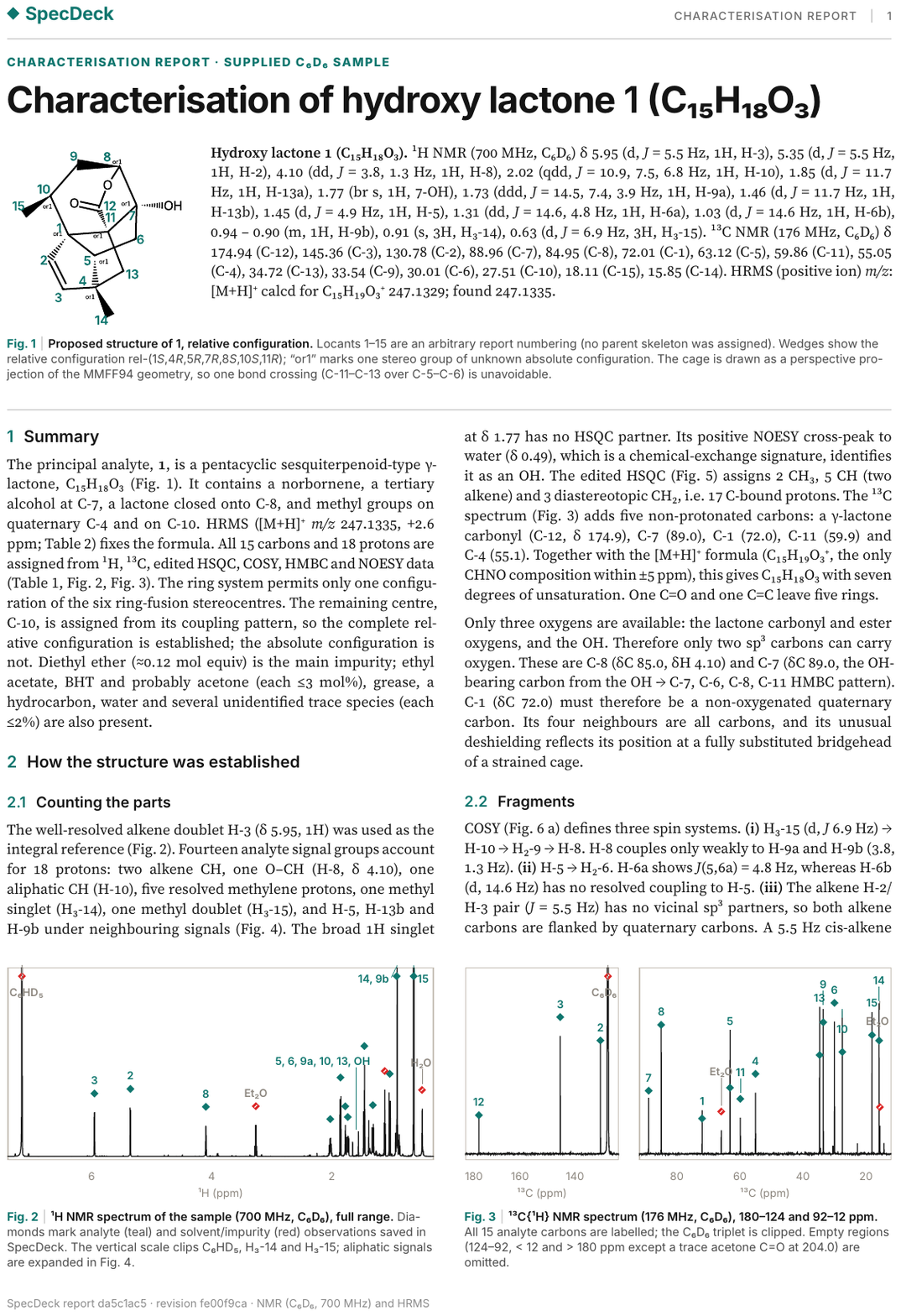}
\includepdf[pages=2,pagecommand={\thispagestyle{empty}\ReportCaseSticker{\ref{app:example-characterisation-report}}{2}{4}},fitpaper=true]{figures/appendix/jeremy049-opus55-characterisation.pdf}
\includepdf[pages=3,pagecommand={\thispagestyle{empty}\ReportCaseSticker{\ref{app:example-characterisation-report}}{3}{4}},fitpaper=true]{figures/appendix/jeremy049-opus55-characterisation.pdf}
\includepdf[pages=4,pagecommand={\thispagestyle{empty}\ReportCaseSticker{\ref{app:example-characterisation-report}}{4}{4}},fitpaper=true]{figures/appendix/jeremy049-opus55-characterisation.pdf}

\clearpage
\subsection{Re-examining a reported taxane structure and assessing its chemical implications (J-053)}
\label{app:prompt-taxane-fable}
The following seven-page report was generated by Fable 5.2 (high effort) in Claude Code 2.1.309, in an isolated session without web search, with access only to the supplied data and SpecDeck.

The supplied data comprised a thesis describing the compound (compound \textbf{316}) and seven NMR datasets in two acquisition groups recorded on different dates: two $^1$H, one $^{13}$C, COSY, edited HSQC, HMBC, and NOESY (CDCl$_3$; Bruker raw and processed data). The report is reproduced as generated.

\begin{center}
\begin{tabular}{ll}
\toprule
Run metric & Recorded value \\
\midrule
Date & 12 November 2026 \\
Elapsed wall-clock time & 81.6 minutes \\
Input tokens (total) & 20,399,189 \\
\quad Cache-read & 18,741,750 \\
\quad Cache-creation & 1,409,142 \\
\quad Uncached & 248,297 \\
Output tokens (total) & 434,783 \\
\quad Including thinking tokens & 148,782 \\
Cost reported by Claude Code & \$12.33 \\
\bottomrule
\end{tabular}
\end{center}
{\small Token counts and cost are the totals reported by Claude Code for all model calls in the session. The cost is an estimate, not an actual subscription charge.}

\subsection*{Exact scientific prompt}
\begin{lstlisting}[basicstyle=\ttfamily\footnotesize,frame=none,columns=fullflexible,keepspaces=true,breaklines=true,breakatwhitespace=true,xleftmargin=1.5em,xrightmargin=1.5em]
Here is a thesis and the raw NMR data for one of the compounds described in it. Use SpecDeck to investigate whether the experimental data support the structure and assignments reported in the thesis. Analyse the spectra, compare your findings with the thesis, and explain any agreements, discrepancies or revisions supported by the evidence.

Go beyond the structural comparison and explore the data in depth. Pursue unexpected observations, connect evidence across experiments and with the chemistry described in the thesis, and investigate insights that a chemist might otherwise overlook. Consider what your findings imply for the preparation, reactivity and interpretation of this compound. Test competing explanations and be clear about what you can establish and what remains uncertain.

Save a fully annotated SpecDeck report linking your structures, assignments and conclusions to the evidence, and create a scientific PDF explaining your analysis and discoveries. Include informative spectrum views, molecular structures and reaction schemes where they help explain the chemistry, and cite the relevant thesis pages.
\end{lstlisting}



\section*{Supplementary material}

STRUCTURE RE-EXAMINATION · THESIS COMPOUND 316 · 500 MHZ NMR, $CDCL_3$

# The P450 diol of taxadienone 16 is the 7β,13β-diol, not the 6,13-diol

Re-analysis of the raw NMR data against the thesis assignment | 12 November 2026

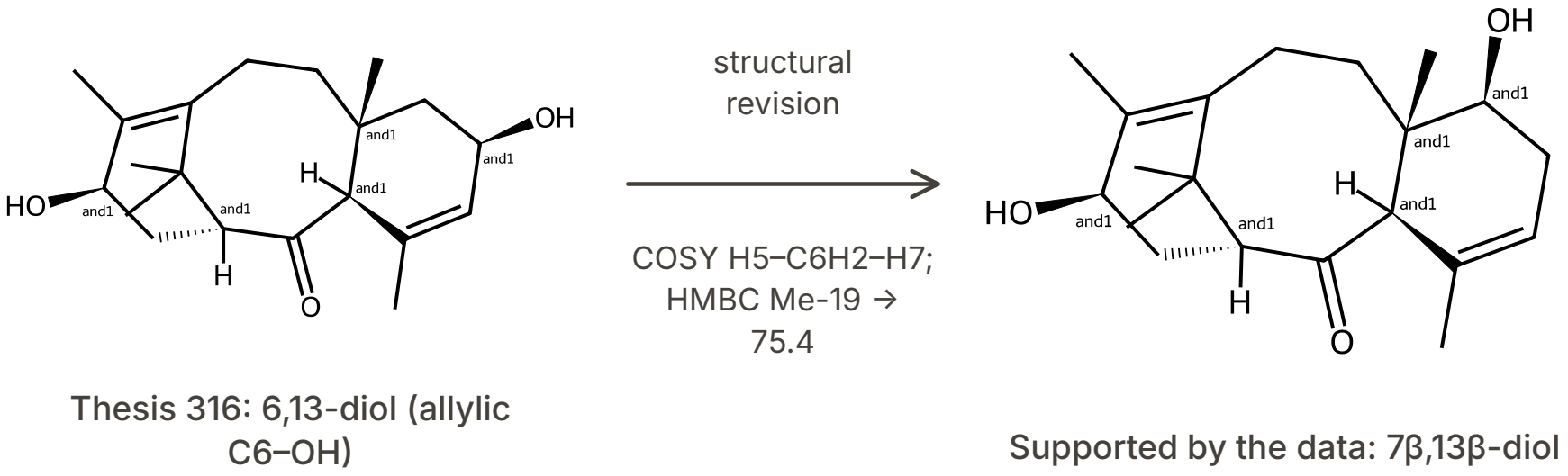


**Fig. 1 | The second hydroxyl group of 316 is on C7, not C6.** Left: the structure drawn in the thesis (pp 100, 214), an allylic 6-ol. Right: the constitution and relative configuration supported by the supplied spectra. Both are racemic (relative configuration only; “and1” marks the racemic stereo group). The text under the arrow names the two decisive observations.

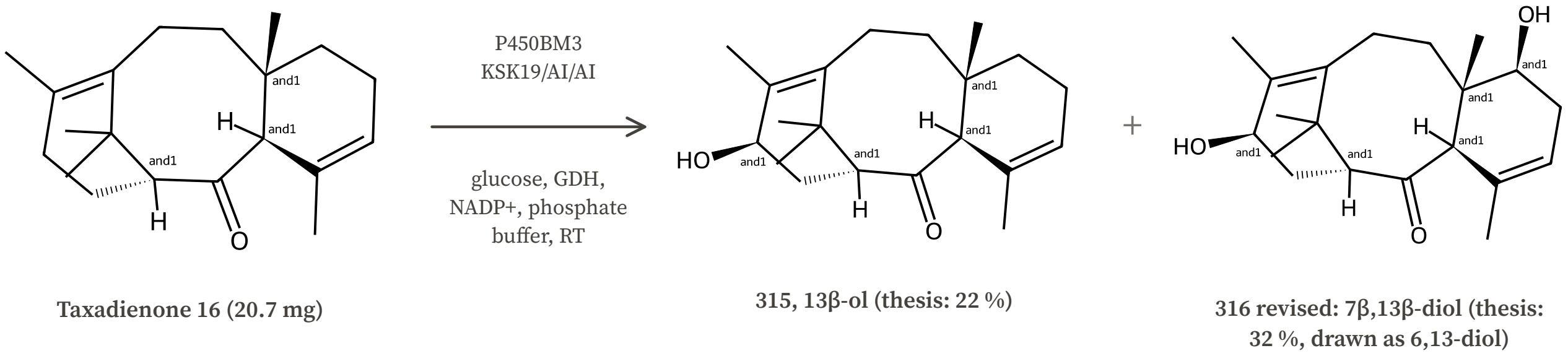


**Fig. 2 | Enzymatic oxidation of taxadienone 16 as described in the thesis, with 316 drawn as revised here.** Conditions and yields from thesis pp 100 and 214 (Scheme 4.10). The thesis draws the second hydroxyl of 316 on C6. No spectra of 315 or 16 were supplied; their structures are taken from the thesis.

The supplied spectra reproduce every shift in the thesis peak list for **316** (18 $^{1}H$ and 20 $^{13}C$ values, thesis p 215), so the data set is the right one, and the skeleton and the 13β-hydroxyl are confirmed. The position of the second hydroxyl is not: COSY, HSQC and HMBC place it on C7, and couplings and NOESY make it 7β (equatorial). Compound **316** is (1R*,3R*,7S*,8S*,13R*)-7,13-dihydroxy-4,8,12,15,15-pentamethyltricyclo[9.3.1.$0^{3,8}$]pentadeca-4,11-dien-2-one (Fig. 1). In the thesis list only the labels C6/H6 and C7/H7 need to be exchanged, but the chemical meaning changes: the enzyme hydroxylated an unactivated methylene, not an allylic one.

## 1 The thesis claim

Taxadienone **16** (20.7 mg) was oxidised with the $P450_{BM3}$ mutant KSK19/AI/AI (glucose, GDH, $NADP^{+}$, phosphate buffer, RT; General Procedure B, thesis pp 115–116). Chromatography (petrol/ether) gave mono-alcohol **315** (4.8 mg, 22 %), diol **316** (7.4 mg, 32 %, colourless oil) and recovered **16** (30 %) (thesis p 214; Fig. 2). The thesis states that “oxidation occurred at the C6 and C13 positions” (p 100), names **316** as the 6,13-diol (p 214), and lists $\delta_C$ 75.4 as C6, 31.3 as C7, $\delta_H$ 3.48–3.39 (m) as H6 and the multiplets at 2.19–2.11 and 2.10–2.01 as H7 (p 215). The hydroxyl protons are not reported. Relative configuration was assigned from NOESY (Appendix D, p 253).

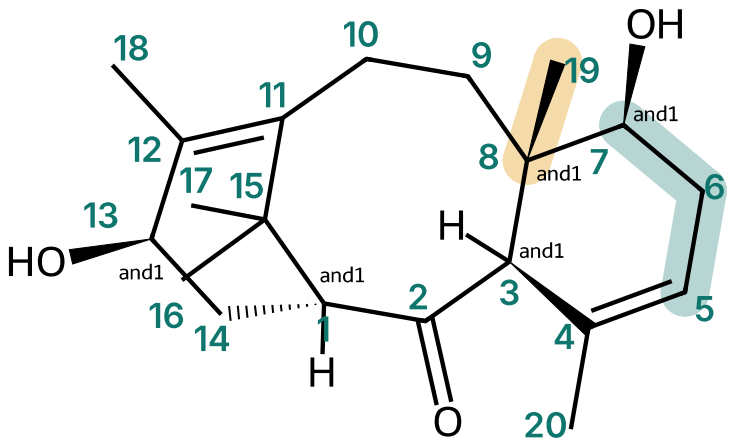


**Fig. 3 | Revised structure of 316 with taxane numbering.** Teal: the H5–$C6H_2$–H7 spin system traced by COSY. Gold: the C8–Me-19 unit whose HMBC correlations locate the carbinol carbon. Relative configuration; racemic.

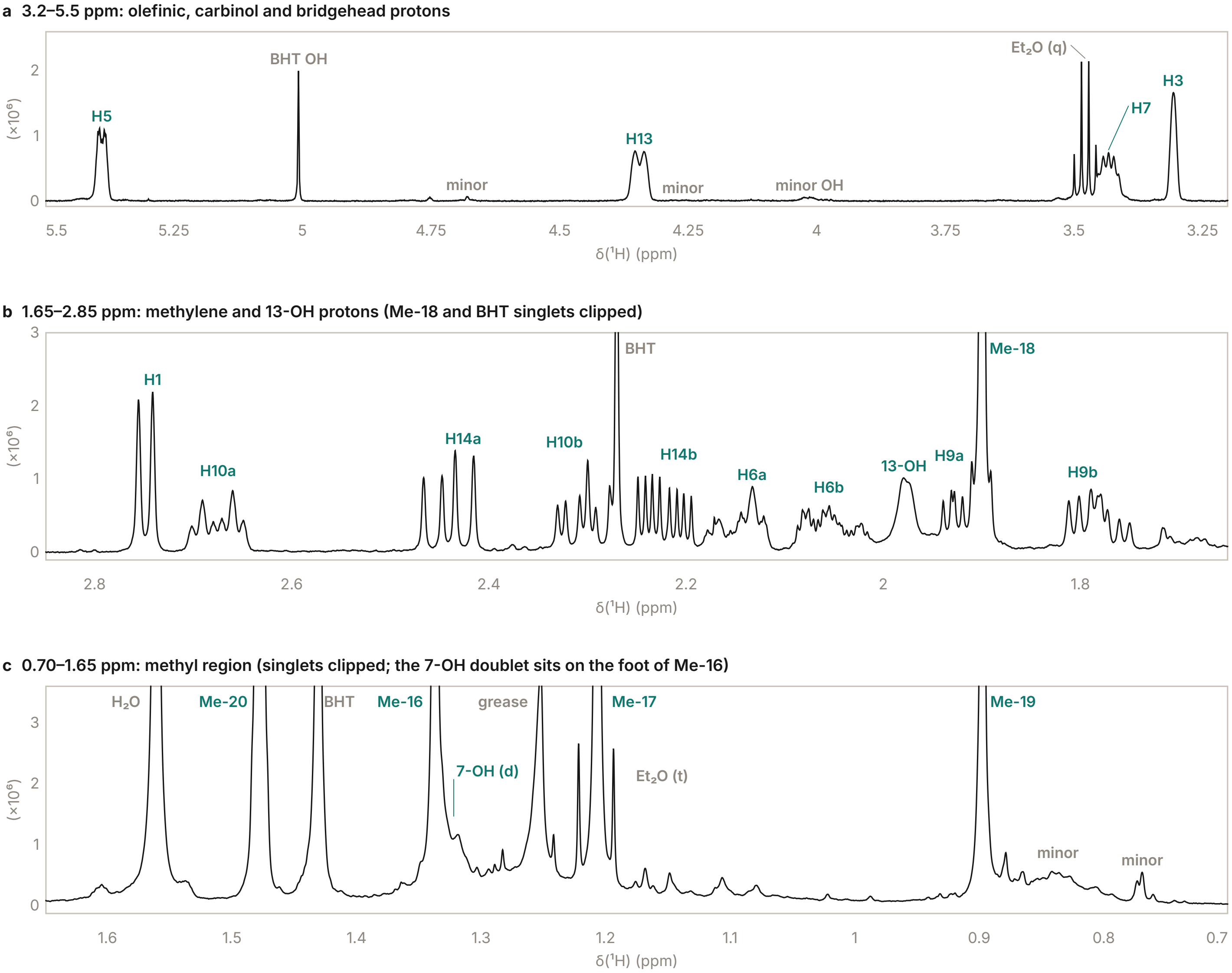


**Fig. 4 | $^1H$ NMR spectrum of the 316 sample (500 MHz, $CDCl_3$, 14 May 2017) in three expansions.** Exponential line broadening 0.3 Hz, referenced to $CHCl_3$ at 7.26 ppm. Teal labels: analyte, revised assignment; grey: BHT, diethyl ether, water, grease and unidentified minor signals. Each panel has its own vertical scale; in b and c the methyl, BHT, water and grease singlets are clipped so that the multiplets and the 7-OH doublet are visible.

The supplied data are two acquisition groups on one $CDCl_3$ sample: $^1H$, COSY, edited HSQC, $^{13}C$ and HMBC (14 May 2017) and a second $^1H$ with a NOESY (1 June 2017). Taxane numbering is used throughout (Fig. 3); the thesis labels the methyls H1a (Me-20), H1b (Me-19), H1c (Me-18), H1d (Me-16) and H1e (Me-17).

## 2 What the spectra show

### 2.1 Counting the parts

The $^1H$ spectrum (Fig. 4) contains one olefinic proton (H5, 5.39), two carbinol protons (4.35 and 3.43), two isolated methines (3.31, 2.75), eight methylene protons and five methyl singlets. Integrals against the H1 doublet give 0.99–1.02 H for the other isolated one-proton signals (H5, H13, H3, H10a). Two further one-proton signals that are absent from the thesis list are hydroxyl protons: a broad signal at 1.98 and a doublet ($J \approx 5$ Hz) at 1.32 on the foot of Me-16 (Fig. 4 c). The carbinol multiplet at 3.43 lies under the diethyl ether quartet at 3.48, which is why the thesis could only quote a range for it; with the quartet identified it is a ddd with $J \approx$ 10, 5 and 5 Hz.

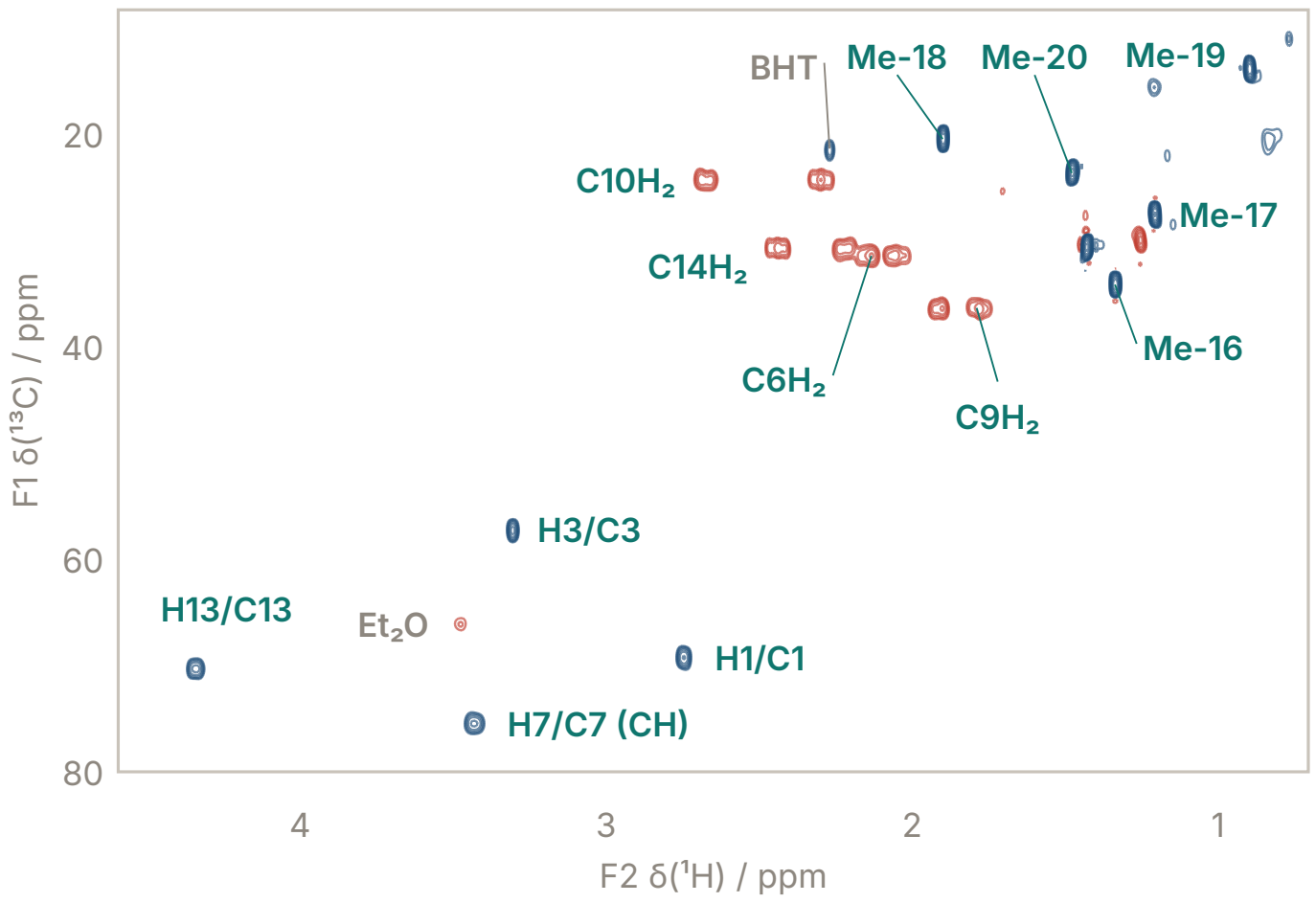


**Fig. 5 | Multiplicity-edited HSQC, aliphatic region.** Positive contours (blue) are CH and $CH_3$, negative (red) $CH_2$. The carbon at 75.4 ppm is a CH ($\delta_H$ 3.43); the carbon at 31.3 ppm is a $CH_2$ ($\delta_H$ 2.13, 2.05). Window 4.6–0.7 / 8–80 ppm; saved contour levels.

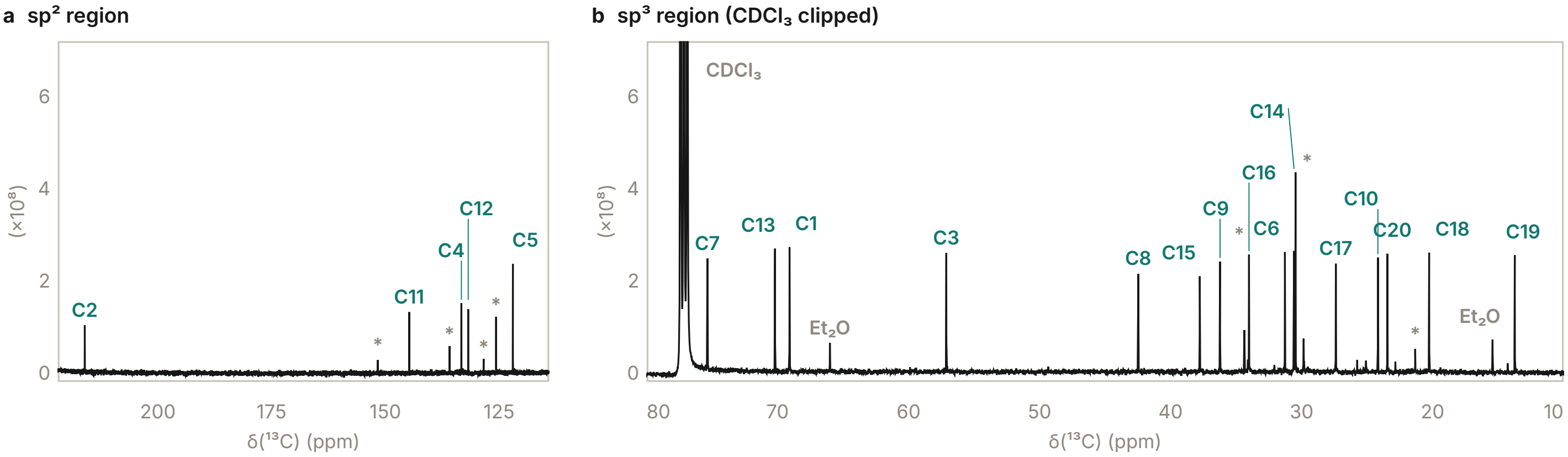


**Fig. 6** | **$^{13}C\{^{1}H\}$ NMR spectrum (126 MHz, $CDCl_3$) with the revised assignment.** Line broadening 1.0 Hz, referenced to $CDCl_3$ at 77.16 ppm. Two windows (222–114 and 80–10 ppm) on a common vertical scale; the solvent triplet is clipped. Grey asterisks mark the seven BHT lines; diethyl ether is labelled. C14 (30.58) is resolved from the taller BHT $C(CH_3)_3$ line at 30.47 ppm.

**Table 1** | NMR data for 316 with the revised assignment (numbering in Fig. 3). Bold entries are the thesis labels that must be exchanged.

| Position | $\delta_C$, type | $\delta_H$, mult. (J in Hz) | Thesis label (p 215) | HMBC (H → C) | NOESY contacts |
|---|---|---|---|---|---|
| 1 | 69.1, CH | 2.75, d (7.2) | C1/H1 | 2, 3, 11, 13, 14, 15, 17 | H14a, H14b, Me-16, Me-17, H3 (w) |
| 2 | 216.1, C | | C2 | | |
| 3 | 57.1, CH | 3.31, br s | C3/H3 | 4 (w) | H13, H7, H9b, H14a, Me-20, H1 (w), Me-19 (w) |
| 4 | 133.3, C | | C4 | | |
| 5 | 122.0, CH | 5.39, narrow m | C5/H5 | 3, 7 | H6a, H6b, Me-20 |
| 6 | 31.3, $CH_2$ | a (α, eq) 2.13, m<br>b (β, ax) 2.05, m | **“C7/H7”** | a: 4, 5, 7, 8 | a: H5, H7, Me-19 (w)<br>b: Me-19, H7, H5 |
| 7 | 75.4, CH | 3.43, ddd (≈ 10, 5, 5)[a] | **“C6/H6”** | 9, 19 (w) | H3, H9b, H6a, H6b, H9a, Me-19 (w) |
| 8 | 42.5, C | | C8 | | |
| 9 | 36.2, $CH_2$ | a (β) 1.92, ddd (15.0, 5.5, 4.0)[b]<br>b (α) 1.78, ddd (≈ 15, 11, 5.5) | C9/H9 | 3, 7, 8, 10, 11, 19 | a: Me-19, H7<br>b: H7, H3, Me-19 |
| 10 | 24.2, $CH_2$ | a 2.68, dt (15.5, 5.5)<br>b 2.30, ddd[b] | C10/H10 | 8, 9, 11, 12, 15 | a: Me-18<br>b: Me-17, Me-19 |
| 11 | 144.8, C | | C11 | | |
| 12 | 131.8, C | | C12 | | |
| 13 | 70.2, CH | 4.35, br d (8.6) | C13/H13 | | H3, H14a, Me-18, H14b (w) |
| 14 | 30.6, $CH_2$ | a (α) 2.44, dd (16.0, 9.3)<br>b (β) 2.22, ddd (≈ 16, 7, 3.7) | C14/H14 | a: 1, 2, 12, 15<br>b: 1, 2, 13 | a: H13, H3, Me-20, H1<br>b: H1, Me-16 |
| 15 | 37.8, C | | C15 | | |
| 16 | 34.0, $CH_3$ | 1.34, s | C1d/H1d | 1, 11, 15, 17 | H1, H14b |
| 17 | 27.4, $CH_3$ | 1.21, s | C1e/H1e | 1, 11, 15, 16 | H1, H10b, Me-19 |
| 18 | 20.3, $CH_3$ | 1.90, s | C1c/H1c | 11, 12, 13 | H13, H10a |
| 19 | 13.7, $CH_3$ | 0.90, s | C1b/H1b | 3, 7, 8, 9 | Me-17, H9a, H6b, H9b, H10b |
| 20 | 23.5, $CH_3$ | 1.48, narrow m | C1a/H1a | 3, 4, 5 | H5, H3, H14a |
| 7-OH | | 1.32, d (≈ 5)[c] | not listed | | exchange with $H_2O$ |
| 13-OH | | 1.98, br s | not listed | | exchange with $H_2O$ |

$CDCl_3$, 298 K, 500 MHz ($^{1}H$) and 126 MHz ($^{13}C$); $\delta_H$ referenced to $CHCl_3$ 7.26, $\delta_C$ to $CDCl_3$ 77.16. Carbon types from edited HSQC. HMBC lists the carbons reached from the protons of each position; the C2 correlations appear folded in F1; the methine protons H3 and H13 give at most weak HMBC peaks. (w) = weak. Descriptors a/b and α/β from J values and NOESY. [a] Overlapped by the $Et_2O$ quartet; one 5 Hz splitting is to 7-OH. [b] Partly overlapped (H9a by Me-18, H10b by the BHT methyl); the J values for H9a are those of the thesis, which the visible lines match. [c] On the foot of Me-16; located by COSY to H7 and by exchange with water.

Edited HSQC (Fig. 5) pairs every protonated carbon with its protons and finds five $CH_3$, four $CH_2$ and five CH groups. The $^{13}C$ spectrum (Fig. 6) shows the 20 expected lines, each within 0.05 ppm of the thesis value, so six carbons are quaternary. Two facts already conflict with a 6-ol: the carbinol carbon at 75.4 ppm carries the proton at 3.43 ppm, and the carbon at 31.3 ppm is a methylene whose protons (2.13, 2.05) are those the thesis calls H7. Full assignments are collected in Table 1.

## 2.2 The carbinol carbon is C7

**COSY** (Fig. 7 a). The olefinic H5 couples to the methylene protons at 2.13 (strong) and 2.05 (weak), and that same methylene couples to the carbinol proton at 3.43, which in turn shows a cross-peak to the hydroxyl doublet at 1.32. The chain is therefore $H5–C6H_2–C7H(OH)$. H5 has no vicinal coupling to the carbinol proton: at the H5/3.43 position there is at most a trace ($\leq 11\sigma$, about 1 % of the H5/H6a peak), of the size expected for a four-bond path. A 6-

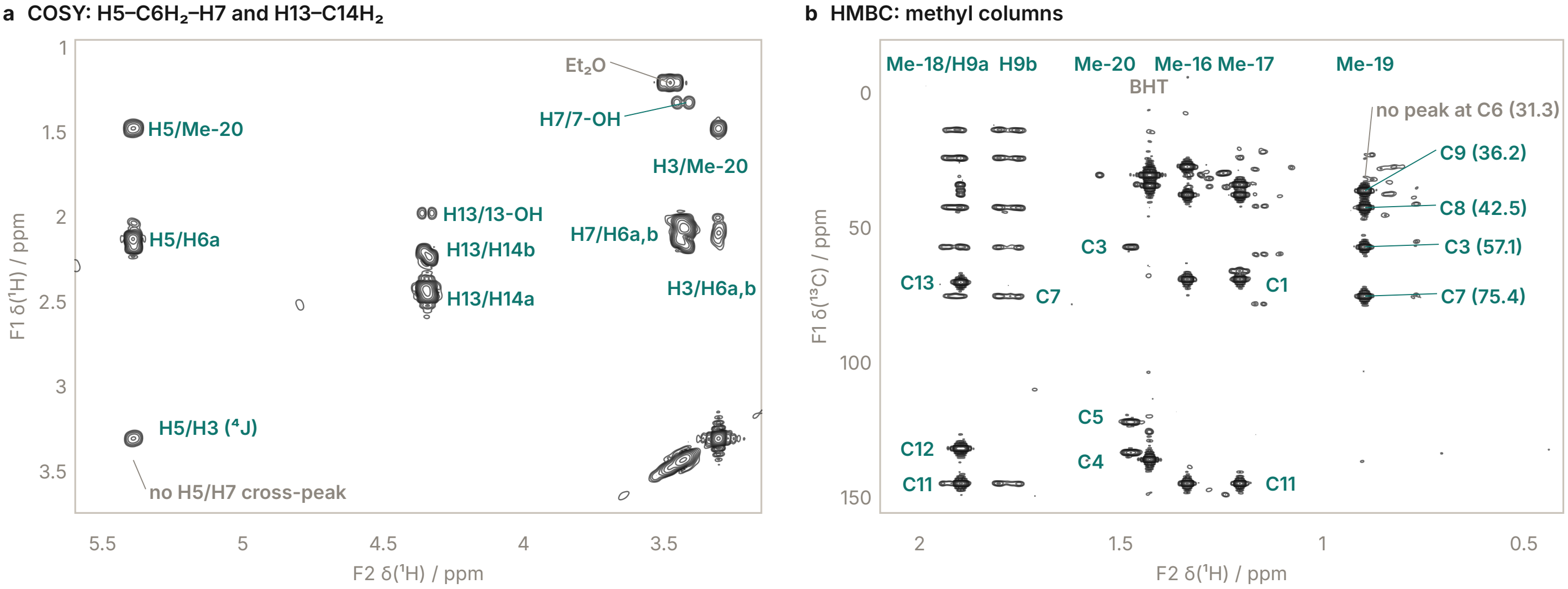



**Fig. 7 | The two experiments that locate the hydroxyl group on C7.** a, Magnitude COSY, F2 5.60–3.15 / F1 0.95–3.75 ppm: H5 couples to C6$H_2$ and C6$H_2$ to the carbinol proton H7; there is no H5/H7 cross-peak. H13 couples to C14$H_2$ and to 13-OH. b, Magnitude HMBC, methyl columns (F2 2.10–0.40 ppm): Me-19 correlates with the carbinol carbon at 75.4 ppm and not with the methylene at 31.3 ppm. Saved contour levels; grey labels are non-analyte signals or absences.

ol would require the opposite: a direct H5/H6 cross-peak and a methylene (C7$H_2$) with no coupling to H5.

**HMBC** (Fig. 7 b). Me-19 sits on the quaternary C8, so its two- and three-bond partners are C8, C3, C9 and C7 and cannot include C6. Its column shows four strong peaks (S/N 470–600), to 42.5 (C8), 57.1 (C3), 36.2 (C9) and **75.4**, and nothing at 31.3 beyond a ridge of $\le 9\sigma$, less than 2 % of the genuine peaks. The carbinol carbon is therefore three bonds from Me-19, and the methylene at 31.3 is not. The same carbon is reached from H9a and H9b ($^3J$ across C8), from H6a ($^2J$) and from H5 ($^3J$); H7 itself reaches C9 and C19, and H6a reaches C4, C5 and C8. The remaining methyl, H1, H10 and H14 correlations reproduce the taxa-4,11-dien-2-one skeleton exactly as drawn in the thesis.

## 2.3 Shifts tell the same story

Hydroxylation shifts the substituted carbon strongly downfield (α), its neighbours moderately downfield (β) and gauche γ-carbons upfield. Measured against the thesis data for **16** (pp 119–120), the revised assignment gives exactly this pattern (Table 2): C7 +34.5, C6 +9.4, C8 +3.8, and the γ carbons C9 and C19 each about −7 ppm. With the thesis labels the same numbers require an α-effect of more than +50 ppm at C6 and an *upfield* shift of about 10 ppm for the adjacent C7, the wrong sign for a β-effect.

The thesis also contains its own calibration. In the 1,3-di-epi series the allylic 6-ols **318** and **319** have $\delta_{H6}$ 4.23–4.28, $\delta_{C6}$ 64.5–64.7 and H5 at 5.70 (thesis p 217; the data block of 319 is headed “Data for 320”, an apparent typing slip). On going from **317** to **319**, C6 moves by +42.4, C7 by +9.3 and C4 by +4.0 ppm, and H5 moves *downfield*. In **316** the carbinol resonances are at 3.43/75.4, C4 is unchanged and H5 moves *upfield* (5.56 → 5.39). An allylic secondary alcohol is not expected to resonate at $\delta_H$ 3.4.

## 2.4 Relative configuration: 7β and 13β

H7 has one large (≈ 10 Hz) and one small (≈ 5 Hz) coupling to C6$H_2$, so it is axial and the hydroxyl equatorial. In the NOESY (Fig. 8 a) H7 gives strong cross-peaks to H3, H9b and H6a and only a weak one to Me-19 (about 14 % of the H7/H3 volume). H3 is on the α face (trans ring fusion, weak H3/Me-19), so H7 is α and the hydroxyl β. In an MMFF94 model of the 7β-ol the H7–H3 distance is 2.7 Å and H7–Me-19 3.7 Å; a 7α-ol would have an equatorial H7 with two small couplings, a strong H7/Me-19 contact and none to H3.

**Table 2** | $^{13}C$ substituent effects of the new hydroxyl group under the two assignments.

| Carbon | 16 | 316 | Δδ, revised | Δδ, thesis labels |
| --- | --- | --- | --- | --- |
| C5 | 124.9 | 122.0 | −2.9 | −2.9 |
| C6 | 21.9 | 31.3 | +9.4 (β) | +53.5 (α) |
| C7 | 40.9 | 75.4 | +34.5 (α) | −9.6 (β) |
| C8 | 38.7 | 42.5 | +3.8 (β) | +3.8 (γ) |
| C9 | 43.7 | 36.2 | −7.5 (γ) | −7.5 (δ) |
| C19 | 20.7 | 13.7 | −7.0 (γ) | −7.0 (δ) |

$\delta_C$ in ppm. Values for 16 from the thesis (pp 119–120); values for 316 measured here, listed under the revised assignment. Greek letters give the position relative to the hydroxylated carbon under each assignment. For the last column the 316 values of C6 and C7 are exchanged (75.4 as C6, 31.3 as C7).

At C13 the thesis is confirmed. H13 shows a strong transannular NOE to H3 (model 2.5 Å) and to Me-18 and H14a, and none to the gem-dimethyl groups Me-16 and Me-17, which is where H13 would point in the 13α-ol (model 2.9–3.0 Å, and 3.9 Å from H3). The same NOESY allows stereospecific assignment of all four methylene pairs and of the gem-dimethyl groups (Table 1): for example Me-17 (1.21) faces Me-19 across ring B, and Me-16 (1.34) faces H14b.

## 2.5 The hydroxyl protons and what they add

Both OH protons are identified twice over: by COSY to their carbinol proton (H13/1.98; H7/1.32) and by intense positive NOESY cross-peaks to water at 1.56 ppm (Fig. 8 b), the signature of chemical exchange. The 7-OH is a resolved doublet, so its exchange is slow on the coupling time scale, as expected for a hindered secondary alcohol next to a quaternary centre; the allylic 13-OH is broader.

An observation that is easy to overlook follows from this. H13 and H7 each show a *negative* (NOE-signed) cross-peak at the water frequency (−27σ and −22σ), while their direct cross-peaks to the OH protons themselves are small (−3σ and −8σ). The simplest explanation is an NOE from each carbinol proton to its geminal hydroxyl proton that is carried to the water resonance by OH/$H_2O$

**a** **NOE contacts of H13, H7 and H3 (NOE red, exchange/diagonal blue)**

**b** **OH/$H_2O$ exchange peaks (contour levels × 4)**

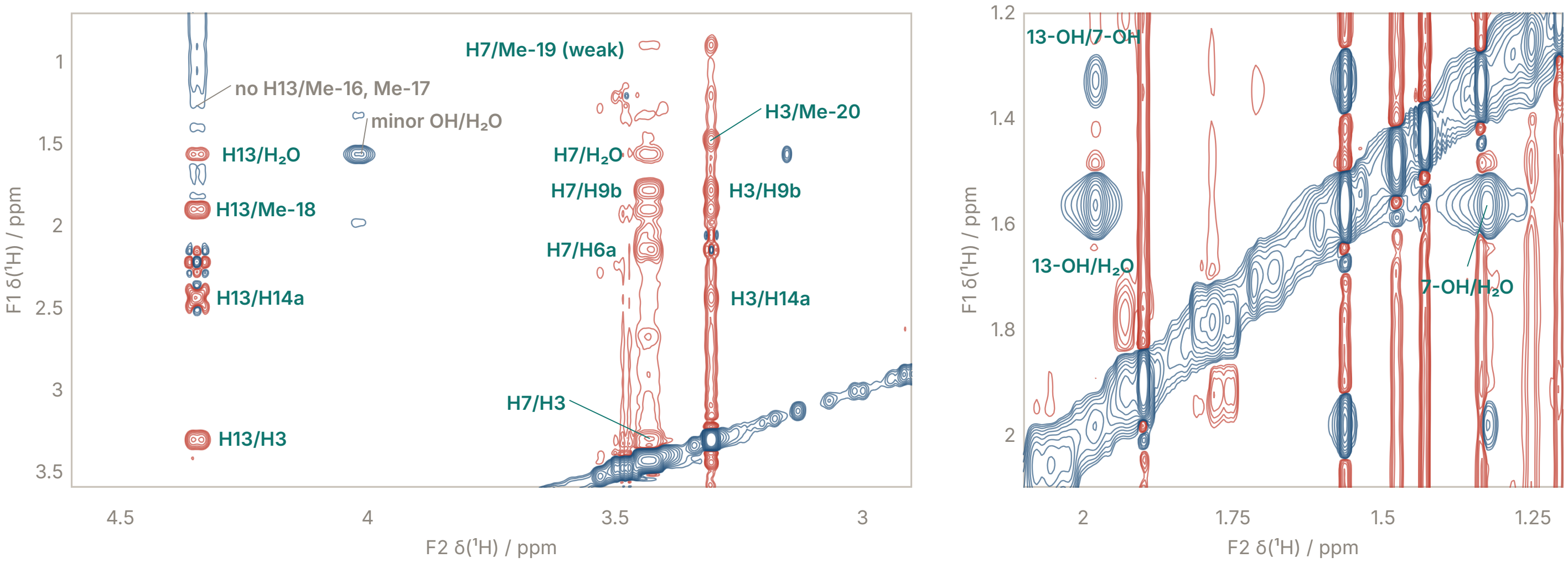



**Fig. 8** | **NOESY (mixing time 0.8 s, 1 June 2017): configuration at C7 and C13, and the hydroxyl protons.** NOE cross-peaks are negative (red); diagonal and chemical-exchange peaks are positive (blue). a, F2 4.6–2.9 / F1 0.7–3.6 ppm at the saved contour levels: H13 and H7 both contact H3 on the α face; H7/Me-19 is weak and H13/Me-16, H13/Me-17 are absent. H13 and H7 also show NOE-signed peaks at the water frequency. b, F2 2.1–1.2 / F1 1.2–2.1 ppm with contour levels multiplied by 4: positive exchange peaks connect water with the hydroxyl protons at 1.98 and 1.32 ppm, and these with each other.

**Table 3** | Alternative explanations and the observations that decide between them.

| Hypothesis | What it predicts | What is observed |
| --- | --- | --- |
| 6,13-Diol (thesis) | Vicinal H5–H6 coupling; isolated $C7H_2$; Me-19 → $CH_2$ carbon and not → carbinol carbon; allylic carbinol near $δ_H$ 4.2 / $δ_C$ 65 | H5 couples to the $CH_2$, the $CH_2$ to the carbinol H; Me-19 → 75.4, not → 31.3; carbinol at 3.43 / 75.4. Rejected. |
| 9- or 10-Hydroxy isomer | $C9H_2$–$C10H_2$ chain interrupted; Me-19 → carbinol carbon possible for 9-OH only | Intact four-proton $C9H_2$–$C10H_2$ system (COSY); Me-19 → C9 at 36.2 ($CH_2$); H10 → C11, C12. Rejected. |
| 14-Hydroxy isomer | C14 is CH–OH | C14 is $CH_2$ (30.6), coupled to H1 and H13. Rejected. |
| 7α-OH epimer | Equatorial H7 (two small J); strong H7/Me-19 NOE; no H7/H3 NOE | J ≈ 10 and 5 Hz; strong H7/H3 and H7/H9b; weak H7/Me-19. Rejected. |
| 13α-OH epimer | H13 on the β face: NOE to Me-16/Me-17, none to H3 | Strong H13/H3; no H13/Me-16 or H13/Me-17. Rejected. |
| Wrong or mixed-up data set | Shifts differ from the thesis list | All 38 listed shifts reproduced, including Me-19 at 13.7 ppm. Rejected. |

exchange during the 0.8 s mixing time; a direct NOE to associated water cannot be excluded. Either way these peaks mark C13 and C7 as the hydroxyl-bearing carbons independently of the shift arguments. No other ring proton shows a comparable peak that can be interpreted with confidence (H3 has a −15σ feature on a noisy column beside Me-20).

The water row also explains one of the unidentified minor signals. The broad $^1H$ signal at 4.02 ppm (0.06 H, falling to 0.03 H in the second spectrum) has a *positive* cross-peak to water (+68σ): it is an exchangeable proton of a minor species, not a carbinol CH of a second diol isomer. A second, weaker exchanging site at 3.15 ppm (+36σ) is not resolved in the 1D spectra.

## 3 Competing explanations

Six alternatives were tested against the same data (Table 3). Each makes at least one prediction that is contradicted by a strong, unambiguous observation; none of the rejections depends on the molecular model alone.

## 4 What else is in the tube

The sample is not pure diol, and the thesis does not mention the main contaminant. Four $^1H$ and seven $^{13}C$ signals, with a complete HSQC/HMBC/NOESY pattern, belong to 2,6-di-*tert*-butyl-4-methylphenol (BHT), present at 0.25–0.27 equivalents. Diethyl ether (0.19 equiv), water, silicone and hydrocarbon grease account for most of the rest (Table 4). Mono-alcohol **315** is absent (no H3 singlet at 3.16 ppm). A few weak signals (5.59/5.61, 4.68/4.26, 0.83, 0.77 ppm; together below about 10 mol %) remain unidentified.

Counting only the identified organic components, the diol is about 82 % by weight. If the 7.4 mg quoted in the thesis was weighed in this state, it corresponds to about 6.0 mg of diol and a yield

**Table 4** | Composition of the NMR sample.

| Component | Diagnostic signals ($δ_H$ / $δ_C$) | Amount |
| --- | --- | --- |
| Diol 316 | Table 1 | 1.00 (ref.) |
| BHT | 6.98, 5.01 (OH), 2.27, 1.43; 151.7, 135.9, 128.4, 125.7, 34.4, 30.5, 21.3 | 0.25–0.27 equiv |
| Diethyl ether | 3.48 (q), 1.21 (t); 66.0, 15.4 | 0.19 → 0.16 equiv |
| Water | 1.56 (br s) | ≈ 2.6 equiv, rising |
| Hydrocarbon grease | 1.25, 0.84–0.88; 29.85 | 2.4 H at 1.25 |
| Silicone grease | 0.07; 1.2 | 1.0 H |
| Unidentified | 5.59/5.61, 4.68/4.26, 4.02 (OH), 0.83, 0.77 | < 10 mol % |
| 315 | H3 singlet at 3.16 absent | not detected |

Amounts relative to the diol from $^1H$ integrals (H1 = 1.00 H); grease as proton equivalents. Standard 30° pulse, 1 s relaxation delay, 16 scans: amounts are good to roughly ±15 %. The arrow gives the change between 14 May and 1 June 2017.

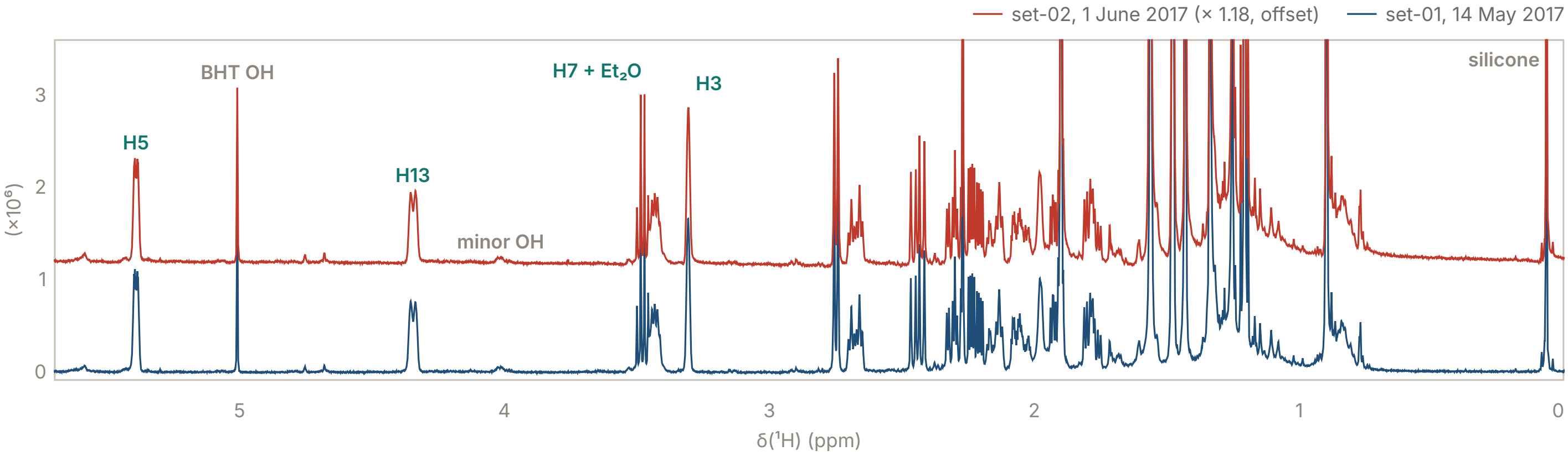



**Fig. 9** | **The sample is unchanged after 18 days in $CDCl_3$.** $^1H$ spectra of 14 May (blue, lower) and 1 June 2017 (red, upper), 5.7–0 ppm. The later spectrum is multiplied by 1.18 to equal H1 intensity and offset vertically by $1.2 \times 10^6$ units for display; tall singlets are clipped. Analyte multiplets coincide in shift and shape.

nearer 26 % than 32 %; whether it was is not known. A second $^1H$ spectrum recorded 18 days later (Fig. 9) is superimposable for every analyte signal (shifts within 3 ppb): the diol is stable in $CDCl_3$ over this period, with no sign of epimerisation at the enolisable C3, dehydration or oxidation. By integration only water, grease and two small unidentified methyl signals grow, and ether falls.

## 5 Implications

### 5.1 Reactivity and selectivity of the enzyme

The diol arises from hydroxylation of the allylic C13 and of C7, an *unactivated* secondary C–H next to the C8 quaternary centre. The thesis generalisation that taxadienone **16** is oxidised “additionally at C6” among the allylic positions (p 101), and the description of C6 and C13 as “the most reactive positions” (p 102), therefore do not hold for this substrate. Site selectivity here is set by how the substrate sits in the active site, not by C–H bond strength; this is the kind of mutation/position correlation the thesis hopes to establish (p 102), and it needs the correct site.

The thesis’ own data for the 1,3-di-epi series (**318**, **319**; p 217) do have the shifts of allylic 6-ols. If those assignments stand, inverting the C1/C3 configuration of the substrate switches the second oxidation site from C7 to C6 with the same enzyme. That is a more interesting result than a uniform “C6 and C13” pattern, and it should be checked on the di-epi spectra, which were not supplied.

The new stereocentre has the 7β-hydroxyl orientation found in taxol, so the enzyme installs a taxol-type oxygenation directly; the 13-hydroxyl is β, epimeric to taxol’s 13α-oxygen, and would need inversion for taxol-type side-chain attachment. Both statements about taxol rest on general knowledge of its structure, not on data in this package.

### 5.2 Using and preparing the compound

- The two hydroxyls are chemically distinct: 13-OH is allylic, 7-OH is an equatorial secondary alcohol flanked by a quaternary carbon. Selective oxidation or acylation should be planned on that basis and not for two allylic alcohols. This is an expectation from the structure; no reactivity data were supplied.
- BHT probably entered with stabilised ether used as eluent (petrol/ether, thesis p 214) and co-elutes with the polar diol; this origin is a hypothesis. BHT-free ether or re-chromatography in another solvent system, and thorough drying, would give a cleaner sample and an unobscured H7 multiplet.
- A radical-scavenging phenol at a quarter of an equivalent matters if the sample is carried into oxidation chemistry or biological assays, and the mass balance of the enzymatic reaction (22 % + 32 % + 30 %) should be read with the yield caveat above.

### 5.3 Reading the thesis data

HRMS and IR (p 215) cannot distinguish the 6,13- and 7,13-diols; the constitution rests on NMR alone. The NOESY argument of Appendix D (p 253) remains valid for C13 but was applied to a carbinol proton on the wrong carbon. The peak list of **315** (p 214) deserves the same scrutiny: it contains no H10 entry, the multiplets labelled H6 (2.61–2.54; 2.35, ddd, J = 15.5, 12.5, 4.0 Hz) have the shifts and couplings of H10 in **16** and **316**, “24.2 (C6)” matches C10 of **316**, and “29.9 (C10)” coincides with the hydrocarbon-grease line found here at 29.85 ppm. This is a hypothesis from the printed list only; the 13-ol constitution of **315** is not in question.

## 6 Established and uncertain

**Established by the supplied data.** The constitution (hydroxyls on C7 and C13; COSY, HSQC, HMBC and shift effects agree); the 7β,13β relative configuration (J values and NOESY); the complete $^1H$/$^{13}C$ assignment including stereospecific methylene and gem-dimethyl assignments and both OH protons; the presence and amount of BHT and ether; stability over 18 days.

**Not established.** Absolute configuration (racemic substrate; descriptors are relative). Distances come from a single MMFF94 conformer of a medium-ring system and are used only to contrast strong with absent contacts; the 7β assignment also rests on couplings. Integrals were not acquired under quantitative conditions. The identity of the minor signals, the origin of BHT, and whether the reported mass included it are unknown. The H7 NOESY column has a peak near 1.90 ppm that could be H9a or Me-18 and is not interpreted. The reassessment of **315** and the C6 assignment in the di-epi series rest on printed thesis data only.

## 7 Data and methods

Bruker data, 500.3 MHz, $CDCl_3$, 298 K. Group 1 (14 May 2017): $^1H$ (zg30, 16 scans, 1 s delay), COSY (cosygpqf45), edited HSQC (hsqcedetgpsp.3), $^{13}C$ (zgpg30, 1024 scans), HMBC (hmbcgpl2ndqf). Group 2 (1 June 2017): $^1H$ and phase-sensitive

NOESY (noesygpph, 0.8 s mixing). Raw FIDs were reprocessed: $^{1}H$ with 0.3 Hz and $^{13}C$ with 1.0 Hz exponential broadening, zero-filling and polynomial baseline correction; COSY and HMBC in magnitude mode with sine-bell windows (2048 × 1024); HSQC and NOESY phase-sensitive. NOESY significance is quoted in units of the matrix noise $\sigma$ (1.4826 × median absolute deviation); cross-peak volumes are box sums. Model distances are from an MMFF94-minimised structure of each candidate. Thesis pages cited: 100–102 (results and discussion), 115–116 (general procedure), 119–120 (data for 16), 214–215 (procedure, 315 and 316), 216–218 (di-epi products), 253 (NOESY diagram). Every assignment and conclusion above is linked to its spectral evidence in the accompanying SpecDeck report.



\end{document}